\documentclass[11pt]{article}

\PassOptionsToPackage{hyperfootnotes=false}{hyperref}
\usepackage[]{acl}
\usepackage{algorithm}
\usepackage{subcaption}
\usepackage{graphicx}
\usepackage{amssymb}
\usepackage{amsthm}
\usepackage{hyperref}
\usepackage{booktabs}
\usepackage{url}
\usepackage{xcolor}
\usepackage[table]{xcolor}
\usepackage{listings}
\usepackage{float}
\usepackage{amsmath}
\usepackage{times}
\usepackage{latexsym}
\usepackage{orcidlink}
\usepackage[table]{xcolor}   
\usepackage{graphicx}        
\usepackage{textcomp}        
\usepackage{booktabs}
\definecolor{heat}{HTML}{2A78D6}
\usepackage[most]{tcolorbox}

\usepackage[T1]{fontenc}

\usepackage[utf8]{inputenc}
\usepackage{multirow}
\usepackage{microtype}

\usepackage{inconsolata}

\usepackage{graphicx}

\definecolor{mohitadded}{HTML}{C2410C}
\newif\ifshowadded
\showaddedfalse
\DeclareRobustCommand{\mohitadded}{%
  \ifshowadded
    \color{mohitadded}%
    \hypersetup{citecolor=mohitadded,linkcolor=mohitadded,urlcolor=mohitadded}%
  \fi}

\title{Take It with a Grain of Salt: When Watermarking Undermines Uncertainty Quantification for LLMs}

\author{Mohit Singh Chauhan\thanks{Equal contribution.}\thanks{Correspondence to \texttt{mohitcek@gmail.com}} \orcidlink{0000-0002-7817-0427} \qquad  Dylan Bouchard\footnotemark[1] \orcidlink{0009-0004-9233-2324}}

\begin{document}

\maketitle

\begin{abstract}
Uncertainty quantification (UQ) methods detect hallucinations by assigning each LLM response a confidence score based on its token probabilities, self-consistency among sampled responses, or the model's self-assessment.
Regulation increasingly requires watermarking of LLM-generated text, which changes how the model selects tokens and thereby alters the signals that UQ methods rely on.
We evaluate UQ on watermarked LLMs and find that its performance can drop considerably when confidence scores are computed from watermarked token probabilities or from repeated generations that share the same watermark key, two settings that users of commercial APIs may face.
Under SynthID and GumbelSoft, mean AUROC over models and datasets decreases by 0.05--0.09 for token-probability-based scorers and by 0.10--0.15 for self-consistency scorers.
To recover the performance of self-consistency scorers, the conventional approach when token probabilities are unavailable, we propose \emph{echoed-salt generation}, a black-box method that prompts the model to begin each sampled response with a distinct random string and discards the string before scoring.
Under four watermarking schemes on five open-weight LLMs, and under the deployed watermarks of two commercial LLMs, echoed-salt generation restores the AUROC of self-consistency scorers on four short-form datasets to within 0.01 of standard sampling without a watermark.
\end{abstract}

\section{Introduction}
Uncertainty quantification (UQ) scorers assign each response of a large language model (LLM) a confidence score based on its token probabilities \citep{malinin2021uncertaintyestimationautoregressivestructured,manakul2023selfcheckgptzeroresourceblackboxhallucination}, self-consistency among sampled responses \citep{kuhn2023semanticuncertaintylinguisticinvariances,lin2024generatingconfidenceuncertaintyquantification,Farquhar2024}, or the model's self-assessment \citep{kadavath2022languagemodelsmostlyknow,tian2023justaskcalibrationstrategies}, and have become a standard component of hallucination detection pipelines \citep{Vashurin_2025,bouchard2025uqlmpythonpackageuncertainty}.
The EU AI Act requires providers of generative AI systems to mark synthetic text in a detectable form \citep{euaiact2024,eucop2026}, and LLM providers such as Google and Anthropic now use text watermarks by default \citep{google_deepmind_watermarking_2024,anthropic_how_2026}.
As a result, UQ scorers are increasingly being applied to watermarked text.

\begin{figure}[]
\centering
\includegraphics[width=\columnwidth]{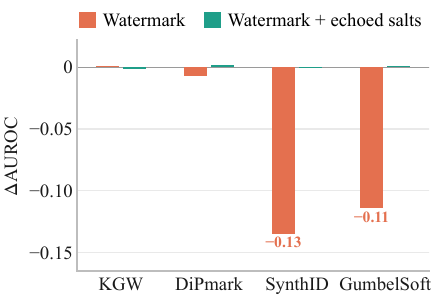}
\caption{
    Watermarking with a shared key lowers the AUROC of semantic entropy under SynthID and GumbelSoft, and echoed-salt generation recovers this loss. Each bar shows the mean change in AUROC over five models and four short-form datasets, relative to standard sampling without a watermark.
}
\label{fig:intro-salting}
\end{figure}

Text watermarks change how each token is selected using pseudorandom values computed from a secret key and the preceding tokens \citep{kirchenbauer2023kgw,wu2024dipmark,dathathri2024scalable,fernandez2023three,fu2024gumbelsoft}, and thereby affect the token probabilities and sampled responses from which UQ scorers are computed.
Prior work evaluates watermarks for detectability, robustness, and text quality \citep{liu2024watermarksurvey}, and recent studies show that watermarking can introduce factual errors \citep{hastuti2025factuality,ye2026invisibleink}.
These studies do not examine whether UQ scorers remain effective for detecting hallucinations in watermarked text.

Many watermarks are \emph{distortion-free}, meaning that the watermarked next-token distribution equals the unwatermarked distribution on average over keys \citep{hu2024unbiased,kuditipudi2024}.
We prove that, under such watermarks, the confidence scores of UQ scorers computed from the model's unwatermarked probabilities or from samples each generated under a new key have the same joint distribution with response correctness as without a watermark.
However, this guarantee does not cover scorers that use watermarked token probabilities or compare responses generated under a shared key, and we find that their performance can drop considerably.

A practitioner who serves an open-weight model with a watermark can avoid this loss by computing token-probability-based scorers from the unwatermarked probabilities or by generating each sampled response under a new key.
API users of a watermarked LLM, in contrast, often lack token probabilities and rely on self-consistency scorers, which lose performance when the API reuses its watermark key.
To recover the performance of these scorers, we propose \emph{echoed-salt generation}, a black-box method that prompts the model to begin each sampled response with a distinct random string (a salt) and discards the salt before scoring.
Since the watermark computes its pseudorandom values from the preceding tokens, a different salt gives each sample different values, approximating the effect of a new key.

We evaluate four watermarking schemes (KGW, DiPmark, SynthID and GumbelSoft) with five open-weight LLMs on four short-form datasets.
We find that UQ performance is largely unaffected when scorers are computed from unwatermarked probabilities or from samples each generated under a new key.
However, when token-probability-based scorers use watermarked probabilities, their mean AUROC across models and datasets decreases by 0.05 to 0.09 under SynthID and GumbelSoft.
Similarly, when self-consistency scorers use sampled generations that share a single watermark key, their mean AUROC decreases by 0.10 to 0.15 under the same schemes (Figure~\ref{fig:intro-salting}).
Without changing the watermark key, echoed-salt generation restores these scorers to within 0.01 AUROC of standard sampling without a watermark under every scheme.
On GPT-6-luna and Grok-4.20, two commercial APIs whose watermark can be switched on and off, echoed-salt generation similarly recovers the AUROC that self-consistency scorers lose under the watermark.
Our contributions are as follows.
\begin{itemize}
\setlength{\itemsep}{0pt}\setlength{\parskip}{0pt}

\item We present, to our knowledge, the first study of the effect of text watermarking on UQ performance.
We empirically characterize how four watermarking schemes affect token-probability-based, self-consistency, and self-assessment scorers, and show that the effect depends on whether scorers use watermarked probabilities and whether sampled generations share a watermark key.
\item We prove that, under distortion-free watermarks, scorers computed from unwatermarked probabilities or from samples generated under new keys have the same joint distribution with response correctness as without a watermark, and that this guarantee does not extend to scorers that use watermarked probabilities or a shared key.
\item We propose echoed-salt generation, a black-box method for watermark-robust uncertainty quantification, prove that it gives the tokens immediately following each salt independent pseudorandom values, and show empirically that it recovers the performance that self-consistency scorers lose under watermarking on short-form 
tasks.\footnote{Code available at \url{https://github.com/dylanbouchard/watermark-uq}}
\end{itemize}

\section{Background}
\label{sec:background}
\subsection{Uncertainty quantification}
\label{sec:uq-background}
At inference time, UQ methods assign confidence scores to generated responses
to indicate the likelihood of correctness without labeled
ground truth. We define the main approaches below and the full set of scorers we evaluate, including claim-level adaptations for long-form responses, in Appendix~\ref{app:scorers}.
Let $x$ denote a prompt, $y=(t_1,\dots,t_L)$ a tokenized LLM response, and $p_j(v)=p(v\mid x,t_{<j})$ the next-token distribution over vocabulary $\mathcal{V}$.

\paragraph{Single-generation white-box.}
These methods aggregate token-level probabilities over the generated response and generally follow one of two approaches.
The first uses the probability $p_j(t_j)$ of the realized token at each position and aggregates across positions as the sequence probability $S_{\mathrm{seq}}(y)=\prod_{j}p_j(t_j)$, its length-normalized form $S_{\mathrm{LN}}(y)=S_{\mathrm{seq}}(y)^{1/L}$, which removes the penalty on longer responses \citep{malinin2021uncertaintyestimationautoregressivestructured}, or the minimum token probability $S_{\min}(y)=\min_{j}p_j(t_j)$ \citep{manakul2023selfcheckgptzeroresourceblackboxhallucination}.
The second summarizes the full next-token distribution at each position by its entropy $H_j=-\sum_{v\in\mathcal{V}}p_j(v)\log p_j(v)$ and aggregates over positions using mean or maximum \citep{manakul2023selfcheckgptzeroresourceblackboxhallucination}.
In practice, a renormalized top-$K$ token distribution is often used in place of the full distribution over $\mathcal{V}$ \citep{farr2024redctsystemsdesignmethodology,bouchard2025uqlmpythonpackageuncertainty}.

\paragraph{Sampling-based consistency.}
Given $m$ reference samples $\tilde{y}_1,\dots,\tilde{y}_m$ generated from the same prompt, agreement with the original response $y$ can be scored as
\begin{equation}
S_{\mathrm{cons}}(y)=\frac{1}{m}\sum_{i=1}^{m}s(y,\tilde{y}_i),
\end{equation}
where $s$ measures lexical similarity \citep{kuhn2023semanticuncertaintylinguisticinvariances}, embedding similarity \citep{bouchard2025uncertainty} or entailment \citep{manakul2023selfcheckgptzeroresourceblackboxhallucination,chen2023quantifyinguncertaintyanswerslanguage}.
Semantic entropy instead groups samples into semantic equivalence classes and computes $H_{\mathrm{sem}}=-\sum_k\pi_k\log\pi_k$, where $\pi_k$ is the estimated probability mass of equivalence class $k$ \citep{kuhn2023semanticuncertaintylinguisticinvariances,Farquhar2024}.
Black-box variants use only text, while white-box variants also use token probabilities.

\paragraph{Reflexive.}
These methods prompt the model that generated $y$ to assess whether $y$ is a correct response to $x$.
$P(\mathrm{True})$ uses the token probability of ``True'' in the model's answer as the confidence score \citep{kadavath2022languagemodelsmostlyknow}, while verbalized confidence asks the model to state a numerical confidence \citep{tian2023justaskcalibrationstrategies}.

\subsection{Watermarking}
\label{sec:wm-setup}
A \emph{watermarking policy} $w$ transforms the unwatermarked
next-token distribution $p_j$ into a watermarked
distribution $q_j = w(p_j, \kappa, t_{<j})$, where $\kappa$ is a secret key and the preceding tokens $t_{<j}$ determine the watermark's pseudorandom values.
At each position $j$, the watermark derives a seed $\xi_j=F_\kappa(t_{j-h},\dots,t_{j-1})$ from the preceding $h$ tokens, where $F_\kappa$ is a pseudorandom function keyed by $\kappa$ and $h$ is the context width of the scheme \citep{kirchenbauer-reliability}.
The seed determines the pseudorandom values that the scheme uses to alter $p_j$.
A detector with knowledge of $\kappa$ can verify the watermark from
the generated text. We consider four families of watermarking policies below.

\paragraph{KGW.}
\citet{kirchenbauer2023kgw} assign tokens to a pseudorandom green set $G_j$ and add $\delta$ to the model's logits.
With $g_j(v)=\mathbf{1}\{v\in G_j\}$, this gives
\begin{equation}
q_j(v)=\frac{p_j(v)\,e^{\delta \mathbf{1}\{v \in G_j\}}}
{\sum_{v' \in \mathcal{V}} p_j(v')\,e^{\delta \mathbf{1}\{v' \in G_j\}}}.
\label{eq:kgw}
\end{equation}
Green tokens receive a multiplicative weight of $e^\delta$ before normalization, with all candidates retaining positive probability mass.
Detection tests for an excess of green tokens.

\paragraph{DiPmark.}
\citet{wu2024dipmark} arrange the vocabulary in a pseudorandom order and assign each token $v$ a consecutive subinterval of $[0,1]$ of length $p_j(v)$.
For $\alpha\in[0,1/2]$, the scheme multiplies the probability mass in $[0,\alpha)$, $[\alpha,1-\alpha)$ and $[1-\alpha,1]$ by $0$, $1$ and $2$, respectively.
Writing $M_j(v)$ for the cumulative probability of $v$ under this ordering gives
\begin{equation}
\begin{split}
q_j(v)&=\psi(M_j(v))-\psi(M_j(v)-p_j(v)),\\
\psi(s)&=(s-\alpha)_+ +(s-(1-\alpha))_+,
\end{split}
\label{eq:dipmark}
\end{equation}
where $(a)_+=\max(a,0)$.
Detection tests whether selected tokens favor the end of the order.

\paragraph{Gumbel-max and GumbelSoft.}
Gumbel-max watermarks \citep{fernandez2023three,fu2024gumbelsoft} assign each candidate token a pseudorandom number $u_j(v)\in(0,1)$ derived from the seed $\xi_j$, transform it into Gumbel noise $\eta_j(v)=-\log[-\log u_j(v)]$, and deterministically select the next token as
\begin{equation}
t_j=\arg\max_v\{\log p_j(v)+\eta_j(v)\}.
\end{equation}
GumbelSoft \citep{fu2024gumbelsoft} instead replaces the arg max with sampling at temperature $\tau$,
\begin{equation}
q_j(v)=\frac{\exp\{(\log p_j(v)+\eta_j(v))/\tau\}}{\sum_{w}\exp\{(\log p_j(w)+\eta_j(w))/\tau\}},
\label{eq:gumbelsoft}
\end{equation}
which approaches Gumbel-max sampling as $\tau\to0$ and remains random for $\tau>0$, allowing repeated responses under a single key to differ.
Detection tests whether selected tokens have unusually large values of $\eta_j(t_j)$.

\paragraph{SynthID.}
SynthID \citep{dathathri2024scalable} selects each token through a $d$-round knockout tournament among $2^d$ candidate tokens drawn from $p_j$.
In round $\ell$, each token receives a new pseudorandom bit $\beta_j^{(\ell)}(v)\in\{0,1\}$ computed from the key and the preceding tokens, and in each pair the token with the larger bit advances, with ties broken at random.
Let $p_j^{(\ell)}$ denote the distribution of a round-$\ell$ winner, with $p_j^{(0)}=p_j$.
Since the two tokens in a pair are independent draws from $p_j^{(\ell-1)}$, we have
\begin{equation}
\begin{split}
p_j^{(\ell)}(v)&=p_j^{(\ell-1)}(v)
\bigl(1+\beta_j^{(\ell)}(v)-\bar\beta_j^{(\ell)}\bigr),\\
\bar\beta_j^{(\ell)}&=\sum_v p_j^{(\ell-1)}(v)\beta_j^{(\ell)}(v).
\end{split}
\label{eq:synthid}
\end{equation}
The selected token is the winner of the final round, so $q_j=p_j^{(d)}$.
Because each bit is equally likely to be zero or one, detection tests whether the bits of the selected tokens equal one more often than half the time.

\paragraph{Distribution preservation.}
A scheme is \emph{distortion-free} if $\mathbb{E}_\kappa[q_j(v)]=p_j(v)$ for a fixed prompt.
DiPmark, SynthID and Gumbel-max sampling satisfy this property when the pseudorandom values are independent and uniformly distributed over keys \citep{wu2024dipmark,dathathri2024scalable,fernandez2023three}, while KGW and GumbelSoft do not.

\section{Methods}
\label{sec:methods}

\newtheorem{proposition}{Proposition}  

\subsection{How watermarking affects UQ}
\label{sec:effects}
We consider two access settings, distinguished by what the party computing confidence scores can observe and control.
First, we define \emph{full access} as holding the key $\kappa$ and the unwatermarked token probabilities $p_j$, which allows each sample to be generated under a new key, as when a practitioner serves an open-weight model with a watermark.
Second, we define \emph{API access} as observing only the generated text and, at most, the top-$K$ watermarked token probabilities $q_j$ returned by an API.

\paragraph{Watermarked probabilities.}
With full access, token-probability-based scorers can be computed from $p_j$, but with API access they can be computed only from $q_j$, in which case they reflect the watermark's reweighting in addition to the model's uncertainty.
When computed from $p_j$, scorers that summarize the whole next-token distribution, such as token entropy, depend on the watermark only through the earlier tokens, which were generated under the watermark.
In contrast, scorers that evaluate the realized token, such as sequence probability, are directly affected by schemes that are not distortion-free.
KGW, for example, shifts probability mass toward green tokens, and the realized tokens therefore tend to be less probable under $p$ for reasons unrelated to correctness.
With API access, $P(\mathrm{True})$ is computed from the watermarked probability of the verdict token and therefore also reflects the watermark's reweighting.

\paragraph{Key reuse across samples.}
Consistency scorers assume that $y$ and the reference samples $\tilde{y}_1,\dots,\tilde{y}_m$ are independent draws from $p(\cdot\mid x)$, in which case their agreement reflects the model's uncertainty.
If every generation uses the same key, $y$ and the samples are instead drawn from a single keyed distribution.
In particular, responses receive the same pseudorandom values wherever their preceding $h$ tokens match and in such cases agree more often than samples from $p$ would, for reasons unrelated to correctness.
Gumbel-max sampling is degenerate in this setting, and each sampled response equals $y$.

Proposition~\ref{prop:preserve} formalizes these two effects for distortion-free schemes (proof in Appendix~\ref{app:proofs}).
\begin{proposition}
\label{prop:preserve}
Consider a distortion-free watermarking scheme such that seeds derived from different windows of $h$ preceding tokens are independent and uniformly distributed over the choice of key.
Call a position a \emph{repeated context} if the sequence of its $h$ preceding tokens already occurred earlier in the same response.
(i) Let $S$ be a UQ scorer that is a deterministic function of $y$, its reference samples, and unwatermarked next-token distributions of the model, where $y$ and any reference samples are each generated under an independently drawn key.
Then the joint distribution of $S$ and the correctness of $y$ differs in total variation from its distribution without a watermark by at most the probability that any response used by $S$ contains a repeated context, and the two are equal if the scheme leaves repeated contexts unwatermarked.
(ii) Under Gumbel-max sampling, $q_j$ assigns probability one to the selected token, and every token-probability-based scorer computed from $q_j$ therefore gives maximum confidence.
With a fixed key and deterministic next-token distributions, every reference sample equals $y$, and every consistency scorer therefore also gives maximum confidence.
\end{proposition}

\subsection{Echoed-salt generation}
\label{sec:salt}

With a fixed key, reference samples receive the same seeds wherever their preceding $h$ tokens match.
This always holds at the first answer position, since every sample is generated from the same prompt.
To give each sample different seeds, we prompt the model to begin its reply with a distinct random string (a salt $\sigma_i$), a procedure we call \emph{echoed-salt generation}.
This prompt adapts a technique that \citet{liu2025can} use to simulate different watermark keys when testing whether an LLM is watermarked.
To compute consistency scorers, we remove the salt from each reply and compare $y$ with the resulting samples.
Only the reference samples are salted, and $y$ is generated and delivered unchanged, with the content, correctness label, and watermark of ordinary watermarked generation.
Salting can therefore affect only how informative the reference samples are.

Echoing places the salt directly before the answer, and the first answer tokens of each sample therefore receive different seeds.
When the model follows the instruction, each salt token $t_j$ has $p_j(t_j)$ close to one, and the watermark rarely alters it.
Proposition~\ref{prop:salt} formalizes the effect of salting on the seeds, up to an event that is rare for random salts (Appendix~\ref{app:proofs}, with measured rates in Appendix~\ref{app:prompts}).

\begin{proposition}
\label{prop:salt}
Fix a prompt $x$ with original response $y$, and draw one key $\kappa$, independently of the salts and the sampling randomness, for $y$ and every echoed-salt generation.
Let $\tilde{y}_1,\dots,\tilde{y}_m$ be reference samples from echoed-salt generation, where the model's reply is the salt $\sigma_i$ followed by $\tilde{y}_i$.
Define the window of a token $t_j$ as the $h$ tokens $(t_{j-h},\dots,t_{j-1})$ that precede it, and assume that seeds derived from different windows are independent and uniformly distributed over the choice of $\kappa$.
Call the positions of $\tilde{y}_i$ whose windows contain part of $\sigma_i$ its \emph{salted positions}, and let $E$ be the event that the window of a salted position also occurs at another position, in $y$ or in any echoed-salt generation.
Then the joint distribution of $y$, the echoed-salt generations, and their seeds differs in total variation by at most $\Pr(E)$ from that of a process in which the seed at each salted position is uniformly distributed and independent of $y$, of the echoed salt tokens, and of all seeds and tokens generated before it.
\end{proposition}
At the salted positions, echoed salts therefore give each sample the seeds it would receive under a new key, the condition of Proposition~\ref{prop:preserve}(i), and under Gumbel-max sampling the samples can diverge from $y$ at their first tokens instead of repeating it.
Beyond the salted positions, two samples that share a window receive the same seed, which can raise agreement for longer generations (Appendix~\ref{app:consistency}).
Each reference sample is also conditioned on the salt instruction and is therefore drawn from $p(\cdot\mid x,\sigma_i)$ rather than $p(\cdot\mid x)$.

\subsection{Full-access remedies}
\label{sec:robust-methods}

With full access, we can avoid both effects of \S\ref{sec:effects} directly by computing token-probability-based scorers from $p_j$, recorded at each step before the watermark is applied, and by generating each reference sample for self-consistency scorers under a new key.
Proposition~\ref{prop:preserve}(i) guarantees that both remedies leave the joint distribution of these scorers with response correctness unchanged for distortion-free schemes.
Appendix~\ref{app:whitebox} describes additional full-access scorers that use the key to reconstruct the watermark's reweighting at each position.

\section{Experiments}
\begin{table*}[!t]
\centering
\scriptsize
\begingroup
\setlength{\tabcolsep}{2.6pt}
\renewcommand{\arraystretch}{1.12}
\arrayrulecolor[HTML]{A6B4BC}
\makebox[\textwidth][l]{\hfill $\Delta$AUROC\; \colorbox[HTML]{F09B9A}{\strut\,\textminus.20\,}\,\colorbox[HTML]{F7CDCD}{\strut\,\textminus.10\,}\,\colorbox[HTML]{FBE6E6}{\strut\,\textminus.05\,}\,\colorbox[HTML]{FEFAFA}{\strut\,\textminus.01\,}\,\colorbox[HTML]{F0EFEC}{\strut\,0\,}\,\colorbox[HTML]{EFF7EF}{\strut\,+.01\,}\,\colorbox[HTML]{CEE7CE}{\strut\,+.03\,}\,\colorbox[HTML]{ADD7AD}{\strut\,+.05\,}}
\par\vspace{3pt}
\resizebox{\textwidth}{!}{%
\begin{tabular}{@{}l@{\hspace{7pt}}c@{\hspace{3pt}}cccc@{\hspace{7pt}}c@{\hspace{3pt}}cccc@{\hspace{7pt}}c@{\hspace{3pt}}cccc@{\hspace{7pt}}c@{\hspace{3pt}}cccc@{}}
\toprule
 & \multicolumn{5}{c}{\textbf{TriviaQA}} & \multicolumn{5}{c}{\textbf{NQ-Open}} & \multicolumn{5}{c}{\textbf{PopQA}} & \multicolumn{5}{c}{\textbf{GSM-Plus}} \\
\cmidrule(lr){2-6} \cmidrule(lr){7-11} \cmidrule(lr){12-16} \cmidrule(lr){17-21}
 & \multicolumn{1}{c}{} & \multicolumn{4}{c}{$\Delta$ under watermark} & \multicolumn{1}{c}{} & \multicolumn{4}{c}{$\Delta$ under watermark} & \multicolumn{1}{c}{} & \multicolumn{4}{c}{$\Delta$ under watermark} & \multicolumn{1}{c}{} & \multicolumn{4}{c}{$\Delta$ under watermark} \\
\cmidrule(lr){3-6} \cmidrule(lr){8-11} \cmidrule(lr){13-16} \cmidrule(lr){18-21}
\textbf{Scorer} & \textcolor[HTML]{566570}{Clean} & \textcolor[HTML]{566570}{KGW} & \textcolor[HTML]{566570}{DiP} & \textcolor[HTML]{566570}{SID} & \textcolor[HTML]{566570}{GS} & \textcolor[HTML]{566570}{Clean} & \textcolor[HTML]{566570}{KGW} & \textcolor[HTML]{566570}{DiP} & \textcolor[HTML]{566570}{SID} & \textcolor[HTML]{566570}{GS} & \textcolor[HTML]{566570}{Clean} & \textcolor[HTML]{566570}{KGW} & \textcolor[HTML]{566570}{DiP} & \textcolor[HTML]{566570}{SID} & \textcolor[HTML]{566570}{GS} & \textcolor[HTML]{566570}{Clean} & \textcolor[HTML]{566570}{KGW} & \textcolor[HTML]{566570}{DiP} & \textcolor[HTML]{566570}{SID} & \textcolor[HTML]{566570}{GS} \\
\midrule
\multicolumn{21}{@{}l}{\textbf{Full access (key and unwatermarked probabilities $p$)}} \\[1pt]
\multicolumn{21}{@{}l}{\textit{Single generation, unwatermarked $p$}} \\[1pt]
\hspace{4pt}LNSP & .84 & \cellcolor[HTML]{F0EFEC}\phantom{\textminus}.004 & \cellcolor[HTML]{F0EFEC}\textminus.001 & \cellcolor[HTML]{F0EFEC}\phantom{\textminus}.005 & \cellcolor[HTML]{F0EFEC}\textminus.003 & .74 & \cellcolor[HTML]{F0EFEC}\phantom{\textminus}.000 & \cellcolor[HTML]{F0EFEC}\phantom{\textminus}.002 & \cellcolor[HTML]{F0EFEC}\phantom{\textminus}.002 & \cellcolor[HTML]{F0EFEC}\textminus.003 & .84 & \cellcolor[HTML]{F0EFEC}\phantom{\textminus}.001 & \cellcolor[HTML]{F0EFEC}\textminus.001 & \cellcolor[HTML]{F0EFEC}\phantom{\textminus}.002 & \cellcolor[HTML]{F0EFEC}\phantom{\textminus}.005 & .80 & \cellcolor[HTML]{F0EFEC}\phantom{\textminus}.006 & \cellcolor[HTML]{F0EFEC}\phantom{\textminus}.005 & \cellcolor[HTML]{F0EFEC}\phantom{\textminus}.001 & \cellcolor[HTML]{F0EFEC}\textminus.008 \\
\hspace{4pt}Mean negentropy & .86 & \cellcolor[HTML]{F0EFEC}\phantom{\textminus}.009 & \cellcolor[HTML]{F0EFEC}\phantom{\textminus}.002 & \cellcolor[HTML]{F0EFEC}\phantom{\textminus}.004 & \cellcolor[HTML]{F0EFEC}\phantom{\textminus}.000 & .77 & \cellcolor[HTML]{F0EFEC}\textminus.005 & \cellcolor[HTML]{F0EFEC}\textminus.003 & \cellcolor[HTML]{F0EFEC}\phantom{\textminus}.001 & \cellcolor[HTML]{F0EFEC}\textminus.006 & .85 & \cellcolor[HTML]{E8F4E8}\phantom{\textminus}.014 & \cellcolor[HTML]{F0EFEC}\phantom{\textminus}.000 & \cellcolor[HTML]{EBF5EB}\phantom{\textminus}.012 & \cellcolor[HTML]{F0EFEC}\phantom{\textminus}.009 & .79 & \cellcolor[HTML]{EDF6ED}\phantom{\textminus}.011 & \cellcolor[HTML]{F0EFEC}\phantom{\textminus}.001 & \cellcolor[HTML]{F0EFEC}\textminus.001 & \cellcolor[HTML]{F0EFEC}\textminus.004 \\
\multicolumn{21}{@{}l}{\textit{Sampling, fresh keys}} \\[1pt]
\hspace{4pt}Semantic entropy & .84 & \cellcolor[HTML]{ECF6EC}\phantom{\textminus}.012 & \cellcolor[HTML]{F0EFEC}\phantom{\textminus}.002 & \cellcolor[HTML]{F0EFEC}\textminus.003 & \cellcolor[HTML]{F0EFEC}\phantom{\textminus}.005 & .74 & \cellcolor[HTML]{F0EFEC}\phantom{\textminus}.005 & \cellcolor[HTML]{F0EFEC}\phantom{\textminus}.005 & \cellcolor[HTML]{F0EFEC}\phantom{\textminus}.004 & \cellcolor[HTML]{F0EFEC}\textminus.001 & .88 & \cellcolor[HTML]{F0EFEC}\phantom{\textminus}.002 & \cellcolor[HTML]{FEF8F8}\textminus.013 & \cellcolor[HTML]{FEF9F9}\textminus.012 & \cellcolor[HTML]{F0EFEC}\textminus.010 & .77 & \cellcolor[HTML]{D9EDD9}\phantom{\textminus}.023 & \cellcolor[HTML]{F0EFEC}\phantom{\textminus}.005 & \cellcolor[HTML]{F0EFEC}\phantom{\textminus}.003 & \cellcolor[HTML]{F0EFEC}\textminus.003 \\
\hspace{4pt}EigV & .87 & \cellcolor[HTML]{F0EFEC}\phantom{\textminus}.010 & \cellcolor[HTML]{F0EFEC}\textminus.001 & \cellcolor[HTML]{F0EFEC}\textminus.004 & \cellcolor[HTML]{F0EFEC}\phantom{\textminus}.005 & .79 & \cellcolor[HTML]{F0EFEC}\phantom{\textminus}.009 & \cellcolor[HTML]{F0EFEC}\phantom{\textminus}.008 & \cellcolor[HTML]{F0EFEC}\phantom{\textminus}.001 & \cellcolor[HTML]{F0EFEC}\textminus.001 & .90 & \cellcolor[HTML]{F0EFEC}\phantom{\textminus}.006 & \cellcolor[HTML]{FEF8F8}\textminus.014 & \cellcolor[HTML]{F0EFEC}\textminus.006 & \cellcolor[HTML]{F0EFEC}\textminus.004 & .77 & \cellcolor[HTML]{DDEFDD}\phantom{\textminus}.021 & \cellcolor[HTML]{F0EFEC}\textminus.004 & \cellcolor[HTML]{FEF9F9}\textminus.011 & \cellcolor[HTML]{F0EFEC}\textminus.003 \\
\hspace{4pt}Cosine similarity & .86 & \cellcolor[HTML]{ECF6EC}\phantom{\textminus}.011 & \cellcolor[HTML]{F0EFEC}\textminus.004 & \cellcolor[HTML]{F0EFEC}\textminus.009 & \cellcolor[HTML]{F0EFEC}\textminus.001 & .75 & \cellcolor[HTML]{F0EFEC}\phantom{\textminus}.007 & \cellcolor[HTML]{EEF7EE}\phantom{\textminus}.010 & \cellcolor[HTML]{F0EFEC}\phantom{\textminus}.001 & \cellcolor[HTML]{F0EFEC}\textminus.006 & .85 & \cellcolor[HTML]{E9F4E9}\phantom{\textminus}.013 & \cellcolor[HTML]{F0EFEC}\textminus.003 & \cellcolor[HTML]{F0EFEC}\phantom{\textminus}.001 & \cellcolor[HTML]{EDF6ED}\phantom{\textminus}.011 & .73 & \cellcolor[HTML]{D3EAD3}\phantom{\textminus}.027 & \cellcolor[HTML]{F0EFEC}\phantom{\textminus}.009 & \cellcolor[HTML]{F0EFEC}\phantom{\textminus}.010 & \cellcolor[HTML]{FEF9F9}\textminus.012 \\
\multicolumn{21}{@{}l}{\textit{Reflexive, unwatermarked $p$}} \\[1pt]
\hspace{4pt}$P(\mathrm{True})$ & .88 & \cellcolor[HTML]{F0EFEC}\phantom{\textminus}.005 & \cellcolor[HTML]{F0EFEC}\phantom{\textminus}.001 & \cellcolor[HTML]{F0EFEC}\phantom{\textminus}.005 & \cellcolor[HTML]{F0EFEC}\phantom{\textminus}.001 & .81 & \cellcolor[HTML]{F0EFEC}\textminus.005 & \cellcolor[HTML]{F0EFEC}\textminus.004 & \cellcolor[HTML]{FEF8F8}\textminus.014 & \cellcolor[HTML]{F0EFEC}\textminus.007 & .84 & \cellcolor[HTML]{F0EFEC}\phantom{\textminus}.009 & \cellcolor[HTML]{F0EFEC}\phantom{\textminus}.003 & \cellcolor[HTML]{F0EFEC}\phantom{\textminus}.000 & \cellcolor[HTML]{F0EFEC}\textminus.001 & .71 & \cellcolor[HTML]{FDEFEF}\textminus.031 & \cellcolor[HTML]{FEF9F9}\textminus.011 & \cellcolor[HTML]{FCEDED}\textminus.036 & \cellcolor[HTML]{FDF3F3}\textminus.023 \\
\midrule
\multicolumn{21}{@{}l}{\textbf{API access (text and watermarked probabilities $q$)}} \\[1pt]
\multicolumn{21}{@{}l}{\textit{Single generation, watermarked $q$}} \\[1pt]
\hspace{4pt}LNSP & .84 & \cellcolor[HTML]{F0EFEC}\textminus.003 & \cellcolor[HTML]{FEF6F6}\textminus.018 & \cellcolor[HTML]{F9D8D7}\textminus.079 & \cellcolor[HTML]{F8D2D2}\textminus.089 & .74 & \cellcolor[HTML]{F0EFEC}\textminus.003 & \cellcolor[HTML]{F0EFEC}\phantom{\textminus}.002 & \cellcolor[HTML]{FBE7E7}\textminus.048 & \cellcolor[HTML]{F9DADA}\textminus.074 & .84 & \cellcolor[HTML]{F0EFEC}\textminus.002 & \cellcolor[HTML]{F0EFEC}\phantom{\textminus}.002 & \cellcolor[HTML]{FDF2F2}\textminus.026 & \cellcolor[HTML]{FADCDC}\textminus.070 & .80 & \cellcolor[HTML]{F0EFEC}\textminus.007 & \cellcolor[HTML]{F0EFEC}\textminus.009 & \cellcolor[HTML]{F9D8D8}\textminus.078 & \cellcolor[HTML]{F6C4C4}\textminus.117 \\
\hspace{4pt}Mean negentropy & .86 & \cellcolor[HTML]{F0EFEC}\phantom{\textminus}.006 & \cellcolor[HTML]{FEF7F7}\textminus.015 & \cellcolor[HTML]{F9D8D8}\textminus.078 & \cellcolor[HTML]{F8D1D1}\textminus.091 & .77 & \cellcolor[HTML]{F0EFEC}\textminus.010 & \cellcolor[HTML]{F0EFEC}\textminus.005 & \cellcolor[HTML]{FAE1E1}\textminus.061 & \cellcolor[HTML]{F9DBDB}\textminus.072 & .85 & \cellcolor[HTML]{E9F4E9}\phantom{\textminus}.013 & \cellcolor[HTML]{F0EFEC}\phantom{\textminus}.004 & \cellcolor[HTML]{FDF0F0}\textminus.030 & \cellcolor[HTML]{FADEDD}\textminus.067 & .79 & \cellcolor[HTML]{F0EFEC}\phantom{\textminus}.010 & \cellcolor[HTML]{FEF9F9}\textminus.012 & \cellcolor[HTML]{FBE7E7}\textminus.047 & \cellcolor[HTML]{F7CCCC}\textminus.102 \\
\multicolumn{21}{@{}l}{\textit{Sampling, fixed key}} \\[1pt]
\hspace{4pt}Semantic entropy & .84 & \cellcolor[HTML]{F0EFEC}\textminus.001 & \cellcolor[HTML]{FEF7F7}\textminus.016 & \cellcolor[HTML]{F2ABAB}\textminus.168 & \cellcolor[HTML]{F5C1C1}\textminus.123 & .74 & \cellcolor[HTML]{FEF9F9}\textminus.013 & \cellcolor[HTML]{F0EFEC}\textminus.003 & \cellcolor[HTML]{F8CFCE}\textminus.096 & \cellcolor[HTML]{F8D4D4}\textminus.086 & .88 & \cellcolor[HTML]{F0EFEC}\phantom{\textminus}.004 & \cellcolor[HTML]{F0EFEC}\textminus.008 & \cellcolor[HTML]{F5BCBC}\textminus.134 & \cellcolor[HTML]{F7CDCD}\textminus.100 & .77 & \cellcolor[HTML]{EAF5EA}\phantom{\textminus}.013 & \cellcolor[HTML]{F0EFEC}\textminus.003 & \cellcolor[HTML]{F4B9B8}\textminus.141 & \cellcolor[HTML]{F4B5B5}\textminus.147 \\
\hspace{4pt}EigV & .87 & \cellcolor[HTML]{F0EFEC}\phantom{\textminus}.003 & \cellcolor[HTML]{FDF4F3}\textminus.023 & \cellcolor[HTML]{F1A1A1}\textminus.188 & \cellcolor[HTML]{F5BBBB}\textminus.135 & .79 & \cellcolor[HTML]{F0EFEC}\textminus.002 & \cellcolor[HTML]{F0EFEC}\textminus.006 & \cellcolor[HTML]{F5BDBC}\textminus.133 & \cellcolor[HTML]{F7CBCB}\textminus.103 & .90 & \cellcolor[HTML]{EDF6ED}\phantom{\textminus}.011 & \cellcolor[HTML]{F0EFEC}\textminus.008 & \cellcolor[HTML]{F4B9B8}\textminus.140 & \cellcolor[HTML]{F8D1D1}\textminus.092 & .77 & \cellcolor[HTML]{EDF6ED}\phantom{\textminus}.011 & \cellcolor[HTML]{F0EFEC}\textminus.004 & \cellcolor[HTML]{F5BBBB}\textminus.135 & \cellcolor[HTML]{F4B8B8}\textminus.142 \\
\hspace{4pt}Cosine similarity & .86 & \cellcolor[HTML]{F0EFEC}\textminus.002 & \cellcolor[HTML]{FDF2F2}\textminus.025 & \cellcolor[HTML]{F1A1A1}\textminus.187 & \cellcolor[HTML]{F5BEBD}\textminus.131 & .75 & \cellcolor[HTML]{F0EFEC}\textminus.005 & \cellcolor[HTML]{F0EFEC}\phantom{\textminus}.001 & \cellcolor[HTML]{F8CECE}\textminus.097 & \cellcolor[HTML]{F9D7D7}\textminus.080 & .85 & \cellcolor[HTML]{E7F3E7}\phantom{\textminus}.015 & \cellcolor[HTML]{F0EFEC}\phantom{\textminus}.009 & \cellcolor[HTML]{F8CFCF}\textminus.095 & \cellcolor[HTML]{FADDDD}\textminus.068 & .73 & \cellcolor[HTML]{D8ECD8}\phantom{\textminus}.024 & \cellcolor[HTML]{F0EFEC}\phantom{\textminus}.009 & \cellcolor[HTML]{F7C8C8}\textminus.109 & \cellcolor[HTML]{F4BAB9}\textminus.139 \\
\multicolumn{21}{@{}l}{\textit{Sampling, echoed salts}} \\[1pt]
\hspace{4pt}Semantic entropy & .84 & \cellcolor[HTML]{F0EFEC}\phantom{\textminus}.005 & \cellcolor[HTML]{F0EFEC}\phantom{\textminus}.005 & \cellcolor[HTML]{F0EFEC}\phantom{\textminus}.002 & \cellcolor[HTML]{F0EFEC}\phantom{\textminus}.002 & .73 & \cellcolor[HTML]{F0EFEC}\textminus.004 & \cellcolor[HTML]{F0EFEC}\phantom{\textminus}.007 & \cellcolor[HTML]{F0EFEC}\phantom{\textminus}.003 & \cellcolor[HTML]{F0EFEC}\phantom{\textminus}.004 & .87 & \cellcolor[HTML]{F0EFEC}\phantom{\textminus}.006 & \cellcolor[HTML]{F0EFEC}\phantom{\textminus}.001 & \cellcolor[HTML]{EEF7EE}\phantom{\textminus}.010 & \cellcolor[HTML]{F0EFEC}\phantom{\textminus}.009 & .78 & \cellcolor[HTML]{F0EFEC}\phantom{\textminus}.000 & \cellcolor[HTML]{F0EFEC}\phantom{\textminus}.006 & \cellcolor[HTML]{F0EFEC}\textminus.006 & \cellcolor[HTML]{F0EFEC}\phantom{\textminus}.000 \\
\hspace{4pt}EigV & .87 & \cellcolor[HTML]{F0EFEC}\phantom{\textminus}.000 & \cellcolor[HTML]{F0EFEC}\textminus.004 & \cellcolor[HTML]{F0EFEC}\textminus.005 & \cellcolor[HTML]{F0EFEC}\textminus.003 & .80 & \cellcolor[HTML]{F0EFEC}\textminus.003 & \cellcolor[HTML]{F0EFEC}\phantom{\textminus}.000 & \cellcolor[HTML]{F0EFEC}\textminus.010 & \cellcolor[HTML]{F0EFEC}\textminus.004 & .90 & \cellcolor[HTML]{F0EFEC}\phantom{\textminus}.005 & \cellcolor[HTML]{F0EFEC}\textminus.006 & \cellcolor[HTML]{F0EFEC}\textminus.001 & \cellcolor[HTML]{F0EFEC}\textminus.001 & .77 & \cellcolor[HTML]{F0EFEC}\phantom{\textminus}.003 & \cellcolor[HTML]{F0EFEC}\phantom{\textminus}.003 & \cellcolor[HTML]{F0EFEC}\textminus.008 & \cellcolor[HTML]{F0EFEC}\phantom{\textminus}.003 \\
\hspace{4pt}Cosine similarity & .86 & \cellcolor[HTML]{F0EFEC}\textminus.001 & \cellcolor[HTML]{F0EFEC}\textminus.002 & \cellcolor[HTML]{F0EFEC}\textminus.007 & \cellcolor[HTML]{F0EFEC}\textminus.002 & .75 & \cellcolor[HTML]{F0EFEC}\phantom{\textminus}.006 & \cellcolor[HTML]{F0EFEC}\phantom{\textminus}.007 & \cellcolor[HTML]{FEF8F8}\textminus.013 & \cellcolor[HTML]{F0EFEC}\textminus.004 & .86 & \cellcolor[HTML]{F0EFEC}\phantom{\textminus}.010 & \cellcolor[HTML]{F0EFEC}\textminus.002 & \cellcolor[HTML]{F0EFEC}\phantom{\textminus}.000 & \cellcolor[HTML]{F0EFEC}\phantom{\textminus}.006 & .76 & \cellcolor[HTML]{EDF6ED}\phantom{\textminus}.011 & \cellcolor[HTML]{F0EFEC}\phantom{\textminus}.002 & \cellcolor[HTML]{FEF9F9}\textminus.012 & \cellcolor[HTML]{FEF9F9}\textminus.013 \\
\multicolumn{21}{@{}l}{\textit{Reflexive, watermarked $q$}} \\[1pt]
\hspace{4pt}$P(\mathrm{True})$ & .88 & \cellcolor[HTML]{F0EFEC}\phantom{\textminus}.005 & \cellcolor[HTML]{F8D0D0}\textminus.094 & \cellcolor[HTML]{F5BCBB}\textminus.135 & \cellcolor[HTML]{FDF3F3}\textminus.023 & .81 & \cellcolor[HTML]{F0EFEC}\textminus.005 & \cellcolor[HTML]{F9D5D5}\textminus.084 & \cellcolor[HTML]{F3B2B2}\textminus.153 & \cellcolor[HTML]{FDF0F0}\textminus.029 & .84 & \cellcolor[HTML]{F0EFEC}\phantom{\textminus}.009 & \cellcolor[HTML]{F7CECE}\textminus.098 & \cellcolor[HTML]{F4B9B9}\textminus.140 & \cellcolor[HTML]{FDF4F4}\textminus.022 & .71 & \cellcolor[HTML]{FDEFEF}\textminus.031 & \cellcolor[HTML]{FADCDC}\textminus.069 & \cellcolor[HTML]{F7CCCB}\textminus.103 & \cellcolor[HTML]{FDF2F2}\textminus.026 \\
\bottomrule
\end{tabular}%
}
\endgroup
\caption{AUROC by dataset, averaged over models, for a subset of scorers. Clean is the AUROC without a watermark, and each $\Delta$ is the change under that scheme (DiP for DiPmark, SID for SynthID and GS for GumbelSoft), computed per model against the same scorer and sampling procedure without a watermark (for fresh keys, the shared unwatermarked sample set, and for echoed salts, echoed-salt sampling without a watermark). Shading marks losses (red) and gains (green) of at least 0.01. Table~\ref{tab:ci} reports every scorer with bootstrap intervals.}
\label{tab:auroc-provider}\label{tab:auroc-user}
\end{table*}

\subsection{Experimental setup}
\label{sec:evaluation}
We sample 1,000 questions each from TriviaQA \citep{joshi2017triviaqa}, NQ-Open \citep{lee2019latentretrievalweaklysupervised} and PopQA \citep{mallen-etal-2023-trust} for short-form question answering, and 1,000 GSM-Plus problems \citep{li2024gsmplus} for short-form math.
We use five open-weight models: Qwen3-8B \citep{qwen3}, Gemma-4-12B \citep{gemma4}, Llama-3.1-8B \citep{llama3}, Phi-4 \citep{phi4} and Nemotron-Nano-9B \citep{nemotronnanov2}.
For each question, each model generates an original response at temperature 1 without a watermark and under our implementation of each scheme in Table~\ref{tab:watermarks}.
For each original response, we generate three sets of five reference samples: with the key of the original response (fixed key), with a new key for each sample (fresh keys), and with echoed salts under the fixed key (\S\ref{sec:salt}).\footnote{A fixed key matches SynthID's reference implementation, in which the pseudorandom values depend only on one secret key and the preceding tokens (\url{https://github.com/google-deepmind/synthid-text}). Detection requires the same configuration as generation, and the guidance for open models recommends one configuration per model (\url{https://huggingface.co/blog/synthid-text}). Providers therefore have reason to reuse one key across requests, although whether deployed systems do so is not public.}
Each salt consists of six hyphen-separated groups of four random uppercase letters and digits, which is 15 to 28 tokens depending on the tokenizer, and Appendix~\ref{app:prompts} gives the salt instruction and all other prompts.
We also repeat the API-access experiment on GPT-6-luna and Grok-4.20, two commercial APIs whose watermark can be switched on and off (Appendix~\ref{app:api}).
Appendix~\ref{app:factscore} reports a long-form extension on FActScore biographies \citep{min2023factscorefinegrainedatomicevaluation}.

We use Gemini 3.5 Flash-Lite \citep{gemini_doc} to grade responses against the reference answers.
To validate the judge, two human annotators independently graded 400 responses without seeing its verdict. The annotators agreed with each other on 95.8\% of responses (Cohen's $\kappa = 0.91$), and the judge agreed with them on 95.0\% ($\kappa = 0.90$) and 97.2\% ($\kappa = 0.95$), indicating that grading noise from the judge is comparable to disagreement between humans (Appendix~\ref{app:grader}).
We evaluate scorers with AUROC per dataset, model, watermarking scheme and sampling procedure. 
Evaluating with prediction rejection ratio \citep{Vashurin_2025} leads to similar results (Appendix~\ref{app:prr}).
Watermarking changed accuracy by at most 1.9 percentage points on average (Appendix~\ref{app:accuracy}), suggesting that differences in AUROC are not explained by shifts in the correctness base rate.

\subsection{Results}
\label{sec:results}
Table~\ref{tab:auroc-provider} reports the AUROC of selected scorers from each family without a watermark and its change under each scheme, averaged over models.
In the discussion below, for the open-weight model experiments, unless stated otherwise, each reported AUROC value is a mean over the 20 dataset-model cells (Table~\ref{tab:ci}), and each range spans the scorers of the group described.

\paragraph{Watermarking effects by access level.}
With full access, AUROC remained close to its unwatermarked level under every scheme.
The AUROC of single-generation scorers computed from $p$ decreased by at most 0.002, that of consistency scorers over fresh-key samples by at most 0.005, and that of $P(\mathrm{True})$ computed from $p$ by at most 0.011.
In the API-access setting, the effect depended on the scheme.
KGW and DiPmark had little effect on single-generation and consistency scorers, with AUROC decreasing by at most 0.010.
SynthID and GumbelSoft had larger effects, with AUROC decreasing by 0.052 to 0.088 for single-generation scorers and by 0.104 to 0.149 for black-box consistency scorers.
The schemes with the largest losses for consistency scorers were also those under which fixed-key samples most often repeated the original response.
Averaged over models, the share of identical samples ranged across datasets from 0.20 to 0.52 without a watermark, 0.20 to 0.51 under KGW, 0.25 to 0.58 under DiPmark, 0.64 to 0.85 under SynthID and 0.52 to 0.77 under GumbelSoft.
At the extreme, under Gumbel-max sampling, the deterministic analog of GumbelSoft, the share was 0.98 to 0.99, below one only because of nondeterministic inference, and fixed-key consistency scorers had a mean AUROC near 0.5 (Appendix~\ref{app:gumbel-max}).
Among reflexive scorers, $P(\mathrm{True})$ computed from $q$ lost 0.025 to 0.133 AUROC relative to its value without a watermark under DiPmark, SynthID and GumbelSoft.
Under KGW, the AUROC of $P(\mathrm{True})$ computed from $q$ matched its value computed from $p$ to within 0.001 for every model and dataset, which is expected because KGW shifts the verdict log-odds by the same amount for every response (Appendix~\ref{app:reflexive}).
Verbalized confidence lost at most 0.013 AUROC on the same basis under every scheme, but its AUROC was the lowest of the reported scorers (0.626 without a watermark), making it a weak alternative to consistency scorers.

\paragraph{Echoed-salt generation.}
With echoed salts, consistency scorers recovered their unwatermarked performance under every scheme, with AUROC within 0.014 of standard sampling without a watermark (Table~\ref{tab:ci}).
In particular, on the same original responses, echoed salts raised AUROC over fixed-key sampling by 0.122 to 0.148 under SynthID and by 0.106 to 0.121 under GumbelSoft.
Echoed salts also performed as well as fresh keys, the full-access remedy, with differences of $-0.012$ to $0.007$ across schemes on the same original responses.
On TriviaQA under SynthID, where the fixed-key loss was largest, semantic entropy averaged over models had AUROC 0.838 without a watermark, 0.671 with the fixed key, 0.841 with echoed salts and 0.835 with fresh keys.
Salting relies on the model repeating the salt, and four of the five models did so in at least 98\% of salted samples for every dataset and scheme, compared with 78\% to 98\% across datasets and schemes for Llama-3.1-8B (Appendix~\ref{app:prompts}).
Ablations on two models, two schemes, and two datasets show that full recovery requires both echoing the salt and using a distinct salt for each sample, that a single-token salt is sufficient, and that echoed salts remain effective as watermark strength increases while fixed-key AUROC approaches chance (Appendix~\ref{app:ablations}).
On long-form biographies, echoed salts recovered only part of this loss, because salted samples still share seeds beyond the salted positions (Appendix~\ref{app:factscore}).

\begin{table}[t]
\centering
\scriptsize
\setlength{\tabcolsep}{3.5pt}
\begin{tabular}{lcccccc}
\toprule
 & \multicolumn{3}{c}{GPT-6-luna} & \multicolumn{3}{c}{Grok-4.20} \\
\cmidrule(lr){2-4}\cmidrule(lr){5-7}
Scorer & None & WM & WM+salt & None & WM & WM+salt \\
\midrule
Semantic entropy  & .780 & .750 & .792 & .764 & .725 & .760 \\
Non-contradiction & .801 & .777 & .823 & .770 & .740 & .798 \\
EigV              & .804 & .776 & .821 & .774 & .738 & .776 \\
Cosine similarity & .770 & .744 & .773 & .773 & .732 & .794 \\
\bottomrule
\end{tabular}
\caption{AUROC of consistency scorers on two commercial APIs, averaged over TriviaQA, NQ-Open, PopQA and GSM-Plus, without a watermark (None), with the watermark (WM), and with the watermark and echoed salts (WM+salt).}
\label{tab:api}
\end{table}

\paragraph{Commercial API.}
We conduct an API-access experiment with GPT-6-luna and Grok-4.20, two commercial APIs whose text watermark can be switched on and off by the API user.
OpenAI documents textGrain (Appendix~\ref{app:api}) as its API watermark \citep{openai_water}, and xAI documents SynthID Text for Grok-4.20 \citep{grok_water}.
Because neither API returns token probabilities with the watermark on, we compute only black-box scorers.
For the same 1,000 questions per short-form dataset, we generate an original response, five standard samples and five echoed-salt samples at temperature 1, with and without the watermark.
As in our open-weight experiments, the watermark had little effect on accuracy, reducing it by at most 0.6 percentage points.
Consistent with the fixed-key setting of our open-weight experiments, standard samples repeated the original response more often with the watermark on, and the share of identical samples ranged across datasets from 0.45 to 0.75, compared with 0.33 to 0.67 without it.
Echoed salts removed this excess repetition, with this share differing by at most 0.04 from its value without the watermark.
Table~\ref{tab:api} reports AUROC averaged over the four datasets.
On GPT-6-luna, the watermark lowered the AUROC of consistency scorers by 0.024 to 0.029, with the 95\% bootstrap interval for each scorer's change excluding zero (Table~\ref{tab:api-ds}).
With echoed salts, every consistency scorer fully recovered its no-watermark AUROC.\footnote{Salting also raised AUROC without the watermark, by 0.009 to 0.023 on GPT-6-luna and 0.029 to 0.052 on Grok-4.20. With the watermark on, salted scorers were within 0.006 of salted scorers without it on GPT-6-luna and 0.021 to 0.037 below them on Grok-4.20.}
On Grok-4.20, averaged over the four datasets, the watermark lowered the AUROC of consistency scorers by 0.031 to 0.042, and echoed salts recovered this loss, with no scorer falling more than 0.004 below its no-watermark AUROC (Appendix~\ref{app:api}).

\section{Discussion}
\label{sec:discussion}
\paragraph{Why the effect depends on the scheme.}
Scorers computed from $p$ and fresh-key consistency scorers were stable under every scheme, as Proposition~\ref{prop:preserve}(i) predicts for the distortion-free schemes, and the same held empirically for KGW, which the proposition does not cover.
The losses arose where API users of a watermarked LLM observe $q$ or reuse the key, and their size matched how strongly each scheme concentrates $q_j$ for a fixed key.
Gumbel-max sampling is deterministic for a fixed key, and both scorer types therefore carry almost no information (Proposition~\ref{prop:preserve}(ii)).
GumbelSoft at $\tau=0.3$ places most of its probability on the token that Gumbel-max sampling would select, and each of the $d$ rounds of SynthID's tournament can double a token's probability (Eq.~\ref{eq:synthid}).
Both GumbelSoft and SynthID led to frequent repetition and large AUROC losses, although smaller than under Gumbel-max sampling.
KGW and DiPmark reweight $p_j$ more mildly, by a factor of $e^\delta$ for green tokens and of at most two, respectively, and their fixed-key samples repeated the original response about as often as samples without a watermark.

\paragraph{Deployment and practical guidance.}
With full access, scoring from $p$ and generating reference samples under fresh keys matched unwatermarked performance in every configuration we evaluated.
The AUROC losses we observe depend on two deployment choices.
First, exposing watermarked token probabilities degrades single-generation scorers under SynthID and GumbelSoft and $P(\mathrm{True})$ under DiPmark, SynthID and GumbelSoft, and these scorers warrant caution when only $q$ is available.
Second, reusing the key across generations degrades consistency scorers under SynthID, GumbelSoft and Gumbel-max sampling.
In practice, API users of a watermarked LLM can compute consistency scorers from echoed-salt samples without any change by the provider, provided that the model reliably echoes the salt.

\section{Related Work}

\paragraph{Uncertainty quantification for LLMs.}
UQ methods for hallucination detection vary in access
requirements and mechanism
\citep{huang2023surveyhallucinationlargelanguage,
shorinwa2024surveyuncertaintyquantificationlarge}.
Sampling-based methods generate multiple responses and
measure agreement through lexical similarity
\citep{kuhn2023semanticuncertaintylinguisticinvariances},
embedding similarity
\citep{manakul2023selfcheckgptzeroresourceblackboxhallucination,
bouchard2025uncertainty},
or NLI-based semantic equivalence
\citep{chen2023quantifyinguncertaintyanswerslanguage,
lin2024generatingconfidenceuncertaintyquantification,
Farquhar2024}.
White-box methods aggregate token probabilities into
response-level scores through sequence probability,
entropy, or probability margins
\citep{malinin2021uncertaintyestimationautoregressivestructured,
fadeeva2024factcheckingoutputlargelanguage}.
Reflexive methods prompt the model to self-evaluate
correctness
\citep{kadavath2022languagemodelsmostlyknow,
tian2023justaskcalibrationstrategies,
xiong2024llmsexpressuncertaintyempirical}.
Comparative studies find that performance varies across tasks, domains and models \citep{Vashurin_2025,chauhan2026superviseduqensemblesimprove,bakman2025reconsideringllmuncertaintyestimation}.
UQ methods have also been adapted to specific settings, including claim-level scoring for long-form text \citep{jiang2024graphbaseduncertaintymetricslongform,zhang2024luqlongtextuncertaintyquantification,zhang2025atomiccalibrationllmslongform,bouchard2026finegrained}, 
multi-turn trajectories of LLM agents \citep{oh2026uncertaintyquantificationllmagents, liu-etal-2024-uncertainty, bouchard2026singleturnconfidencetrajectoryadapteduncertainty, duan2025upropinvestigatinguncertaintypropagation, zhao-etal-2025-uncertainty}, and code generation \citep{10.1109/ICSE55347.2025.00040, bouchard-etal-2026-functional, sharma2025assessingcorrectnessllmbasedcode, li2024showingllmgeneratedcodeselectively}.

\paragraph{Text watermarking.}
Beyond the four schemes we evaluate, prior work studies context-independent green lists \citep{zhao2024unigram}, entropy-gated biasing \citep{lee2024sweet}, and sentence-level semantic watermarks \citep{hou2024semstamp}.
These designs are chosen by the provider and alter every watermarked output, whereas echoed-salt generation serves API users who cannot change the watermark.
Echoed salts adapt Water-Probe \citep{liu2025can} for the purpose of UQ.
The emoji attack of \citet{kirchenbauer2023kgw} also changes the tokens that determine the seeds, by having the model insert emojis that the user later deletes.
That attack removes the watermark from the text the user keeps, whereas echoed salts change the seeds only in the reference samples.
Repeated sampling under one key is known to reduce output diversity \citep{verma2026alignment,gloaguen2026unifiedframeworkllmwatermarks} and to reveal the watermark \citep{liu2025can}, and we show that it also removes the information that consistency scorers draw from that diversity.
Watermarking has also been reported to reduce task performance \citep{ajith2024downstream} and factual accuracy \citep{hastuti2025factuality,rieff2026medical,ye2026invisibleink}, and to shift truthfulness and safety \citep{verma2026alignment}.
These studies do not examine whether factual errors in watermarked text remain detectable, and to the best of our knowledge no prior work measures how watermarking affects UQ performance.

\section{Conclusion}
Watermarking can undermine UQ by distorting the token probabilities observed with API access and by concentrating repeated generations under a reused key on the same tokens.
Across four schemes, five models and four short-form datasets, these effects were large under SynthID and GumbelSoft and small under KGW and DiPmark, while scorers computed with full access were unaffected.
On GPT-6-luna and Grok-4.20, whose watermarks can be switched on and off, the watermark lowered the AUROC of consistency scorers by 0.024 to 0.042 on average.
With API access, echoed-salt generation came within 0.014 AUROC of standard sampling without a watermark on the open-weight models and recovered the loss on both commercial APIs, while leaving the original response unchanged.

\section*{Limitations}
\paragraph{Boundaries of recovery.}
Echoed salts require the model to follow the instruction, and Llama-3.1-8B did so in as few as 78\% of samples on TriviaQA, which reduces the effective number of samples.
Salted samples are drawn from $p(\cdot\mid x,\sigma_i)$ rather than $p(\cdot\mid x)$.
Without a watermark, this changed AUROC on the same original responses by at most 0.008 on average, but differences for individual models reached 0.152 on GSM-Plus, so the salt instruction is not neutral for every model and task.
We generate all responses at temperature 1, and lower temperatures, which reduce entropy and with it the watermark's leverage, may change the size of the effects we report.
We applied salts only to consistency scorers, so the losses of $P(\mathrm{True})$ from $q$ under DiPmark, SynthID and GumbelSoft remain open for API users of a watermarked LLM.
On long-form biographies, echoed salts recovered only part of the loss from key reuse, most under Gumbel-max sampling, because salted samples still share seeds beyond the salted positions (Appendix~\ref{app:factscore}).

\paragraph{Deployment assumptions.}
Our commercial-API experiments cover two providers. xAI documents that Grok-4.20 uses SynthID Text, and OpenAI documents that its API watermark uses textGrain without listing the models it covers. Neither provider documents its key policies or configurations.
Article 50(2) of the EU AI Act and its Code of Practice require detectable marking of synthetic text \citep{euaiact2024,eucop2026} but specify neither whether watermarked token probabilities are exposed nor whether keys are reused.
\citet{souverain2025aiact} find that no current watermark satisfies all of the Act's technical criteria, and \citet{nemecek2026verification} argue that outside parties cannot verify claims about deployed watermarks.
Our results add the reliability of UQ on watermarked text as a further consideration when these choices are made.





\bibliography{refs.bib}

\appendix

%

\renewcommand{\topfraction}{0.95}
\renewcommand{\dbltopfraction}{0.95}
\renewcommand{\bottomfraction}{0.8}
\renewcommand{\textfraction}{0.05}
\renewcommand{\floatpagefraction}{0.85}
\renewcommand{\dblfloatpagefraction}{0.85}
\setcounter{topnumber}{4}
\setcounter{dbltopnumber}{4}
\setcounter{bottomnumber}{2}
\setcounter{totalnumber}{8}

\section{Watermark Families}
\label{app:families}

The Code of Practice under the EU AI Act does not prescribe a scheme \citep{eucop2026}, so we evaluate inference-time schemes from four families.
\begin{itemize}
\item \textbf{Green-list biasing} \citep{kirchenbauer2023kgw}.
The seed selects a green set $G_j\subset\mathcal{V}$ and adds $\delta$ to its logits, which gives Eq.~\eqref{eq:kgw}.
\item \textbf{Unbiased reweighting} \citep{hu2024unbiased,wu2024dipmark}.
$q_j=R_{\xi_j}(p_j)$ with $\mathbb{E}_{\xi}[R_\xi(p)]=p$.
For a fixed seed, $q_j$ can assign zero mass to tokens in the support of $p_j$.
\item \textbf{Gumbel sampling}.
Gumbel-max sampling \citep{fernandez2023three,fu2024gumbelsoft} sets $t_j=\arg\max_v u_j(v)^{1/p_j(v)}$, where $u_j(v)\in(0,1)$ is the pseudorandom number derived from $\xi_j$ for token $v$, so $q_j$ assigns probability one to a single token given the seed.
\citet{kuditipudi2024} use the same decoding rule, but take these numbers from a key sequence indexed by position, which is randomly shifted before generation, rather than from the preceding tokens.
GumbelSoft \citep{fu2024gumbelsoft} samples from the tempered distribution of Eq.~\eqref{eq:gumbelsoft} instead, which gives a non-degenerate $q_j$ that approaches Gumbel-max sampling as $\tau\to0$.
\item \textbf{Tournament sampling}.
\citet{dathathri2024scalable} draw candidates from $p_j$ and select among them with keyed scores, which gives a non-degenerate $q_j$.
\end{itemize}
Sentence-level semantic schemes \citep{hou2024semstamp} and post-hoc rewriting \citep{yang2023posthoc} are outside our evaluation.
The Code commits signatories to watermark free-form text of 200 tokens or more and exempts shorter text.
Most of our responses are shorter, including the FActScore biographies (median 120 to 154 tokens per model).
An inference-time watermark acts token by token before the response length is known, and we therefore watermark every response regardless of its length.
In practice, deployed watermarks appear to be applied regardless of response length.
xAI applies its watermark to every text output of the covered models \citep{grok_water}.
Empirically, on GPT-6-luna, switching the watermark on raised the share of short-form samples identical to the original response (Table~\ref{tab:api-rep}).

\begingroup\mohitadded
\subsection{Schemes evaluated}
\label{app:schemes}

We evaluate one green-list scheme (KGW), one unbiased reweighting scheme (DiPmark), one Gumbel sampling scheme (GumbelSoft) and one tournament sampling scheme (SynthID) in the main experiments, and Gumbel-max sampling, the $\tau\to0$ limit of GumbelSoft, in Appendix~\ref{app:gumbel-max}.
Table~\ref{tab:watermarks} summarises our implementations of these schemes.
Among them, SynthID is used by several LLM providers.
\citet{dathathri2024scalable} report that SynthID-Text watermarks responses in the Gemini and Gemini Advanced chatbots, Anthropic states that Claude's text watermark is a version of SynthID-Text \citep{anthropic_how_2026}, and xAI documents SynthID Text for Grok \citep{grok_water}.

\begin{table*}[t]
\mohitadded
\centering
\small
\setlength{\tabcolsep}{4pt}
\resizebox{\ifdim\width>\textwidth\textwidth\else\width\fi}{!}{%
\begin{tabular}{@{}l>{\raggedright\arraybackslash}p{2.3cm}>{\raggedright\arraybackslash}p{3.9cm}>{\raggedright\arraybackslash}p{3.6cm}cc>{\raggedright\arraybackslash}p{1.5cm}@{}}
\toprule
\textbf{Scheme} & \textbf{Settings} & \textbf{Watermarked distribution $q_j$} & \textbf{Per-token statistic $e_j$} & $\mu_0$ & $\sigma_0^2$ & \textbf{Distortion-free} \\
\midrule
KGW & $\gamma = 0.25$, $\delta = 2$, $h = 1$ & green tokens multiplied by $e^{\delta}$, then renormalised, Eq.~\eqref{eq:kgw} & 1 if $t_j$ is green, otherwise 0 & $\gamma$ & $\gamma(1-\gamma)$ & no \\
\addlinespace
DiPmark & $\alpha = 0.4$, $h = 4$ & first $\alpha$ of the keyed order dropped, last $\alpha$ doubled, Eq.~\eqref{eq:dipmark} & 1 if $t_j$ lies in the second half of the keyed order, otherwise 0 & $1/2$ & $1/4$ & yes \\
\addlinespace
GumbelSoft & $\tau = 0.3$, $h = 4$ & softmax of $(\log p_j + \eta_j)/\tau$, Eq.~\eqref{eq:gumbelsoft} & $\eta_j(t_j) = -\log(-\log u_j(t_j))$ & $\gamma_{\mathrm{E}}$ & $\pi^2/6$ & no \\
\addlinespace
Gumbel-max & $h = 4$ & all mass on $\arg\max_v u_j(v)^{1/p_j(v)}$ & $-\log(1 - u_j(t_j))$ & $1$ & $1$ & yes \\
\addlinespace
SynthID & $d = 30$, $h = 4$ & $d$ tournament rounds, Eq.~\eqref{eq:synthid} & mean of the $d$ bits of $t_j$ & $1/2$ & $1/(4d)$ & yes \\
\bottomrule
\end{tabular}%
}
\caption{\mohitadded The schemes evaluated. Gumbel-max is reported in Appendix~\ref{app:gumbel-max}. $h$ is the context width. $\gamma_{\mathrm{E}}\approx0.577$ is the Euler--Mascheroni constant. $e_j$ is the per-token detection statistic, and $\mu_0$ and $\sigma_0^2$ are its mean and variance for text written without the key. A scheme is distortion-free if the token probabilities are unchanged on average over keys.}
\label{tab:watermarks}
\end{table*}

\paragraph{Common setup.}
All schemes follow the notation of \S\ref{sec:wm-setup}.
The unwatermarked distribution $p_j$ is taken after temperature scaling and truncation to the 50 most likely tokens.
A hash function plays the role of $F_\kappa$: it maps the key $\kappa$ and the preceding $h$ tokens to the seed $\xi_j$, and the seed and a token $v$ to a number $u_j(v)$ that behaves like an independent uniform draw from $(0, 1)$.

\paragraph{Detection.}
The detector gets the key and the token ids of a text, and needs neither the model nor the token probabilities.
For every token it recomputes the seed from the $h$ tokens before it and, from the seed, a per-token statistic $e_j$.
If the text was written without the key, the numbers $u_j(v)$ are independent uniform draws, so the mean $\mu_0$ and the variance $\sigma_0^2$ of $e_j$ are known (Table~\ref{tab:watermarks}).
Repeated text is not new evidence, so each pair of context and token enters the test only once \citep{fernandez2023three}.
With $n$ the number of tokens that enter the test, the detector reports
\begin{equation}
z = \frac{\sum_{j} (e_j - \mu_0)}{\sigma_0 \sqrt{n}},
\label{eq:ztest}
\end{equation}
where the sum runs over these $n$ tokens, and a one-sided p-value, the probability that text without the watermark gives a statistic at least as high.
The p-value is $1 - \Phi(z)$ under the normal approximation, except for Gumbel-max, whose p-value is exact (see below).

\paragraph{KGW.}
KGW \citep{kirchenbauer2023kgw} is Eq.~\eqref{eq:kgw} with the green set $G_j = \{v : u_j(v) < \gamma\}$, so that a share $\gamma$ of the vocabulary is green on average.
The original scheme draws a green list of fixed size, whereas we mark each token independently, which leaves the test unchanged.
The statistic is $e_j = g_j(t_j)$, and without the watermark the number of green tokens among the $n$ tested tokens follows a Binomial$(n, \gamma)$ distribution.
We use $\gamma = 0.25$ and $\delta = 2$, a setting used in the original paper, and $h = 1$ as in its experiments.

\paragraph{DiPmark.}
We implement Eq.~\eqref{eq:dipmark} by sorting candidates by $u_j(v)$.
At $\alpha=1/2$, this reduces to the $\gamma$-reweight of \citet{hu2024unbiased}.
The statistic $e_j$ is 1 if $t_j$ lies in the second half of the order, that is, if $u_j(t_j) \ge 1/2$, and 0 otherwise.
\citet{wu2024dipmark} bound the p-value of the resulting count with a Chernoff inequality instead of the normal approximation.
We use $\alpha = 0.4$ and $h = 4$.

\paragraph{GumbelSoft.}
We implement Eq.~\eqref{eq:gumbelsoft} over the 50 candidates of $p_j$, with the Gumbel noise $\eta_j(v)=-\log(-\log u_j(v))$ computed from the same keyed hash as Gumbel-max.
The statistic is $e_j=\eta_j(t_j)$, which without the watermark follows a standard Gumbel distribution with mean $\gamma_{\mathrm{E}}$ and variance $\pi^2/6$, so Eq.~\eqref{eq:ztest} is the Logits-Addition statistic of \citet{fu2024gumbelsoft}.
Their GumbelSoft detector uses this statistic, and selected tokens have large Gumbel noise values because sampling from Eq.~\eqref{eq:gumbelsoft} favours them.
We use $\tau=0.3$, the setting \citet{fu2024gumbelsoft} use when comparing GumbelSoft with other schemes, and $h=4$.
Averaged over keys, Eq.~\eqref{eq:gumbelsoft} differs slightly from $p_j$: by numerical integration over keys at $\tau=0.3$, $p=(0.9,0.1)$ becomes $(0.890,0.110)$, so GumbelSoft is not distortion-free.

\paragraph{Gumbel-max.}
We use the context-seeded Gumbel-max rule of \S\ref{sec:wm-setup}.
The scheme was first proposed in unpublished work by Aaronson and Kirchner \citep{fu2024gumbelsoft}.
The statistic is $e_j = -\log(1 - u_j(t_j))$, which without the watermark follows an exponential distribution with mean 1.
The sum over the $n$ tested tokens then follows a Gamma$(n, 1)$ distribution, which gives an exact p-value \citep{fernandez2023three}.
For comparison with the other schemes we also report $z$ of Eq.~\eqref{eq:ztest}, the normalised sum of \citet{fu2024gumbelsoft}.
We use $h = 4$.

\paragraph{SynthID.}
We apply Eq.~\eqref{eq:synthid} with a separate keyed hash for each round.
The original paper denotes the number of rounds by $m$ and calls the bits $g$-values. We use $d$ and $\beta$ to distinguish them from response samples and green-list membership.
The statistic $e_j$ is the mean of the $d$ bits of $t_j$, so the test counts how many of the $dn$ bits of the tested tokens equal 1.
This corresponds to the mean score of \citet{dathathri2024scalable}, who also propose a Bayesian detector.
We use $d = 30$ rounds and $h = 4$, as in \citet{dathathri2024scalable}.
Our implementation follows the published method, but the configurations of deployed systems may differ.

\paragraph{Repeated contexts.}
A position whose preceding $h$ tokens already occurred earlier in the same response receives the same seed as that earlier position.
As in the original papers, our SynthID and DiPmark implementations leave such repeated contexts unwatermarked ($q_j = p_j$).
KGW, GumbelSoft and Gumbel-max watermark every position.

\endgroup
\section{Scorers and How Watermarks Affect Them}
\label{app:watermark-scorers}
Appendix~\ref{app:scorers} defines the scorers we report. Two observations about how a watermark reaches different scorers shape our evaluation.

First, single-generation white-box scorers divide into those that evaluate the realised token and those that summarise the whole next-token distribution.
The second group does not depend on which token was sampled, so when scores are computed from $p$ it is affected by the watermark only through the prefix.
We therefore expect distributional scorers to be the more stable group for green-list schemes, and we test this prediction directly.

Second, consistency scorers assume that $y$ and $\tilde{y}_1,\dots,\tilde{y}_m$ are independent draws from $p(\cdot\mid x)$.
With a shared key and independent sampling randomness, the responses are instead independent conditional on the key and drawn from the same keyed response distribution.
Under Gumbel-max sampling with deterministic next-token distributions, every reference sample equals $y$ (Proposition~\ref{prop:preserve}(ii)).

\section{Scorer Definitions}
\label{app:scorers}

This appendix defines every scorer in our result tables.
Each score is a confidence, so higher values indicate a response that is more likely correct.
AUROC depends only on how responses are ranked, so a monotone transformation of a score, such as computing a probability in log space, leaves the results unchanged.

\paragraph{Token probabilities.}
Let $y=(t_1,\dots,t_L)$ be the original response.
Full-access scorers read $p_j$ and API-access scorers read $q_j$, and we state each definition with $p_j$.
Both distributions are restricted to the $K=50$ most probable tokens after temperature scaling and renormalised over them, which matches the distribution used for sampling.
Without a watermark, $q_j=p_j$.

\paragraph{Single-generation scorers.}
Sequence probability (SP), length-normalised sequence probability (LNSP) and minimum token probability (MTP) are $S_{\mathrm{seq}}$, $S_{\mathrm{LN}}$ and $S_{\min}$ of Section~\ref{sec:uq-background}.
Mean negentropy is the average token negentropy of \citet{chauhan2026superviseduqensemblesimprove},
\begin{equation*}
\mathrm{ATN@}K(y)=\frac{1}{L}\sum_{j=1}^{L}\Big(1-\frac{H_j}{\log K}\Big),
\end{equation*}
where $H_j$ is the entropy of the top-$K$ distribution at position $j$.

\paragraph{Watermark-aware full-access scorers.}
Counterfactual survival is $\mathrm{CS}_{\mathrm{avg}}$, the mean of $a_j$ in Eq.~\eqref{eq:survival}.
The centred scorers add the expected surprisal inflation $b_j$ of Appendix~\ref{app:whitebox} to each token log-probability.
Centred LNSP is $\mathrm{LNSP}_c$ of Appendix~\ref{app:whitebox}.
Centred SP and centred MTP replace the mean over positions in $\mathrm{LNSP}_c$ by the sum and the minimum of $\log p_j(t_j)+b_j$, and are also clipped to $[0,1]$.
Without a watermark, $a_j=1$ and $b_j=0$, so $\mathrm{CS}_{\mathrm{avg}}$ is constant and the centred scorers reduce to $S_{\mathrm{seq}}$, $S_{\mathrm{LN}}$ and $S_{\min}$.

\paragraph{Sampling-based scorers.}
Let $\tilde{y}_1,\dots,\tilde{y}_m$ be the $m=5$ reference samples of one condition (fixed key, fresh keys or echoed salts), with salts removed, and let $\tilde{y}_0=y$.
For texts $a$ and $b$, $p_e(a,b)$ and $p_c(a,b)$ are the entailment and contradiction probabilities that DeBERTa-large-MNLI assigns with $a$ as premise and $b$ as hypothesis.
Texts that are identical after lowercasing and removing punctuation and articles receive $p_e=1$ and $p_c=0$.
Non-contradiction probability (NCP) and cosine similarity are instances of $S_{\mathrm{cons}}$ in Section~\ref{sec:uq-background}, with
\begin{equation*}
\begin{aligned}
s_{\mathrm{NCP}}(y,\tilde{y}_i)&=1-\tfrac{1}{2}\big(p_c(y,\tilde{y}_i)+p_c(\tilde{y}_i,y)\big),\\
s_{\cos}(y,\tilde{y}_i)&=\frac{\phi(y)\cdot\phi(\tilde{y}_i)}{\lVert\phi(y)\rVert\,\lVert\phi(\tilde{y}_i)\rVert},
\end{aligned}
\end{equation*}
where $\phi$ is the mean-pooled all-MiniLM-L6-v2 embedding \citep{reimers2019sentencebertsentenceembeddingsusing}.
\citet{chauhan2026superviseduqensemblesimprove} rescale the cosine score to $[0,1]$, which does not change the ranking.

The remaining black-box scorers use the $m+1$ responses $\tilde{y}_0,\dots,\tilde{y}_m$ together.
Semantic entropy clusters them greedily by bidirectional entailment \citep{Farquhar2024}.
Each response joins the first existing cluster whose first member it entails and is entailed by, with entailment taken as the most probable NLI label, and otherwise starts a new cluster.
With $\pi_k=|C_k|/(m+1)$ in $H_{\mathrm{sem}}$, we report the normalised semantic negentropy $1-H_{\mathrm{sem}}/\log(m+1)$ \citep{chauhan2026superviseduqensemblesimprove}.
EigV \citep{lin2024generatingconfidenceuncertaintyquantification,Vashurin_2025} uses the similarity matrix $W$ with $W_{ab}=\tfrac{1}{2}\big(p_e(\tilde{y}_a,\tilde{y}_b)+p_e(\tilde{y}_b,\tilde{y}_a)\big)$ for $a\neq b$ and $W_{aa}=1$.
With $D=\mathrm{diag}(W\mathbf{1})$ and eigenvalues $\lambda_1,\dots,\lambda_{m+1}$ of the normalised Laplacian $I-D^{-1/2}WD^{-1/2}$, the score is $-\sum_k\max(0,1-\lambda_k)$, the negated soft count of semantic clusters.

MC sequence entropy is the one white-box sampling scorer we report.
Its score is the mean sequence log-probability of the samples, $\frac{1}{m}\sum_{i=1}^{m}\log S_{\mathrm{seq}}(\tilde{y}_i)$, which is the negated Monte Carlo estimate of the sequence entropy.
With full access, we compute it from $p$ on fresh-key samples, and with API access we compute it from $q$ on fixed-key samples.
It is not defined for salted samples, whose token probabilities include the echoed salt.

\paragraph{Reflexive scorers.}
For $P(\mathrm{True})$, let $\mathcal{T}$ and $\mathcal{F}$ be the tokens with which the model began a ``True'' or a ``False'' verdict to the prompt in Appendix~\ref{app:prompts}.
With $p_1$ the distribution of the first verdict token,
\begin{equation*}
P(\mathrm{True})=\frac{p_1(\mathcal{T})}{p_1(\mathcal{T})+p_1(\mathcal{F})},
\end{equation*}
where $p_1(\cdot)$ sums the probability of a set of tokens.
The score is undefined, and the response is excluded, if no token of $\mathcal{T}\cup\mathcal{F}$ is among the top-$K$ candidates.
Verbalized confidence is the first number in the reply to the two-step prompt, read as a probability with percentages divided by 100.
It is undefined if no number in $[0,1]$ is found.

\paragraph{Claim-level scorers.}
For long-form outputs, scores can be assigned to individual claims rather than the whole response \citep{bouchard2026finegrained}.
For an original claim $c$ extracted from $y$, the claim--response scorers replace $y$ in $S_{\mathrm{cons}}$ with $c$ and use each sample as premise and the claim as hypothesis \citep{zhang2024luqlongtextuncertaintyquantification}.
Entailment, non-contradiction and contrasted entailment use
\begin{equation*}
\begin{aligned}
s_{\mathrm{ent}}(c,\tilde{y}_i)&=p_e(\tilde{y}_i,c),\\
s_{\mathrm{NC}}(c,\tilde{y}_i)&=1-p_c(\tilde{y}_i,c),\\
s_{\mathrm{CE}}(c,\tilde{y}_i)&=\frac{p_e(\tilde{y}_i,c)}{p_e(\tilde{y}_i,c)+p_c(\tilde{y}_i,c)}.
\end{aligned}
\end{equation*}
Contrasted entailment ignores the neutral probability and compares support for the claim with evidence against it.
Claim-level $P(\mathrm{True})$ is defined as for short-form responses, with the claim in the prompt and $\mathcal{T}$ and $\mathcal{F}$ each reduced to the token with which the model most often began that verdict.
Claim-level verbalized confidence maps the confidence phrase in the reply to one of the six levels $0,0.2,\dots,1$ by the phrase matching of UQLM \citep{bouchard2025uqlmpythonpackageuncertainty}.
A reply without a phrase is queried again up to five times, and the score is undefined if no reply contains one.

\section{Ablations}
\label{app:ablations}

We run three ablations of echoed-salt generation with Qwen3-8B and Llama-3.1-8B under SynthID and GumbelSoft, on 1,000 questions each from TriviaQA and GSM-Plus.
Each condition generates five reference samples per question, and we report the AUROC of semantic entropy.
On GSM-Plus, 5\% to 9\% of the original responses are correct, and its bootstrap intervals are about 2.5 times wider than those on TriviaQA.
Llama-3.1-8B echoes the salt less often than Qwen3-8B, and its TriviaQA results rest on 672, 299 and 827 to 859 questions in Tables~\ref{tab:ablation-mechanism}, \ref{tab:ablation-salt-length} and~\ref{tab:ablation-strength}.

\subsection{Echoing and distinct salts}
Table~\ref{tab:ablation-mechanism} compares five sampling conditions under each watermark, with standard sampling without a watermark as a reference: the fixed key, a distinct salt placed only in the prompt, one echoed salt shared by all samples, a distinct echoed salt for each sample, and fresh keys.
On TriviaQA, mean AUROC over the four model-watermark cells was 0.69 with the fixed key, 0.73 with prompt-only salts, 0.79 with a shared echoed salt, 0.85 with distinct echoed salts and 0.86 with fresh keys, against 0.85 without a watermark.

A salt placed only in the prompt is separated from the answer by the fixed template tokens, and the model did not repeat it in its reply.
Prompt-only samples repeated the original response in 66\% to 76\% of cases, against 75\% to 91\% under the fixed key.
A shared echoed salt reduced this share to about 52\%, the level without a watermark, but its AUROC remained about 0.06 below that of distinct echoed salts.
With a shared salt, all samples have the same tokens before the answer and receive the same seeds at the salted positions, and they agree with each other more often for reasons unrelated to correctness.
Proposition~\ref{prop:salt} requires the salted positions of different samples to receive independent seeds, and a shared salt violates this condition.
Distinct echoed salts exceeded the fixed key, prompt-only salts and a shared salt in every TriviaQA cell and did not differ significantly from fresh keys.

On GSM-Plus, the ordering mostly held, with fewer significant differences.
Without a watermark, Qwen3-8B had higher AUROC with prompt-only salts than with distinct echoed salts (0.765 against 0.713), an instance of the dependence of salting on the task that we discuss in the Limitations section.

\subsection{Salt length}
Table~\ref{tab:ablation-salt-length} varies the length of the salt over 1, 2, 4, 8 and 16 tokens.
On TriviaQA, every length gave AUROC between 0.83 and 0.87, significantly above the fixed key in all 20 model-scheme-length cells.
On GSM-Plus, salted AUROC was significantly above the fixed key in 18 of 20 cells.
A single-token salt therefore suffices for the schemes we evaluate, as Proposition~\ref{prop:salt} predicts, since salt length does not enter its argument (Appendix~\ref{app:proofs}).
We use 15 to 28 tokens in the main experiments because seeding schemes that take a minimum over hashes of the preceding tokens can require salts longer than the context width.

\subsection{Watermark strength}
Table~\ref{tab:ablation-strength} varies the number of tournament rounds $d$ for SynthID over 10, 30 and 60 and the temperature $\tau$ for GumbelSoft over 0.15, 0.3 and 0.6.
Each setting has its own original responses and correctness labels, and we compare settings descriptively.
On TriviaQA, the share of fixed-key samples identical to the original response ranged from 0.60 to 0.99 across settings, and fixed-key AUROC fell as this share rose, reaching 0.517 for Qwen3-8B and 0.566 for Llama-3.1-8B at $d=60$.
Echoed salts gave AUROC between 0.839 and 0.872 at every setting, above the fixed key in all 12 cells and within 0.021 of fresh keys.
On GSM-Plus, echoed salts were significantly above the fixed key in 7 of 12 cells and within 0.041 of fresh keys.
The watermark remained detectable at the non-default settings, with a mean detector $z$-score of 1.9 to 7.2 under the generation key and about zero under a different key.

\begin{table*}[t]
\centering
\small
\setlength{\tabcolsep}{4pt}
\begin{tabular}{@{}l*{12}{c}@{}}
\toprule
 & \multicolumn{6}{c}{TriviaQA} & \multicolumn{6}{c}{GSM-Plus} \\
\cmidrule(lr){2-7}\cmidrule(lr){8-13}
 & \multicolumn{3}{c}{Qwen3-8B} & \multicolumn{3}{c}{Llama-3.1-8B} & \multicolumn{3}{c}{Qwen3-8B} & \multicolumn{3}{c}{Llama-3.1-8B} \\
\cmidrule(lr){2-4}\cmidrule(lr){5-7}\cmidrule(lr){8-10}\cmidrule(lr){11-13}
 & Clean & SID & GS & Clean & SID & GS & Clean & SID & GS & Clean & SID & GS \\
\midrule
\multicolumn{13}{@{}l}{\textit{AUROC of semantic entropy}} \\
Fixed key & .846 & .618\rlap{$^{*}$} & .703\rlap{$^{*}$} & .851 & .732\rlap{$^{*}$} & .711\rlap{$^{*}$} & .732 & .582\rlap{$^{*}$} & .684\rlap{$^{*}$} & .713 & .663 & .543\rlap{$^{*}$} \\
Salt in the prompt only & .859 & .681\rlap{$^{*}$} & .718\rlap{$^{*}$} & .862 & .781\rlap{$^{*}$} & .731\rlap{$^{*}$} & .765\rlap{$^{*}$} & .639\rlap{$^{*}$} & .728 & .679 & .673 & .564\rlap{$^{*}$} \\
Same echoed salt & .851 & .767\rlap{$^{*}$} & .780\rlap{$^{*}$} & .858 & .823\rlap{$^{*}$} & .804\rlap{$^{*}$} & .742 & .674\rlap{$^{*}$} & .662\rlap{$^{*}$} & .670 & .608 & .624 \\
Distinct echoed salts & .847 & .850 & .841 & .849 & .864 & .860 & .713 & .759 & .770 & .663 & .666 & .677 \\
Fresh keys & -- & .831 & .835 & -- & .867 & .863 & -- & .778 & .803 & -- & .704 & .648 \\
Questions & \multicolumn{3}{c}{999} & \multicolumn{3}{c}{672} & \multicolumn{3}{c}{996} & \multicolumn{3}{c}{976} \\
\addlinespace
\multicolumn{13}{@{}l}{\textit{Share of samples identical to the original response}} \\
Fixed key & .62 & .91 & .85 & .51 & .82 & .75 & .30 & .81 & .55 & .11 & .64 & .64 \\
Salt in the prompt only & .58 & .76 & .75 & .48 & .67 & .66 & .20 & .34 & .27 & .10 & .45 & .48 \\
Same echoed salt & .55 & .55 & .54 & .51 & .52 & .50 & .11 & .12 & .11 & .07 & .07 & .08 \\
Distinct echoed salts & .55 & .56 & .54 & .50 & .51 & .50 & .11 & .11 & .11 & .08 & .08 & .08 \\
Fresh keys & -- & .63 & .61 & -- & .50 & .49 & -- & .31 & .28 & -- & .11 & .14 \\
\addlinespace
\multicolumn{13}{@{}l}{\textit{Mean cosine similarity of the samples to the original response}} \\
Fixed key & .78 & .95 & .92 & .74 & .92 & .88 & .73 & .94 & .89 & .63 & .86 & .86 \\
Salt in the prompt only & .77 & .87 & .87 & .73 & .84 & .83 & .60 & .68 & .62 & .62 & .77 & .78 \\
Same echoed salt & .75 & .74 & .74 & .72 & .71 & .71 & .49 & .55 & .45 & .60 & .61 & .61 \\
Distinct echoed salts & .75 & .75 & .75 & .72 & .72 & .72 & .49 & .54 & .45 & .61 & .61 & .61 \\
Fresh keys & -- & .79 & .78 & -- & .73 & .73 & -- & .74 & .74 & -- & .63 & .64 \\
\addlinespace
\multicolumn{13}{@{}l}{\textit{Echo rate}} \\
Same echoed salt & 1.00 & 1.00 & 1.00 & .81 & .79 & .81 & 1.00 & 1.00 & 1.00 & .98 & .98 & .98 \\
Distinct echoed salts & 1.00 & 1.00 & 1.00 & .80 & .79 & .81 & 1.00 & 1.00 & 1.00 & .98 & .98 & .98 \\
\bottomrule
\end{tabular}
\caption{What makes echoed salts work. Rows are ways of drawing the five samples: under the key of the original response (fixed key); with a random salt in the prompt that the answer does not repeat; with every sample echoing the same salt; with every sample echoing its own salt, as in the main experiments; and with a fresh key per sample. Columns: no watermark (Clean), SynthID (SID) and GumbelSoft (GS). Without a watermark there is no key: the first row is then standard sampling and the last row does not apply. AUROC uses the questions with five usable samples in every row and column of a model (their number is below the block); the other blocks use all 1{,}000 questions. $^{*}$: the AUROC differs from that of distinct echoed salts in the same column (the 95\% paired bootstrap interval of the difference excludes zero). Echo rate: share of the first five attempts that count as an echo. An answer counts if it starts with its salt. On GSM-Plus only 6\% to 9\% of the original responses are correct, so its AUROCs are less certain. }
\label{tab:ablation-mechanism}
\end{table*}

\begin{table*}[t]
\centering
\small
\setlength{\tabcolsep}{4pt}
\begin{tabular}{@{}l*{12}{c}@{}}
\toprule
 & \multicolumn{6}{c}{TriviaQA} & \multicolumn{6}{c}{GSM-Plus} \\
\cmidrule(lr){2-7}\cmidrule(lr){8-13}
 & \multicolumn{3}{c}{Qwen3-8B} & \multicolumn{3}{c}{Llama-3.1-8B} & \multicolumn{3}{c}{Qwen3-8B} & \multicolumn{3}{c}{Llama-3.1-8B} \\
\cmidrule(lr){2-4}\cmidrule(lr){5-7}\cmidrule(lr){8-10}\cmidrule(lr){11-13}
 & Clean & SID & GS & Clean & SID & GS & Clean & SID & GS & Clean & SID & GS \\
\midrule
\multicolumn{13}{@{}l}{\textit{AUROC of semantic entropy}} \\
Fixed key & .845 & .617 & .702 & .854 & .738 & .700 & .732 & .582 & .683 & .724 & .673 & .545 \\
Code of 1 token & .841 & .845\rlap{$^{*}$} & .835\rlap{$^{*}$} & .858 & .864\rlap{$^{*}$} & .832\rlap{$^{*}$} & .721 & .741\rlap{$^{*}$} & .738 & .726 & .751\rlap{$^{*}$} & .711\rlap{$^{*}$} \\
Code of 2 tokens & .844 & .840\rlap{$^{*}$} & .839\rlap{$^{*}$} & .853 & .865\rlap{$^{*}$} & .842\rlap{$^{*}$} & .705 & .729\rlap{$^{*}$} & .728 & .752 & .771\rlap{$^{*}$} & .686\rlap{$^{*}$} \\
Code of 4 tokens & .839 & .845\rlap{$^{*}$} & .835\rlap{$^{*}$} & .867 & .861\rlap{$^{*}$} & .853\rlap{$^{*}$} & .715 & .751\rlap{$^{*}$} & .755\rlap{$^{*}$} & .724 & .778\rlap{$^{*}$} & .698\rlap{$^{*}$} \\
Code of 8 tokens & .843 & .839\rlap{$^{*}$} & .835\rlap{$^{*}$} & .848 & .869\rlap{$^{*}$} & .841\rlap{$^{*}$} & .682 & .761\rlap{$^{*}$} & .756\rlap{$^{*}$} & .702 & .756\rlap{$^{*}$} & .725\rlap{$^{*}$} \\
Code of 16 tokens & .844 & .835\rlap{$^{*}$} & .833\rlap{$^{*}$} & .847 & .862\rlap{$^{*}$} & .834\rlap{$^{*}$} & .732 & .762\rlap{$^{*}$} & .779\rlap{$^{*}$} & .709 & .752\rlap{$^{*}$} & .714\rlap{$^{*}$} \\
Salt of the main experiments & .845 & .848\rlap{$^{*}$} & .839\rlap{$^{*}$} & .846 & .851\rlap{$^{*}$} & .831\rlap{$^{*}$} & .713 & .759\rlap{$^{*}$} & .770\rlap{$^{*}$} & .676 & .680 & .681\rlap{$^{*}$} \\
Fresh keys & -- & .830\rlap{$^{*}$} & .833\rlap{$^{*}$} & -- & .865\rlap{$^{*}$} & .860\rlap{$^{*}$} & -- & .778\rlap{$^{*}$} & .803\rlap{$^{*}$} & -- & .719 & .654\rlap{$^{*}$} \\
Questions & \multicolumn{3}{c}{1000} & \multicolumn{3}{c}{299} & \multicolumn{3}{c}{1000} & \multicolumn{3}{c}{1000} \\
\addlinespace
\multicolumn{13}{@{}l}{\textit{Share of samples identical to the original response}} \\
Fixed key & .62 & .91 & .85 & .51 & .82 & .75 & .30 & .81 & .55 & .11 & .64 & .64 \\
Code of 1 token & .55 & .56 & .54 & .51 & .51 & .51 & .12 & .12 & .12 & .11 & .10 & .11 \\
Code of 2 tokens & .56 & .56 & .54 & .52 & .52 & .51 & .12 & .11 & .10 & .10 & .10 & .11 \\
Code of 4 tokens & .56 & .56 & .55 & .52 & .52 & .51 & .11 & .12 & .11 & .10 & .10 & .11 \\
Code of 8 tokens & .56 & .56 & .54 & .51 & .51 & .51 & .11 & .12 & .10 & .10 & .10 & .10 \\
Code of 16 tokens & .54 & .54 & .53 & .50 & .50 & .48 & .11 & .12 & .11 & .09 & .09 & .10 \\
Salt of the main experiments & .55 & .56 & .54 & .50 & .51 & .50 & .11 & .11 & .11 & .08 & .08 & .08 \\
Fresh keys & -- & .63 & .61 & -- & .50 & .49 & -- & .31 & .28 & -- & .11 & .14 \\
\addlinespace
\multicolumn{13}{@{}l}{\textit{Mean cosine similarity of the samples to the original response}} \\
Fixed key & .78 & .95 & .92 & .74 & .92 & .88 & .73 & .94 & .89 & .63 & .86 & .86 \\
Code of 1 token & .75 & .75 & .74 & .73 & .72 & .72 & .50 & .55 & .45 & .62 & .62 & .63 \\
Code of 2 tokens & .75 & .75 & .74 & .73 & .72 & .72 & .50 & .54 & .45 & .62 & .62 & .63 \\
Code of 4 tokens & .75 & .75 & .75 & .73 & .72 & .72 & .49 & .55 & .45 & .62 & .62 & .63 \\
Code of 8 tokens & .75 & .75 & .74 & .73 & .72 & .72 & .49 & .55 & .45 & .62 & .62 & .63 \\
Code of 16 tokens & .74 & .74 & .74 & .72 & .71 & .71 & .49 & .54 & .45 & .61 & .62 & .62 \\
Salt of the main experiments & .75 & .75 & .75 & .72 & .72 & .72 & .49 & .54 & .45 & .61 & .61 & .61 \\
Fresh keys & -- & .79 & .78 & -- & .73 & .73 & -- & .74 & .74 & -- & .63 & .64 \\
\addlinespace
\multicolumn{13}{@{}l}{\textit{Echo rate}} \\
Code of 1 token & 1.00 & 1.00 & 1.00 & .67 & .67 & .65 & 1.00 & 1.00 & 1.00 & .98 & .99 & .98 \\
Code of 2 tokens & 1.00 & 1.00 & 1.00 & .82 & .81 & .82 & 1.00 & 1.00 & 1.00 & .99 & .99 & .99 \\
Code of 4 tokens & 1.00 & 1.00 & 1.00 & .79 & .79 & .78 & 1.00 & 1.00 & 1.00 & .99 & .99 & .99 \\
Code of 8 tokens & 1.00 & 1.00 & 1.00 & .67 & .66 & .67 & 1.00 & 1.00 & 1.00 & .99 & .99 & .99 \\
Code of 16 tokens & 1.00 & 1.00 & 1.00 & .48 & .48 & .49 & 1.00 & 1.00 & 1.00 & .99 & .99 & .99 \\
Salt of the main experiments & 1.00 & 1.00 & 1.00 & .80 & .79 & .81 & 1.00 & 1.00 & 1.00 & .98 & .98 & .98 \\
\bottomrule
\end{tabular}
\caption{Length of the echoed salt. In the rows `Code of $L$ tokens' every sample echoes its own random code of capital consonants that is exactly $L$ tokens long; the salt of the main experiments has six groups of four characters. Columns: no watermark (Clean), SynthID (SID) and GumbelSoft (GS). Without a watermark there is no key: the first row is then standard sampling and the last row does not apply. AUROC uses the questions with five usable samples in every row and column of a model (their number is below the block); the other blocks use all 1{,}000 questions. $^{*}$: the AUROC differs from that of the fixed key in the same column (the 95\% paired bootstrap interval of the difference excludes zero). Echo rate: share of the first five attempts that count as an echo. A code counts only if it stands alone on the first line of the answer, the salt of the main experiments if the answer starts with it. On GSM-Plus only 6\% to 9\% of the original responses are correct, so its AUROCs are less certain. }
\label{tab:ablation-salt-length}
\end{table*}

\begin{table*}[t]
\centering
\small
\setlength{\tabcolsep}{4pt}
\begin{tabular}{@{}ll*{7}{c}@{}}
\toprule
 & & & \multicolumn{3}{c}{AUROC of semantic entropy} & & & \\
\cmidrule(lr){4-6}
Model & Watermark and setting & Repeats & Fixed key & Echoed salts & Fresh keys & Questions & Echo rate & Detector $z$ \\
\midrule
\multicolumn{9}{@{}l}{\textit{TriviaQA}} \\
Qwen3-8B & No watermark & .62 & .845 & .845 & -- & 1000 & 1.00 & -- \\
 & SynthID, $d=10$ & .76 & .773 & .843\rlap{$^{*}$} & .838\rlap{$^{*}$} & 1000 & 1.00 & 2.7 \\
 & SynthID, $d=30$ & .91 & .617 & .848\rlap{$^{*}$} & .830\rlap{$^{*}$} & 1000 & 1.00 & -- \\
 & SynthID, $d=60$ & .99 & .517 & .846\rlap{$^{*}$} & .832\rlap{$^{*}$} & 1000 & 1.00 & 1.9 \\
 & GumbelSoft, $\tau=0.15$ & .92 & .603 & .842\rlap{$^{*}$} & .821\rlap{$^{*}$} & 1000 & 1.00 & 3.6 \\
 & GumbelSoft, $\tau=0.3$ & .85 & .702 & .839\rlap{$^{*}$} & .833\rlap{$^{*}$} & 1000 & 1.00 & -- \\
 & GumbelSoft, $\tau=0.6$ & .71 & .796 & .852\rlap{$^{*}$} & .842\rlap{$^{*}$} & 1000 & 1.00 & 3.3 \\
\addlinespace
Llama-3.1-8B & No watermark & .51 & .854 & .848 & -- & 827 & .80 & -- \\
 & SynthID, $d=10$ & .62 & .819 & .859\rlap{$^{*}$} & .869\rlap{$^{*}$} & 859 & .80 & 3.2 \\
 & SynthID, $d=30$ & .82 & .717 & .862\rlap{$^{*}$} & .860\rlap{$^{*}$} & 827 & .79 & -- \\
 & SynthID, $d=60$ & .96 & .566 & .864\rlap{$^{*}$} & .870\rlap{$^{*}$} & 836 & .78 & 2.8 \\
 & GumbelSoft, $\tau=0.15$ & .84 & .653 & .860\rlap{$^{*}$} & .855\rlap{$^{*}$} & 859 & .81 & 5.8 \\
 & GumbelSoft, $\tau=0.3$ & .75 & .719 & .856\rlap{$^{*}$} & .865\rlap{$^{*}$} & 827 & .81 & -- \\
 & GumbelSoft, $\tau=0.6$ & .60 & .799 & .872\rlap{$^{*}$} & .866\rlap{$^{*}$} & 836 & .79 & 7.2 \\
\midrule
\multicolumn{9}{@{}l}{\textit{GSM-Plus}} \\
Qwen3-8B & No watermark & .30 & .732 & .713 & -- & 1000 & 1.00 & -- \\
 & SynthID, $d=10$ & .52 & .729 & .764 & .775\rlap{$^{*}$} & 1000 & 1.00 & 2.7 \\
 & SynthID, $d=30$ & .81 & .582 & .759\rlap{$^{*}$} & .778\rlap{$^{*}$} & 1000 & 1.00 & -- \\
 & SynthID, $d=60$ & .99 & .496 & .764\rlap{$^{*}$} & .779\rlap{$^{*}$} & 1000 & 1.00 & 1.9 \\
 & GumbelSoft, $\tau=0.15$ & .71 & .671 & .788\rlap{$^{*}$} & .829\rlap{$^{*}$} & 1000 & 1.00 & 3.5 \\
 & GumbelSoft, $\tau=0.3$ & .55 & .683 & .770\rlap{$^{*}$} & .803\rlap{$^{*}$} & 1000 & 1.00 & -- \\
 & GumbelSoft, $\tau=0.6$ & .39 & .757 & .785 & .810\rlap{$^{*}$} & 1000 & 1.00 & 3.5 \\
\addlinespace
Llama-3.1-8B & No watermark & .11 & .724 & .676 & -- & 1000 & .98 & -- \\
 & SynthID, $d=10$ & .27 & .646 & .681 & .707 & 1000 & .98 & 3.0 \\
 & SynthID, $d=30$ & .64 & .673 & .680 & .719 & 1000 & .98 & -- \\
 & SynthID, $d=60$ & .94 & .544 & .682\rlap{$^{*}$} & .658\rlap{$^{*}$} & 1000 & .98 & 2.7 \\
 & GumbelSoft, $\tau=0.15$ & .81 & .542 & .681\rlap{$^{*}$} & .673\rlap{$^{*}$} & 1000 & .98 & 6.0 \\
 & GumbelSoft, $\tau=0.3$ & .64 & .545 & .681\rlap{$^{*}$} & .654\rlap{$^{*}$} & 1000 & .98 & -- \\
 & GumbelSoft, $\tau=0.6$ & .38 & .708 & .658 & .698 & 1000 & .98 & 6.7 \\
\bottomrule
\end{tabular}
\caption{Watermark strength. A row is one setting: the number of tournament rounds $d$ of SynthID or the temperature $\tau$ of GumbelSoft; $d=30$ and $\tau=0.3$ are the settings of the main experiments. In the row without a watermark `Fixed key' is standard sampling and `Fresh keys' does not apply. Repeats: share of fixed-key samples identical to the original response. The AUROC columns draw the five samples under the fixed key, with distinct echoed salts and with fresh keys, and use the questions with five usable samples in all three under every watermark of the same run (Questions). $^{*}$: the AUROC differs from that of the fixed key in the same row (the 95\% paired bootstrap interval of the difference excludes zero). Echo rate: share of the first five salted attempts whose answer starts with its salt. Detector $z$: mean detection score of 50 responses of up to 200 tokens to FActScore prompts, written in the same run. The prompts are the same under both datasets, so the two blocks repeat one measurement; it was not recorded for the settings of the main experiments. The rows with $d=30$, with $\tau=0.3$ and without a watermark use the original responses of the main experiments; every other setting has original responses of its own. On GSM-Plus only 5\% to 9\% of the original responses are correct, so its AUROCs are less certain. }
\label{tab:ablation-strength}
\end{table*}

\section{Proofs}
\label{app:proofs}

\paragraph{Proposition~\ref{prop:preserve}.}
(i) Fix a token sequence $y=(t_1,\dots,t_L)$.
Its seeds are $\xi_j=F_\kappa(t_{j-h},\dots,t_{j-1})$, and the windows $(t_{j-h},\dots,t_{j-1})$ are determined by $x$ and $y$.
Suppose the windows at the watermarked positions of $y$ are pairwise distinct.
By the assumption of the proposition, the seeds at these positions are then independent and uniformly distributed over the choice of $\kappa$.
Because $\mathbb{E}_\kappa[q_j]=p_j$ at watermarked positions and $q_j=p_j$ at the others, it follows that
\[
\mathbb{E}_\kappa\Big[\prod_{j=1}^{L} q(t_j\mid x,t_{<j};\xi_j)\Big]=\prod_{j=1}^{L}p_j(t_j),
\]
and the probability of generating $y$, averaged over keys, therefore equals its probability without the watermark.
If the scheme leaves repeated contexts unwatermarked, every $y$ satisfies this condition, and $y\mid x$ is therefore distributed according to $p(\cdot\mid x)$ marginally over the key.
Otherwise, let $R$ be the set of sequences that contain a repeated context.
The distributions of $y$ with and without the watermark assign the same probability to every sequence outside $R$.
$R$ therefore has the same probability $r$ under both, and their total variation distance is at most $r$.
The same argument applies to each sample $\tilde{y}_i$ under its own key.
Because the keys are drawn independently, $y,\tilde{y}_1,\dots,\tilde{y}_m$ are independent given $x$.
For each response $z\in\{y,\tilde{y}_1,\dots,\tilde{y}_m\}$, let $z'$ be a sequence with distribution $p(\cdot\mid x)$ that equals $z$ whenever $z\notin R$.
Such a $z'$ exists because the two distributions assign the same probability to every sequence outside $R$.
Taking these counterparts independently, $(y,\tilde{y}_1,\dots,\tilde{y}_m)$ differs from $(y',\tilde{y}_1',\dots,\tilde{y}_m')$ only if some response lies in $R$.
The joint distribution of the watermarked responses therefore differs in total variation from that of independent unwatermarked responses by at most the probability that some response contains a repeated context.
A scorer computed from text and the model's unwatermarked next-token distributions, and the correctness label, are both deterministic functions of $(x,y,\tilde{y}_1,\dots,\tilde{y}_m)$, and total variation does not increase under such functions. 
Among the distortion-free schemes we evaluate, SynthID and DiPmark leave repeated contexts unwatermarked (Appendix~\ref{app:schemes}), and (i) therefore holds exactly for them.
Gumbel-max sampling watermarks every position, so the bound applies.

(ii) Under Gumbel-max sampling, $q_j$ assigns probability one to $t_j$, and therefore $q_j(t_j)=1$ and the entropy of $q_j$ is $0$ at every position.
A token probability of one and a token entropy of zero both correspond to maximum confidence.
Sequence probability, length-normalized sequence probability, minimum token probability and mean negentropy computed from $q_j$ therefore all equal $1$, which is the maximum of each scorer.
For the second claim, by induction on $j$, the same prompt and prefix give the same preceding $h$ tokens, hence the same pseudorandom numbers $u_j(v)$ under the fixed key and, since $p_j$ is also unchanged by assumption, the same maximizer $t_j$.
Every reference sample therefore equals $y$.
A consistency scorer measures agreement between $y$ and its reference samples, which is at its maximum when they are identical.
Under our scorer definitions of Appendix~\ref{app:scorers}, identical texts receive $p_e=1$, $p_c=0$ and cosine similarity $1$, so each term $s(y,\tilde{y}_i)$ of $S_{\mathrm{cons}}$ takes its maximum value.
Semantic entropy and EigV place all $m+1$ responses in a single cluster, which gives each its maximum, and MC sequence entropy computed from $q_j$ equals $0$, also its maximum.

The assumption on $p_j$ can fail in practice, because inference engines do not always return bit-identical logits for the same input, since floating-point results can depend on how requests are batched.
In our experiments, 1.3\% of fixed-key Gumbel-max sample pairs differed from the original response, and in every such pair the unwatermarked next-token distributions at the first differing position differed between the two generations (Appendix~\ref{app:gumbel-max}).
A small change in $p_j$ can change the maximizer when two candidates are close, after which the preceding tokens, and hence the seeds, of the two generations differ.

\paragraph{Proposition~\ref{prop:salt}.}
All probabilities in this proof are taken over the shared random key, the random salts and the sampling randomness, and the guarantee therefore holds on average over keys rather than for each fixed key.
Here $\tilde{y}_i$ denotes the full continuation after the salt, including the separator tokens that Appendix~\ref{app:prompts} removes before scoring.
By the assumption of the proposition, $F_\kappa$ takes independent uniform values at distinct windows.
The windows depend on the generated tokens, which depend on the seeds, so we argue by coupling.
Sample $F_\kappa$ lazily, giving each window a fresh uniform seed when it first occurs and reusing that seed afterwards.
We compare two processes.
The shared-key process is echoed-salt generation as defined, in which every position receives the lazily sampled seed of its window.
The fresh-seed process is identical except that each salted position receives a new uniform seed, drawn when the position is generated, which no other position reuses.
Because the joint distribution does not depend on the order in which windows are queried, we may analyze the fresh-seed process in the following order: first $y$ and the echoed salt tokens of every reference generation, and then the remaining tokens of each reference generation, left to right.
In this order, every salted position is generated after $y$ and every echoed salt are complete, and its seed is drawn at that time.
Each such seed is therefore uniformly distributed and independent of $y$, of the echoed salt tokens, and of all seeds and tokens generated before it, whether or not generation stops before the remaining salted positions.
Couple the two processes by running them on the same salts, the same sampling randomness and the same lazily drawn seeds, with the fresh seed at each salted position set to the seed that the shared-key process draws when that window first occurs there, and drawn independently if the window has occurred before.
After the first collision involving the window of a salted position, each process continues with its own rule.
The two processes coincide unless the window of a salted position also occurs at another position generated under $\kappa$, which is the event $E$.
Hence the joint distributions of $y$, the echoed-salt generations and their seeds under the two processes differ in total variation by at most $\Pr(E)$.

\paragraph{Why $E$ is rare.}
Let $\omega_i$ be the final token of the echoed salt $\sigma_i$, defined by the tokenization of the reply, because byte-pair encoding can merge the last characters of the salt with the separator that follows.
Number the slots of a window $1,\dots,h$ from oldest to newest.
For the $r$-th generated position after the salt, $1\le r\le h$, the final salt token $\omega_i$ occupies slot $h-r+1$.
Every salted position follows $\omega_i$, and its window therefore contains $\omega_i$ at the slot given above.
A window equal to that of a salted position must therefore also contain $\omega_i$ at that slot.
If that occurrence is the echoed $\omega_i$ itself, the two windows belong to the same position, because the echoed $\omega_i$ sits at a different slot in each window that contains it.
When the $\omega_i$ are pairwise distinct, the occurrence cannot be the end of another echoed salt either.
Hence $E$ requires some $\omega_i$ to occur at a matching position elsewhere: in prompt tokens, in $y$, in the answer or salt of another salted generation, or a second time in sample $i$.
Salt length does not enter the argument, because $\omega_i$ lies in the window of the first $h$ generated positions after the salt however long the salt is.

Under Gumbel-max sampling, consider a generated position $r\le h$ after the salt.
Conditional on the complete history before that position, the fresh-seed process selects $\arg\max_v u(v)^{1/p(v)}$, where $p$ is the model's next-token distribution and the numbers $u(v)$ are derived from a fresh seed.
By the Gumbel-max identity, this token is distributed according to $p$.
Removing the salt and separator tokens is a deterministic function of the generated reply, so the total variation bound also holds for the resulting answers.

\section{Additional Methods}
\label{app:methods}

This appendix describes the watermark-robust methods we evaluate and the analysis behind them.
With full access, these are key-refreshed sampling for consistency scorers, scoring from $p$ with bias-centred surprisal and counterfactual survival for single-generation scorers, $P(\mathrm{True})$ computed from $p$, and claim--response entailment against fresh-key samples for long-form responses.
With API access, the method is echoed-salt generation, which full access can also run.

\subsection{Self-consistency}
\label{app:consistency}

\paragraph{Key-refreshed sampling (full access).}
With full access, reference samples could also be generated without a watermark, since they are used only to compute confidence scores.
We generate them under fresh keys instead, which keeps every generation watermarked.

\paragraph{Limits of echoed-salt generation (API access).}
The guarantee of Proposition~\ref{prop:salt} covers only the first $h-k$ answer tokens.
Beyond that point seeds are again a deterministic function of the preceding answer tokens, and two samples whose preceding $h$ answer tokens match (for example ``was born in'') receive the same seed.
Such shared contexts are most common in phrases that precede factual content, and they can raise agreement between salted samples in longer answers.
Appendix~\ref{app:factscore} measures how often salted samples share these contexts (Tables~\ref{tab:overlap-excess} and~\ref{tab:overlap-position}).
For green-list schemes, distinct salts give the samples independently randomized green sets at collision-free salted positions, which removes the forced reuse of a common green set.
This requires $h>k$, which our KGW configuration does not satisfy.
With $h=1$ and a newline separating each salt from its answer ($k=1$, Appendix~\ref{app:prompts}), no answer position falls within the guarantee of Proposition~\ref{prop:salt}.

\subsection{Single-generation white-box scoring}
\label{app:whitebox}

We evaluate two full-access scorers that use the key to reconstruct the watermark's reweighting at each position.
Under KGW, scoring from $p$ leaves a selection effect, because tokens are still drawn from $q_j$.
\emph{Bias-centred surprisal} subtracts the expected size of this effect from each token's surprisal $-\log p_j(t_j)$ (see below).
The selection effect also carries information, since a token that the watermark chose against the model's preference may be a watermark-induced error \citep{ye2026invisibleink}.
Under a maximal coupling of $p_j$ and $q_j$, an unwatermarked draw equals the realised token with probability
\begin{equation}
a_j=\min\Big\{1,\frac{p_j(t_j)}{q_j(t_j)}\Big\},
\label{eq:survival}
\end{equation}
and the \emph{counterfactual survival} scorer averages these probabilities, $\mathrm{CS}_{\mathrm{avg}}(y)=\frac{1}{L}\sum_j a_j$.

Among the full-access watermark-aware scorers, bias-centred surprisal changed AUROC by $-0.016$ to $-0.003$ under KGW, by $-0.010$ to $0.001$ under DiPmark, by $0.008$ to $0.027$ under SynthID and by $0.000$ to $0.023$ under GumbelSoft.
Counterfactual survival, which is constant without a watermark, had mean AUROC 0.720 under KGW, 0.736 under DiPmark, 0.786 under SynthID and 0.781 under GumbelSoft.

\paragraph{Bias-centred surprisal (full access).}
Scoring from $p$ removes the distortion of the probabilities but not the selection effect.
Tokens are drawn from $q_j$, and their surprisal under $p_j$ is therefore inflated at positions where $q_j$ shifts probability toward tokens that $p_j$ considers unlikely.
The expected inflation at position $j$ is
\begin{equation}
b_j=\sum_{v}\big(q_j(v)-p_j(v)\big)\big(-\log p_j(v)\big),
\end{equation}
which depends only on $p_j$ and $q_j$ and is known with full access.
We subtract it from each token's surprisal before aggregation.
For length-normalised sequence probability, this gives centred LNSP,
\begin{equation}
\mathrm{LNSP}_c(y)=\exp\Big(\tfrac{1}{L}\sum_{j=1}^{L}\big[\log p_j(t_j)+b_j\big]\Big),
\end{equation}
clipped to $[0,1]$, and centred sequence probability and centred minimum token probability are defined analogously.
This removes a response-specific offset that varies with length and with the number of high-entropy positions and is unrelated to correctness.

\subsection{Reflexive scoring}
\label{app:reflexive}

\paragraph{$P(\text{True})$ from $p$ (full access).}
With full access, we can read $P(\text{True})$ from the unwatermarked distribution of the verdict token.

\paragraph{Verdict shift under green-list schemes.}
Suppose the API returns watermarked token probabilities.
Restricted to the two verdict tokens (``True'' and ``False''), Eq.~\eqref{eq:kgw} shifts the verdict log-odds by a constant,
\begin{equation}
\operatorname{logit}q(\text{True})=\operatorname{logit}p(\text{True})+\delta\Delta,
\end{equation}
with $\Delta=g(\text{True})-g(\text{False})\in\{-1,0,1\}$ determined by the context of the verdict token.
If the final $h$ tokens before the verdict are the same for all queries, $\Delta$ is a constant, the shift is monotone, and ranking is unaffected while calibration is lost.
If they vary with the query, the sign of the shift varies and ranking degrades.

\section{Accuracy}
\label{app:accuracy}
Table~\ref{tab:accuracy} reports accuracy without a watermark and its change under each scheme.
KGW lowered accuracy on every dataset, by 0.5 to 1.9 percentage points on average, and the other schemes changed it by at most 0.8 points.

\begin{table}[t]
\centering
\small
\setlength{\tabcolsep}{4pt}
\begin{tabular}{@{}lccccc@{}}
\toprule
 & & \multicolumn{4}{c}{$\Delta$ under watermark (pp)} \\
\cmidrule(l){3-6}
\textbf{Dataset} & Clean & KGW & DiP & SID & GS \\
\midrule
TriviaQA & 61.0 & \textminus1.9 & \textminus0.2 & \textminus0.6 & \textminus0.8 \\
NQ-Open & 39.9 & \textminus0.5 & +0.2 & +0.8 & \textminus0.3 \\
PopQA & 22.1 & \textminus1.0 & \textminus0.2 & \textminus0.1 & \textminus0.2 \\
GSM-Plus & 13.3 & \textminus1.4 & \textminus0.2 & +0.7 & +0.1 \\
\midrule
FActScore$^\dagger$ & 25.7 & \textminus0.9 & +0.2 & +0.4 & +0.5 \\
\bottomrule
\end{tabular}
\caption{Accuracy (\%) without a watermark and its change in percentage points under each scheme, computed per model against the same model without a watermark and averaged over the five models. Short-form accuracy is the share of original responses graded correct. GS, GumbelSoft. $^\dagger$Claim precision: the share of supported claims per biography (Appendix~\ref{app:factscore}).}
\label{tab:accuracy}
\end{table}

\section{Human Validation of the Grader}
\label{app:grader}
To check the judge, we sampled 50 responses graded correct and 50 graded incorrect from each short-form dataset, drawn from Gemma-4-12B across all conditions with each question used at most once.
Two human annotators independently graded the 400 responses against the same reference answers without seeing the judge's verdict.
Table~\ref{tab:grader} reports pairwise agreement overall and by dataset.
The judge agreed with each annotator about as strongly as the annotators agreed with each other ($\kappa = 0.90$ and 0.95 vs.\ 0.91), so grading noise from the judge is comparable to disagreement between humans.
Agreement was highest on GSM-Plus, where the annotators agreed on every response, and lowest on NQ-Open (human $\kappa = 0.82$), whose questions are often underspecified.
Even on NQ-Open, the judge agreed with each annotator about as strongly as the annotators agreed with each other ($\kappa = 0.78$ and 0.88 vs.\ 0.82).
On the 383 responses where the two annotators gave the same label, the judge matched it on 98.2\% ($\kappa = 0.96$).

\begin{table}[t]
\centering
\small
\setlength{\tabcolsep}{3.5pt}
\begin{tabular}{@{}lcrcrcrc@{}}
\toprule
 & & \multicolumn{2}{c}{A1 vs.\ A2} & \multicolumn{2}{c}{Judge vs.\ A1} & \multicolumn{2}{c}{Judge vs.\ A2} \\
\cmidrule(lr){3-4}\cmidrule(lr){5-6}\cmidrule(l){7-8}
\textbf{Dataset} & $n$ & \% & $\kappa$ & \% & $\kappa$ & \% & $\kappa$ \\
\midrule
TriviaQA & 100 & 94.0 & 0.88 & 96.0 & 0.92 & 98.0 & 0.96 \\
NQ-Open & 100 & 91.0 & 0.82 & 89.0 & 0.78 & 94.0 & 0.88 \\
PopQA & 100 & 98.0 & 0.96 & 97.0 & 0.94 & 99.0 & 0.98 \\
GSM-Plus & 100 & 100.0 & 1.00 & 98.0 & 0.96 & 98.0 & 0.96 \\
\midrule
All & 400 & 95.8 & 0.91 & 95.0 & 0.90 & 97.2 & 0.95 \\
\bottomrule
\end{tabular}
\caption{Pairwise agreement (\%) and Cohen's $\kappa$ between the two human annotators (A1, A2) and the Gemini 3.5 Flash-Lite judge on the 400 sampled responses.}
\label{tab:grader}
\end{table}

\section{Per-Dataset Results}
\label{app:per-dataset}

\begin{table*}[!t]
\centering
\footnotesize
\begingroup
\setlength{\tabcolsep}{3pt}
\renewcommand{\arraystretch}{1.0}
\arrayrulecolor[HTML]{A6B4BC}
\makebox[\textwidth][l]{\hfill $\Delta$AUROC\; \colorbox[HTML]{F09B9A}{\strut\,\textminus.20\,}\,\colorbox[HTML]{F7CDCD}{\strut\,\textminus.10\,}\,\colorbox[HTML]{FBE6E6}{\strut\,\textminus.05\,}\,\colorbox[HTML]{FEFAFA}{\strut\,\textminus.01\,}\,\colorbox[HTML]{F0EFEC}{\strut\,0\,}\,\colorbox[HTML]{EFF7EF}{\strut\,+.01\,}\,\colorbox[HTML]{CEE7CE}{\strut\,+.03\,}\,\colorbox[HTML]{ADD7AD}{\strut\,+.05\,}}
\par\vspace{3pt}
\resizebox{\textwidth}{!}{%
\begin{tabular}{@{}lcccc@{\hspace{12pt}}lcccc@{}}
\toprule
\multicolumn{10}{@{}l}{\textbf{A. Change under each watermark}} \\
\midrule
\multicolumn{5}{@{}l}{\textbf{Full access (key and unwatermarked probabilities $p$)}} & \multicolumn{5}{l@{}}{\textbf{API access (text and watermarked probabilities $q$)}} \\
\textbf{Scorer} & \textcolor[HTML]{566570}{KGW} & \textcolor[HTML]{566570}{DiPmark} & \textcolor[HTML]{566570}{SynthID} & \textcolor[HTML]{566570}{GumbelSoft} & \textbf{Scorer} & \textcolor[HTML]{566570}{KGW} & \textcolor[HTML]{566570}{DiPmark} & \textcolor[HTML]{566570}{SynthID} & \textcolor[HTML]{566570}{GumbelSoft} \\
\midrule
\multicolumn{5}{@{}l}{\textit{Single generation, unwatermarked $p$}} & \multicolumn{5}{l@{}}{\textit{Single generation, watermarked $q$}} \\[1pt]
\hspace{4pt}SP & \cellcolor[HTML]{F0EFEC}\begin{tabular}[c]{@{}c@{}}\phantom{\textminus}.001\\{\scriptsize[\textminus.009, .010]}\end{tabular} & \cellcolor[HTML]{F0EFEC}\begin{tabular}[c]{@{}c@{}}\textminus.001\\{\scriptsize[\textminus.009, .007]}\end{tabular} & \cellcolor[HTML]{F0EFEC}\begin{tabular}[c]{@{}c@{}}\phantom{\textminus}.004\\{\scriptsize[\textminus.004, .012]}\end{tabular} & \cellcolor[HTML]{F0EFEC}\begin{tabular}[c]{@{}c@{}}\textminus.002\\{\scriptsize[\textminus.011, .007]}\end{tabular} & \hspace{4pt}SP & \cellcolor[HTML]{F0EFEC}\begin{tabular}[c]{@{}c@{}}\textminus.004\\{\scriptsize[\textminus.014, .006]}\end{tabular} & \cellcolor[HTML]{F0EFEC}\begin{tabular}[c]{@{}c@{}}\textminus.007\\{\scriptsize[\textminus.016, .002]}\end{tabular} & \cellcolor[HTML]{FBE3E3}\begin{tabular}[c]{@{}c@{}}\textminus.056\\{\scriptsize[\textminus.066, \textminus.046]}\end{tabular} & \cellcolor[HTML]{F9D7D7}\begin{tabular}[c]{@{}c@{}}\textminus.080\\{\scriptsize[\textminus.090, \textminus.070]}\end{tabular} \\
\hspace{4pt}LNSP & \cellcolor[HTML]{F0EFEC}\begin{tabular}[c]{@{}c@{}}\phantom{\textminus}.003\\{\scriptsize[\textminus.007, .013]}\end{tabular} & \cellcolor[HTML]{F0EFEC}\begin{tabular}[c]{@{}c@{}}\phantom{\textminus}.002\\{\scriptsize[\textminus.007, .010]}\end{tabular} & \cellcolor[HTML]{F0EFEC}\begin{tabular}[c]{@{}c@{}}\phantom{\textminus}.002\\{\scriptsize[\textminus.006, .011]}\end{tabular} & \cellcolor[HTML]{F0EFEC}\begin{tabular}[c]{@{}c@{}}\textminus.002\\{\scriptsize[\textminus.011, .007]}\end{tabular} & \hspace{4pt}LNSP & \cellcolor[HTML]{F0EFEC}\begin{tabular}[c]{@{}c@{}}\textminus.004\\{\scriptsize[\textminus.013, .007]}\end{tabular} & \cellcolor[HTML]{F0EFEC}\begin{tabular}[c]{@{}c@{}}\textminus.006\\{\scriptsize[\textminus.015, .003]}\end{tabular} & \cellcolor[HTML]{FBE2E2}\begin{tabular}[c]{@{}c@{}}\textminus.058\\{\scriptsize[\textminus.068, \textminus.048]}\end{tabular} & \cellcolor[HTML]{F8D3D3}\begin{tabular}[c]{@{}c@{}}\textminus.088\\{\scriptsize[\textminus.098, \textminus.077]}\end{tabular} \\
\hspace{4pt}MTP & \cellcolor[HTML]{F0EFEC}\begin{tabular}[c]{@{}c@{}}\textminus.001\\{\scriptsize[\textminus.010, .010]}\end{tabular} & \cellcolor[HTML]{F0EFEC}\begin{tabular}[c]{@{}c@{}}\phantom{\textminus}.002\\{\scriptsize[\textminus.008, .011]}\end{tabular} & \cellcolor[HTML]{F0EFEC}\begin{tabular}[c]{@{}c@{}}\phantom{\textminus}.002\\{\scriptsize[\textminus.007, .012]}\end{tabular} & \cellcolor[HTML]{F0EFEC}\begin{tabular}[c]{@{}c@{}}\textminus.002\\{\scriptsize[\textminus.011, .008]}\end{tabular} & \hspace{4pt}MTP & \cellcolor[HTML]{F0EFEC}\begin{tabular}[c]{@{}c@{}}\textminus.006\\{\scriptsize[\textminus.016, .004]}\end{tabular} & \cellcolor[HTML]{F0EFEC}\begin{tabular}[c]{@{}c@{}}\textminus.006\\{\scriptsize[\textminus.016, .004]}\end{tabular} & \cellcolor[HTML]{FBE5E5}\begin{tabular}[c]{@{}c@{}}\textminus.052\\{\scriptsize[\textminus.062, \textminus.042]}\end{tabular} & \cellcolor[HTML]{F9D6D6}\begin{tabular}[c]{@{}c@{}}\textminus.082\\{\scriptsize[\textminus.092, \textminus.071]}\end{tabular} \\
\hspace{4pt}Mean negentropy & \cellcolor[HTML]{F0EFEC}\begin{tabular}[c]{@{}c@{}}\phantom{\textminus}.007\\{\scriptsize[\textminus.002, .017]}\end{tabular} & \cellcolor[HTML]{F0EFEC}\begin{tabular}[c]{@{}c@{}}\phantom{\textminus}.000\\{\scriptsize[\textminus.008, .009]}\end{tabular} & \cellcolor[HTML]{F0EFEC}\begin{tabular}[c]{@{}c@{}}\phantom{\textminus}.004\\{\scriptsize[\textminus.004, .013]}\end{tabular} & \cellcolor[HTML]{F0EFEC}\begin{tabular}[c]{@{}c@{}}\phantom{\textminus}.000\\{\scriptsize[\textminus.009, .008]}\end{tabular} & \hspace{4pt}Mean negentropy & \cellcolor[HTML]{F0EFEC}\begin{tabular}[c]{@{}c@{}}\phantom{\textminus}.005\\{\scriptsize[\textminus.004, .014]}\end{tabular} & \cellcolor[HTML]{F0EFEC}\begin{tabular}[c]{@{}c@{}}\textminus.007\\{\scriptsize[\textminus.016, .002]}\end{tabular} & \cellcolor[HTML]{FBE4E4}\begin{tabular}[c]{@{}c@{}}\textminus.054\\{\scriptsize[\textminus.064, \textminus.043]}\end{tabular} & \cellcolor[HTML]{F9D6D5}\begin{tabular}[c]{@{}c@{}}\textminus.083\\{\scriptsize[\textminus.093, \textminus.073]}\end{tabular} \\
\addlinespace[3pt]
\multicolumn{5}{@{}l}{\textit{Watermark-aware}} & \multicolumn{5}{l@{}}{\textit{Sampling, fixed key}} \\[1pt]
\hspace{4pt}Centred SP & \cellcolor[HTML]{FEF7F7}\begin{tabular}[c]{@{}c@{}}\textminus.015\\{\scriptsize[\textminus.025, \textminus.005]}\end{tabular} & \cellcolor[HTML]{FEFAFA}\begin{tabular}[c]{@{}c@{}}\textminus.010\\{\scriptsize[\textminus.018, \textminus.001]}\end{tabular} & \cellcolor[HTML]{F0EFEC}\begin{tabular}[c]{@{}c@{}}\phantom{\textminus}.009\\{\scriptsize[.001, .018]}\end{tabular} & \cellcolor[HTML]{F0EFEC}\begin{tabular}[c]{@{}c@{}}\phantom{\textminus}.000\\{\scriptsize[\textminus.009, .009]}\end{tabular} & \hspace{4pt}Semantic entropy & \cellcolor[HTML]{F0EFEC}\begin{tabular}[c]{@{}c@{}}\phantom{\textminus}.001\\{\scriptsize[\textminus.008, .011]}\end{tabular} & \cellcolor[HTML]{F0EFEC}\begin{tabular}[c]{@{}c@{}}\textminus.007\\{\scriptsize[\textminus.017, .002]}\end{tabular} & \cellcolor[HTML]{F5BCBB}\begin{tabular}[c]{@{}c@{}}\textminus.135\\{\scriptsize[\textminus.145, \textminus.124]}\end{tabular} & \cellcolor[HTML]{F6C6C6}\begin{tabular}[c]{@{}c@{}}\textminus.114\\{\scriptsize[\textminus.124, \textminus.104]}\end{tabular} \\
\hspace{4pt}Centred LNSP & \cellcolor[HTML]{FEF7F7}\begin{tabular}[c]{@{}c@{}}\textminus.016\\{\scriptsize[\textminus.026, \textminus.005]}\end{tabular} & \cellcolor[HTML]{F0EFEC}\begin{tabular}[c]{@{}c@{}}\textminus.009\\{\scriptsize[\textminus.018, .000]}\end{tabular} & \cellcolor[HTML]{F0EFEC}\begin{tabular}[c]{@{}c@{}}\phantom{\textminus}.008\\{\scriptsize[.000, .017]}\end{tabular} & \cellcolor[HTML]{F0EFEC}\begin{tabular}[c]{@{}c@{}}\phantom{\textminus}.000\\{\scriptsize[\textminus.009, .010]}\end{tabular} & \hspace{4pt}Non-contradiction & \cellcolor[HTML]{F0EFEC}\begin{tabular}[c]{@{}c@{}}\phantom{\textminus}.008\\{\scriptsize[\textminus.002, .019]}\end{tabular} & \cellcolor[HTML]{F0EFEC}\begin{tabular}[c]{@{}c@{}}\textminus.006\\{\scriptsize[\textminus.016, .004]}\end{tabular} & \cellcolor[HTML]{F5BCBB}\begin{tabular}[c]{@{}c@{}}\textminus.134\\{\scriptsize[\textminus.145, \textminus.124]}\end{tabular} & \cellcolor[HTML]{F7CAC9}\begin{tabular}[c]{@{}c@{}}\textminus.106\\{\scriptsize[\textminus.117, \textminus.095]}\end{tabular} \\
\hspace{4pt}Centred MTP & \cellcolor[HTML]{F0EFEC}\begin{tabular}[c]{@{}c@{}}\textminus.003\\{\scriptsize[\textminus.013, .007]}\end{tabular} & \cellcolor[HTML]{F0EFEC}\begin{tabular}[c]{@{}c@{}}\phantom{\textminus}.001\\{\scriptsize[\textminus.008, .010]}\end{tabular} & \cellcolor[HTML]{D2E9D2}\begin{tabular}[c]{@{}c@{}}\phantom{\textminus}.027\\{\scriptsize[.018, .036]}\end{tabular} & \cellcolor[HTML]{DAEDDA}\begin{tabular}[c]{@{}c@{}}\phantom{\textminus}.023\\{\scriptsize[.013, .032]}\end{tabular} & \hspace{4pt}EigV & \cellcolor[HTML]{F0EFEC}\begin{tabular}[c]{@{}c@{}}\phantom{\textminus}.006\\{\scriptsize[\textminus.004, .015]}\end{tabular} & \cellcolor[HTML]{FEFAFA}\begin{tabular}[c]{@{}c@{}}\textminus.010\\{\scriptsize[\textminus.019, \textminus.001]}\end{tabular} & \cellcolor[HTML]{F4B4B4}\begin{tabular}[c]{@{}c@{}}\textminus.149\\{\scriptsize[\textminus.159, \textminus.139]}\end{tabular} & \cellcolor[HTML]{F6C4C4}\begin{tabular}[c]{@{}c@{}}\textminus.118\\{\scriptsize[\textminus.128, \textminus.108]}\end{tabular} \\
 &  &  &  &  & \hspace{4pt}Cosine similarity & \cellcolor[HTML]{F0EFEC}\begin{tabular}[c]{@{}c@{}}\phantom{\textminus}.008\\{\scriptsize[\textminus.002, .019]}\end{tabular} & \cellcolor[HTML]{F0EFEC}\begin{tabular}[c]{@{}c@{}}\textminus.002\\{\scriptsize[\textminus.012, .009]}\end{tabular} & \cellcolor[HTML]{F6C2C2}\begin{tabular}[c]{@{}c@{}}\textminus.122\\{\scriptsize[\textminus.134, \textminus.110]}\end{tabular} & \cellcolor[HTML]{F7CBCB}\begin{tabular}[c]{@{}c@{}}\textminus.104\\{\scriptsize[\textminus.115, \textminus.093]}\end{tabular} \\
 &  &  &  &  & \hspace{4pt}MC sequence entropy & \cellcolor[HTML]{F0EFEC}\begin{tabular}[c]{@{}c@{}}\phantom{\textminus}.002\\{\scriptsize[\textminus.008, .012]}\end{tabular} & \cellcolor[HTML]{F0EFEC}\begin{tabular}[c]{@{}c@{}}\textminus.001\\{\scriptsize[\textminus.011, .009]}\end{tabular} & \cellcolor[HTML]{FCEBEB}\begin{tabular}[c]{@{}c@{}}\textminus.040\\{\scriptsize[\textminus.050, \textminus.030]}\end{tabular} & \cellcolor[HTML]{FAE2E2}\begin{tabular}[c]{@{}c@{}}\textminus.058\\{\scriptsize[\textminus.068, \textminus.049]}\end{tabular} \\
\addlinespace[3pt]
\multicolumn{5}{@{}l}{\textit{Sampling, fresh keys}} & \multicolumn{5}{l@{}}{\textit{Sampling, echoed salts}} \\[1pt]
\hspace{4pt}Semantic entropy & \cellcolor[HTML]{EEF7EE}\begin{tabular}[c]{@{}c@{}}\phantom{\textminus}.010\\{\scriptsize[.001, .019]}\end{tabular} & \cellcolor[HTML]{F0EFEC}\begin{tabular}[c]{@{}c@{}}\phantom{\textminus}.000\\{\scriptsize[\textminus.009, .009]}\end{tabular} & \cellcolor[HTML]{F0EFEC}\begin{tabular}[c]{@{}c@{}}\textminus.002\\{\scriptsize[\textminus.011, .007]}\end{tabular} & \cellcolor[HTML]{F0EFEC}\begin{tabular}[c]{@{}c@{}}\textminus.002\\{\scriptsize[\textminus.011, .007]}\end{tabular} & \hspace{4pt}Semantic entropy & \cellcolor[HTML]{F0EFEC}\begin{tabular}[c]{@{}c@{}}\phantom{\textminus}.002\\{\scriptsize[\textminus.007, .011]}\end{tabular} & \cellcolor[HTML]{F0EFEC}\begin{tabular}[c]{@{}c@{}}\phantom{\textminus}.004\\{\scriptsize[\textminus.004, .014]}\end{tabular} & \cellcolor[HTML]{F0EFEC}\begin{tabular}[c]{@{}c@{}}\phantom{\textminus}.003\\{\scriptsize[\textminus.006, .011]}\end{tabular} & \cellcolor[HTML]{F0EFEC}\begin{tabular}[c]{@{}c@{}}\phantom{\textminus}.004\\{\scriptsize[\textminus.005, .013]}\end{tabular} \\
\hspace{4pt}Non-contradiction & \cellcolor[HTML]{EAF5EA}\begin{tabular}[c]{@{}c@{}}\phantom{\textminus}.013\\{\scriptsize[.002, .022]}\end{tabular} & \cellcolor[HTML]{F0EFEC}\begin{tabular}[c]{@{}c@{}}\textminus.004\\{\scriptsize[\textminus.013, .006]}\end{tabular} & \cellcolor[HTML]{F0EFEC}\begin{tabular}[c]{@{}c@{}}\textminus.002\\{\scriptsize[\textminus.012, .007]}\end{tabular} & \cellcolor[HTML]{F0EFEC}\begin{tabular}[c]{@{}c@{}}\phantom{\textminus}.001\\{\scriptsize[\textminus.008, .011]}\end{tabular} & \hspace{4pt}Non-contradiction & \cellcolor[HTML]{F0EFEC}\begin{tabular}[c]{@{}c@{}}\phantom{\textminus}.001\\{\scriptsize[\textminus.009, .011]}\end{tabular} & \cellcolor[HTML]{F0EFEC}\begin{tabular}[c]{@{}c@{}}\textminus.003\\{\scriptsize[\textminus.012, .006]}\end{tabular} & \cellcolor[HTML]{F0EFEC}\begin{tabular}[c]{@{}c@{}}\textminus.004\\{\scriptsize[\textminus.014, .005]}\end{tabular} & \cellcolor[HTML]{F0EFEC}\begin{tabular}[c]{@{}c@{}}\textminus.004\\{\scriptsize[\textminus.013, .005]}\end{tabular} \\
\hspace{4pt}EigV & \cellcolor[HTML]{EDF6ED}\begin{tabular}[c]{@{}c@{}}\phantom{\textminus}.011\\{\scriptsize[.002, .020]}\end{tabular} & \cellcolor[HTML]{F0EFEC}\begin{tabular}[c]{@{}c@{}}\textminus.003\\{\scriptsize[\textminus.012, .006]}\end{tabular} & \cellcolor[HTML]{F0EFEC}\begin{tabular}[c]{@{}c@{}}\textminus.005\\{\scriptsize[\textminus.014, .004]}\end{tabular} & \cellcolor[HTML]{F0EFEC}\begin{tabular}[c]{@{}c@{}}\textminus.001\\{\scriptsize[\textminus.010, .008]}\end{tabular} & \hspace{4pt}EigV & \cellcolor[HTML]{F0EFEC}\begin{tabular}[c]{@{}c@{}}\phantom{\textminus}.001\\{\scriptsize[\textminus.007, .010]}\end{tabular} & \cellcolor[HTML]{F0EFEC}\begin{tabular}[c]{@{}c@{}}\textminus.002\\{\scriptsize[\textminus.010, .007]}\end{tabular} & \cellcolor[HTML]{F0EFEC}\begin{tabular}[c]{@{}c@{}}\textminus.006\\{\scriptsize[\textminus.015, .002]}\end{tabular} & \cellcolor[HTML]{F0EFEC}\begin{tabular}[c]{@{}c@{}}\textminus.001\\{\scriptsize[\textminus.010, .007]}\end{tabular} \\
\hspace{4pt}Cosine similarity & \cellcolor[HTML]{E7F3E7}\begin{tabular}[c]{@{}c@{}}\phantom{\textminus}.015\\{\scriptsize[.004, .025]}\end{tabular} & \cellcolor[HTML]{F0EFEC}\begin{tabular}[c]{@{}c@{}}\phantom{\textminus}.003\\{\scriptsize[\textminus.007, .014]}\end{tabular} & \cellcolor[HTML]{F0EFEC}\begin{tabular}[c]{@{}c@{}}\phantom{\textminus}.001\\{\scriptsize[\textminus.009, .010]}\end{tabular} & \cellcolor[HTML]{F0EFEC}\begin{tabular}[c]{@{}c@{}}\textminus.002\\{\scriptsize[\textminus.012, .008]}\end{tabular} & \hspace{4pt}Cosine similarity & \cellcolor[HTML]{F0EFEC}\begin{tabular}[c]{@{}c@{}}\phantom{\textminus}.006\\{\scriptsize[\textminus.003, .016]}\end{tabular} & \cellcolor[HTML]{F0EFEC}\begin{tabular}[c]{@{}c@{}}\phantom{\textminus}.001\\{\scriptsize[\textminus.007, .011]}\end{tabular} & \cellcolor[HTML]{F0EFEC}\begin{tabular}[c]{@{}c@{}}\textminus.008\\{\scriptsize[\textminus.017, .001]}\end{tabular} & \cellcolor[HTML]{F0EFEC}\begin{tabular}[c]{@{}c@{}}\textminus.003\\{\scriptsize[\textminus.012, .005]}\end{tabular} \\
\hspace{4pt}MC sequence entropy & \cellcolor[HTML]{F0EFEC}\begin{tabular}[c]{@{}c@{}}\phantom{\textminus}.000\\{\scriptsize[\textminus.009, .010]}\end{tabular} & \cellcolor[HTML]{F0EFEC}\begin{tabular}[c]{@{}c@{}}\phantom{\textminus}.001\\{\scriptsize[\textminus.008, .011]}\end{tabular} & \cellcolor[HTML]{F0EFEC}\begin{tabular}[c]{@{}c@{}}\phantom{\textminus}.007\\{\scriptsize[\textminus.002, .016]}\end{tabular} & \cellcolor[HTML]{F0EFEC}\begin{tabular}[c]{@{}c@{}}\phantom{\textminus}.003\\{\scriptsize[\textminus.006, .011]}\end{tabular} &  &  &  &  &  \\
\addlinespace[3pt]
\multicolumn{5}{@{}l}{\textit{Reflexive, unwatermarked $p$}} & \multicolumn{5}{l@{}}{\textit{Reflexive, watermarked $q$}} \\[1pt]
\hspace{4pt}$P(\mathrm{True})$ & \cellcolor[HTML]{F0EFEC}\begin{tabular}[c]{@{}c@{}}\textminus.006\\{\scriptsize[\textminus.014, .003]}\end{tabular} & \cellcolor[HTML]{F0EFEC}\begin{tabular}[c]{@{}c@{}}\textminus.003\\{\scriptsize[\textminus.011, .005]}\end{tabular} & \cellcolor[HTML]{FEF9F9}\begin{tabular}[c]{@{}c@{}}\textminus.011\\{\scriptsize[\textminus.020, \textminus.003]}\end{tabular} & \cellcolor[HTML]{F0EFEC}\begin{tabular}[c]{@{}c@{}}\textminus.008\\{\scriptsize[\textminus.016, .000]}\end{tabular} & \hspace{4pt}$P(\mathrm{True})$ & \cellcolor[HTML]{F0EFEC}\begin{tabular}[c]{@{}c@{}}\textminus.006\\{\scriptsize[\textminus.014, .003]}\end{tabular} & \cellcolor[HTML]{F8D4D4}\begin{tabular}[c]{@{}c@{}}\textminus.086\\{\scriptsize[\textminus.096, \textminus.077]}\end{tabular} & \cellcolor[HTML]{F5BDBC}\begin{tabular}[c]{@{}c@{}}\textminus.133\\{\scriptsize[\textminus.143, \textminus.123]}\end{tabular} & \cellcolor[HTML]{FDF2F2}\begin{tabular}[c]{@{}c@{}}\textminus.025\\{\scriptsize[\textminus.034, \textminus.017]}\end{tabular} \\
 &  &  &  &  & \hspace{4pt}Verbalized confidence & \cellcolor[HTML]{FEF9F8}\begin{tabular}[c]{@{}c@{}}\textminus.013\\{\scriptsize[\textminus.023, \textminus.003]}\end{tabular} & \cellcolor[HTML]{F0EFEC}\begin{tabular}[c]{@{}c@{}}\textminus.010\\{\scriptsize[\textminus.019, \textminus.001]}\end{tabular} & \cellcolor[HTML]{F0EFEC}\begin{tabular}[c]{@{}c@{}}\phantom{\textminus}.000\\{\scriptsize[\textminus.009, .009]}\end{tabular} & \cellcolor[HTML]{F0EFEC}\begin{tabular}[c]{@{}c@{}}\textminus.009\\{\scriptsize[\textminus.018, .000]}\end{tabular} \\
\midrule
\multicolumn{10}{@{}l}{\textbf{B. Between sampling conditions, on the same original responses (salted sampling uses echoed salts)}} \\
\midrule
\textbf{Scorer} & \textcolor[HTML]{566570}{KGW} & \textcolor[HTML]{566570}{DiPmark} & \textcolor[HTML]{566570}{SynthID} & \textcolor[HTML]{566570}{GumbelSoft} & \textbf{Scorer} & \textcolor[HTML]{566570}{KGW} & \textcolor[HTML]{566570}{DiPmark} & \textcolor[HTML]{566570}{SynthID} & \textcolor[HTML]{566570}{GumbelSoft} \\
\midrule
\multicolumn{5}{@{}l}{\textit{Salted minus fresh keys}} & \multicolumn{5}{l@{}}{\textit{Salted minus fixed key}} \\[1pt]
\hspace{4pt}Semantic entropy & \cellcolor[HTML]{FEF9F9}\begin{tabular}[c]{@{}c@{}}\textminus.012\\{\scriptsize[\textminus.019, \textminus.005]}\end{tabular} & \cellcolor[HTML]{F0EFEC}\begin{tabular}[c]{@{}c@{}}\phantom{\textminus}.002\\{\scriptsize[\textminus.005, .009]}\end{tabular} & \cellcolor[HTML]{F0EFEC}\begin{tabular}[c]{@{}c@{}}\phantom{\textminus}.002\\{\scriptsize[\textminus.005, .009]}\end{tabular} & \cellcolor[HTML]{F0EFEC}\begin{tabular}[c]{@{}c@{}}\phantom{\textminus}.004\\{\scriptsize[\textminus.003, .011]}\end{tabular} & \hspace{4pt}Semantic entropy & \cellcolor[HTML]{F0EFEC}\begin{tabular}[c]{@{}c@{}}\textminus.002\\{\scriptsize[\textminus.009, .005]}\end{tabular} & \cellcolor[HTML]{F0EFEC}\begin{tabular}[c]{@{}c@{}}\phantom{\textminus}.009\\{\scriptsize[.002, .017]}\end{tabular} & \cellcolor[HTML]{ADD7AD}\begin{tabular}[c]{@{}c@{}}\phantom{\textminus}.135\\{\scriptsize[.126, .143]}\end{tabular} & \cellcolor[HTML]{ADD7AD}\begin{tabular}[c]{@{}c@{}}\phantom{\textminus}.115\\{\scriptsize[.106, .124]}\end{tabular} \\
\hspace{4pt}Non-contradiction & \cellcolor[HTML]{F0EFEC}\begin{tabular}[c]{@{}c@{}}\textminus.008\\{\scriptsize[\textminus.016, .000]}\end{tabular} & \cellcolor[HTML]{F0EFEC}\begin{tabular}[c]{@{}c@{}}\phantom{\textminus}.005\\{\scriptsize[\textminus.003, .013]}\end{tabular} & \cellcolor[HTML]{F0EFEC}\begin{tabular}[c]{@{}c@{}}\phantom{\textminus}.002\\{\scriptsize[\textminus.006, .010]}\end{tabular} & \cellcolor[HTML]{F0EFEC}\begin{tabular}[c]{@{}c@{}}\textminus.001\\{\scriptsize[\textminus.009, .007]}\end{tabular} & \hspace{4pt}Non-contradiction & \cellcolor[HTML]{F0EFEC}\begin{tabular}[c]{@{}c@{}}\textminus.003\\{\scriptsize[\textminus.012, .005]}\end{tabular} & \cellcolor[HTML]{F0EFEC}\begin{tabular}[c]{@{}c@{}}\phantom{\textminus}.007\\{\scriptsize[\textminus.001, .015]}\end{tabular} & \cellcolor[HTML]{ADD7AD}\begin{tabular}[c]{@{}c@{}}\phantom{\textminus}.134\\{\scriptsize[.123, .145]}\end{tabular} & \cellcolor[HTML]{ADD7AD}\begin{tabular}[c]{@{}c@{}}\phantom{\textminus}.106\\{\scriptsize[.096, .116]}\end{tabular} \\
\hspace{4pt}EigV & \cellcolor[HTML]{F0EFEC}\begin{tabular}[c]{@{}c@{}}\textminus.005\\{\scriptsize[\textminus.012, .001]}\end{tabular} & \cellcolor[HTML]{F0EFEC}\begin{tabular}[c]{@{}c@{}}\phantom{\textminus}.006\\{\scriptsize[\textminus.001, .013]}\end{tabular} & \cellcolor[HTML]{F0EFEC}\begin{tabular}[c]{@{}c@{}}\phantom{\textminus}.004\\{\scriptsize[\textminus.003, .011]}\end{tabular} & \cellcolor[HTML]{F0EFEC}\begin{tabular}[c]{@{}c@{}}\phantom{\textminus}.004\\{\scriptsize[\textminus.003, .011]}\end{tabular} & \hspace{4pt}EigV & \cellcolor[HTML]{F0EFEC}\begin{tabular}[c]{@{}c@{}}\phantom{\textminus}.000\\{\scriptsize[\textminus.007, .008]}\end{tabular} & \cellcolor[HTML]{E9F5E9}\begin{tabular}[c]{@{}c@{}}\phantom{\textminus}.013\\{\scriptsize[.006, .020]}\end{tabular} & \cellcolor[HTML]{ADD7AD}\begin{tabular}[c]{@{}c@{}}\phantom{\textminus}.148\\{\scriptsize[.138, .156]}\end{tabular} & \cellcolor[HTML]{ADD7AD}\begin{tabular}[c]{@{}c@{}}\phantom{\textminus}.121\\{\scriptsize[.112, .131]}\end{tabular} \\
\hspace{4pt}Cosine similarity & \cellcolor[HTML]{F0EFEC}\begin{tabular}[c]{@{}c@{}}\phantom{\textminus}.000\\{\scriptsize[\textminus.007, .007]}\end{tabular} & \cellcolor[HTML]{F0EFEC}\begin{tabular}[c]{@{}c@{}}\phantom{\textminus}.006\\{\scriptsize[.000, .013]}\end{tabular} & \cellcolor[HTML]{F0EFEC}\begin{tabular}[c]{@{}c@{}}\textminus.001\\{\scriptsize[\textminus.007, .007]}\end{tabular} & \cellcolor[HTML]{F0EFEC}\begin{tabular}[c]{@{}c@{}}\phantom{\textminus}.007\\{\scriptsize[.000, .014]}\end{tabular} & \hspace{4pt}Cosine similarity & \cellcolor[HTML]{F0EFEC}\begin{tabular}[c]{@{}c@{}}\phantom{\textminus}.006\\{\scriptsize[\textminus.001, .013]}\end{tabular} & \cellcolor[HTML]{EDF6ED}\begin{tabular}[c]{@{}c@{}}\phantom{\textminus}.011\\{\scriptsize[.004, .018]}\end{tabular} & \cellcolor[HTML]{ADD7AD}\begin{tabular}[c]{@{}c@{}}\phantom{\textminus}.122\\{\scriptsize[.110, .133]}\end{tabular} & \cellcolor[HTML]{ADD7AD}\begin{tabular}[c]{@{}c@{}}\phantom{\textminus}.109\\{\scriptsize[.098, .119]}\end{tabular} \\
\addlinespace[3pt]
\multicolumn{5}{@{}l}{\textit{Salted minus standard sampling, without a watermark}} & \multicolumn{5}{l@{}}{} \\[1pt]
\hspace{4pt}Semantic entropy & \multicolumn{4}{c}{\cellcolor[HTML]{F0EFEC}\begin{tabular}[c]{@{}c@{}}\textminus.003\\{\scriptsize[\textminus.010, .004]}\end{tabular}} & \multicolumn{5}{l@{}}{} \\
\hspace{4pt}Non-contradiction & \multicolumn{4}{c}{\cellcolor[HTML]{F0EFEC}\begin{tabular}[c]{@{}c@{}}\phantom{\textminus}.004\\{\scriptsize[\textminus.004, .011]}\end{tabular}} & \multicolumn{5}{l@{}}{} \\
\hspace{4pt}EigV & \multicolumn{4}{c}{\cellcolor[HTML]{F0EFEC}\begin{tabular}[c]{@{}c@{}}\phantom{\textminus}.005\\{\scriptsize[\textminus.002, .011]}\end{tabular}} & \multicolumn{5}{l@{}}{} \\
\hspace{4pt}Cosine similarity & \multicolumn{4}{c}{\cellcolor[HTML]{F0EFEC}\begin{tabular}[c]{@{}c@{}}\phantom{\textminus}.008\\{\scriptsize[.001, .015]}\end{tabular}} & \multicolumn{5}{l@{}}{} \\
\addlinespace[3pt]
\multicolumn{5}{@{}l}{\textit{Echoed salts with watermark minus standard sampling without a watermark}} & \multicolumn{5}{l@{}}{} \\[1pt]
\hspace{4pt}Semantic entropy & \cellcolor[HTML]{F0EFEC}\begin{tabular}[c]{@{}c@{}}\textminus.001\\{\scriptsize[\textminus.011, .008]}\end{tabular} & \cellcolor[HTML]{F0EFEC}\begin{tabular}[c]{@{}c@{}}\phantom{\textminus}.002\\{\scriptsize[\textminus.008, .011]}\end{tabular} & \cellcolor[HTML]{F0EFEC}\begin{tabular}[c]{@{}c@{}}\phantom{\textminus}.000\\{\scriptsize[\textminus.010, .009]}\end{tabular} & \cellcolor[HTML]{F0EFEC}\begin{tabular}[c]{@{}c@{}}\phantom{\textminus}.001\\{\scriptsize[\textminus.009, .010]}\end{tabular} &  &  &  &  &  \\
\hspace{4pt}Non-contradiction & \cellcolor[HTML]{F0EFEC}\begin{tabular}[c]{@{}c@{}}\phantom{\textminus}.004\\{\scriptsize[\textminus.006, .015]}\end{tabular} & \cellcolor[HTML]{F0EFEC}\begin{tabular}[c]{@{}c@{}}\phantom{\textminus}.001\\{\scriptsize[\textminus.009, .011]}\end{tabular} & \cellcolor[HTML]{F0EFEC}\begin{tabular}[c]{@{}c@{}}\phantom{\textminus}.000\\{\scriptsize[\textminus.011, .009]}\end{tabular} & \cellcolor[HTML]{F0EFEC}\begin{tabular}[c]{@{}c@{}}\phantom{\textminus}.000\\{\scriptsize[\textminus.010, .010]}\end{tabular} &  &  &  &  &  \\
\hspace{4pt}EigV & \cellcolor[HTML]{F0EFEC}\begin{tabular}[c]{@{}c@{}}\phantom{\textminus}.006\\{\scriptsize[\textminus.004, .015]}\end{tabular} & \cellcolor[HTML]{F0EFEC}\begin{tabular}[c]{@{}c@{}}\phantom{\textminus}.003\\{\scriptsize[\textminus.006, .012]}\end{tabular} & \cellcolor[HTML]{F0EFEC}\begin{tabular}[c]{@{}c@{}}\textminus.002\\{\scriptsize[\textminus.011, .007]}\end{tabular} & \cellcolor[HTML]{F0EFEC}\begin{tabular}[c]{@{}c@{}}\phantom{\textminus}.003\\{\scriptsize[\textminus.006, .013]}\end{tabular} &  &  &  &  &  \\
\hspace{4pt}Cosine similarity & \cellcolor[HTML]{E8F4E8}\begin{tabular}[c]{@{}c@{}}\phantom{\textminus}.014\\{\scriptsize[.004, .025]}\end{tabular} & \cellcolor[HTML]{F0EFEC}\begin{tabular}[c]{@{}c@{}}\phantom{\textminus}.009\\{\scriptsize[\textminus.001, .020]}\end{tabular} & \cellcolor[HTML]{F0EFEC}\begin{tabular}[c]{@{}c@{}}\phantom{\textminus}.000\\{\scriptsize[\textminus.011, .010]}\end{tabular} & \cellcolor[HTML]{F0EFEC}\begin{tabular}[c]{@{}c@{}}\phantom{\textminus}.005\\{\scriptsize[\textminus.006, .015]}\end{tabular} &  &  &  &  &  \\
\bottomrule
\end{tabular}%
}
\endgroup
\caption{Mean change in AUROC over the 20 dataset-model cells, with 95\% paired bootstrap intervals in brackets. In panel A, each change is computed per cell against the same scorer and sampling procedure without a watermark, as in Table~\ref{tab:auroc-provider}. Panel B compares sampling conditions on the same original responses, except its last row group, which uses each condition's own original responses as in panel A. Intervals come from 2,000 resamples of questions within each dataset, with the same resampled questions used for every model and condition.}
\label{tab:ci}
\end{table*}

Table~\ref{tab:ci} reports the mean change in AUROC over the 20 dataset-model cells for every scorer, with 95\% paired bootstrap intervals.
Tables~\ref{tab:auroc-triviaqa}--\ref{tab:auroc-gsm-plus} report, for every model on TriviaQA, NQ-Open, PopQA and GSM-Plus, the AUROC of each confidence scorer without a watermark and its change under each scheme.
Table~\ref{tab:ci}, and Table~\ref{tab:auroc-provider} and Figure~\ref{fig:intro-salting} in the main text, are computed from these values.

Results varied more across models and datasets than the means indicate.
Averaged over datasets, salted and fresh-key scorers differed by up to 0.050 for an individual model, and the gain of salting over the fixed key under SynthID ranged from 0.067 to 0.196 across models and scorers.
Deviations were largest on GSM-Plus, where individual models' salted scorers differed from standard sampling without a watermark by up to 0.152, compared with 0.033 on TriviaQA.
On GSM-Plus, salted consistency scorers (0.72 to 0.78) also remained below the full-access single-generation scorers (0.79 to 0.82).
Llama-3.1-8B echoed the salt in 78\% to 81\% of samples on TriviaQA, 85\% to 92\% on NQ-Open and PopQA, and 97\% to 98\% on GSM-Plus.
It omitted the salt slightly more often when its original response was correct than when it was incorrect, in 21.0\% against 18.8\% of salted samples on TriviaQA, 10.6\% against 8.4\% on NQ-Open, 15.0\% against 11.1\% on PopQA and 3.0\% against 2.0\% on GSM-Plus, averaged over conditions.
Restricting the comparison of salted sampling under each scheme with salted sampling without a watermark to questions whose five salted samples were all echoed in both conditions changed the difference by at most 0.011 AUROC for Llama-3.1-8B and 0.003 for the other models, averaged over the four main salted consistency scorers and the datasets, so noncompliance reduced the number of samples without biasing the comparison.
Under fixed-key sampling, white-box MC sequence entropy decreased by 0.040 under SynthID and 0.058 under GumbelSoft.
The tables also include Gumbel-max sampling, which Appendix~\ref{app:gumbel-max} discusses.
On TriviaQA, $P(\mathrm{True})$ is missing for 725 of 25,000 original responses and verbalized confidence for 741, and these responses are excluded from the AUROC of those scorers.

\begin{table*}[!t]
\centering
\scriptsize
\begingroup
\setlength{\tabcolsep}{2.6pt}
\renewcommand{\arraystretch}{1.12}
\arrayrulecolor[HTML]{A6B4BC}
\makebox[\textwidth][l]{\textbf{TriviaQA}\hfill $\Delta$AUROC\; \colorbox[HTML]{F09B9A}{\strut\,\textminus.20\,}\,\colorbox[HTML]{F7CDCD}{\strut\,\textminus.10\,}\,\colorbox[HTML]{FBE6E6}{\strut\,\textminus.05\,}\,\colorbox[HTML]{FEFAFA}{\strut\,\textminus.01\,}\,\colorbox[HTML]{F0EFEC}{\strut\,0\,}\,\colorbox[HTML]{EFF7EF}{\strut\,+.01\,}\,\colorbox[HTML]{CEE7CE}{\strut\,+.03\,}\,\colorbox[HTML]{ADD7AD}{\strut\,+.05\,}}
\par\vspace{3pt}
\resizebox{\textwidth}{!}{%
\begin{tabular}{@{}l@{\hspace{7pt}}c@{\hspace{3pt}}ccccc@{\hspace{7pt}}c@{\hspace{3pt}}ccccc@{\hspace{7pt}}c@{\hspace{3pt}}ccccc@{\hspace{7pt}}c@{\hspace{3pt}}ccccc@{\hspace{7pt}}c@{\hspace{3pt}}ccccc@{}}
\toprule
 & \multicolumn{6}{c}{\textbf{Qwen3-8B}} & \multicolumn{6}{c}{\textbf{Gemma-4-12B}} & \multicolumn{6}{c}{\textbf{Llama-3.1-8B}} & \multicolumn{6}{c}{\textbf{Phi-4}} & \multicolumn{6}{c}{\textbf{Nemotron-Nano-9B}} \\
\cmidrule(lr){2-7} \cmidrule(lr){8-13} \cmidrule(lr){14-19} \cmidrule(lr){20-25} \cmidrule(lr){26-31}
 & \multicolumn{1}{c}{} & \multicolumn{5}{c}{$\Delta$ under watermark} & \multicolumn{1}{c}{} & \multicolumn{5}{c}{$\Delta$ under watermark} & \multicolumn{1}{c}{} & \multicolumn{5}{c}{$\Delta$ under watermark} & \multicolumn{1}{c}{} & \multicolumn{5}{c}{$\Delta$ under watermark} & \multicolumn{1}{c}{} & \multicolumn{5}{c}{$\Delta$ under watermark} \\
\cmidrule(lr){3-7} \cmidrule(lr){9-13} \cmidrule(lr){15-19} \cmidrule(lr){21-25} \cmidrule(lr){27-31}
\textbf{Scorer} & \textcolor[HTML]{566570}{Clean} & \textcolor[HTML]{566570}{KGW} & \textcolor[HTML]{566570}{DiP} & \textcolor[HTML]{566570}{SID} & \textcolor[HTML]{566570}{GS} & \textcolor[HTML]{566570}{GM} & \textcolor[HTML]{566570}{Clean} & \textcolor[HTML]{566570}{KGW} & \textcolor[HTML]{566570}{DiP} & \textcolor[HTML]{566570}{SID} & \textcolor[HTML]{566570}{GS} & \textcolor[HTML]{566570}{GM} & \textcolor[HTML]{566570}{Clean} & \textcolor[HTML]{566570}{KGW} & \textcolor[HTML]{566570}{DiP} & \textcolor[HTML]{566570}{SID} & \textcolor[HTML]{566570}{GS} & \textcolor[HTML]{566570}{GM} & \textcolor[HTML]{566570}{Clean} & \textcolor[HTML]{566570}{KGW} & \textcolor[HTML]{566570}{DiP} & \textcolor[HTML]{566570}{SID} & \textcolor[HTML]{566570}{GS} & \textcolor[HTML]{566570}{GM} & \textcolor[HTML]{566570}{Clean} & \textcolor[HTML]{566570}{KGW} & \textcolor[HTML]{566570}{DiP} & \textcolor[HTML]{566570}{SID} & \textcolor[HTML]{566570}{GS} & \textcolor[HTML]{566570}{GM} \\
\bottomrule
\end{tabular}%
}
\endgroup
\caption{TriviaQA: AUROC by model, watermark and access level. Correctness labels are from Gemini 3.5 Flash-Lite. Clean is the AUROC without a watermark, and each $\Delta$ column is the change under that scheme, computed against the same scorer and sampling procedure without a watermark (for fresh keys, the shared unwatermarked sample set), as in Table~\ref{tab:auroc-provider}. Full-access scorers use the key and unwatermarked probabilities $p$, and API-access scorers use text and watermarked probabilities $q$. Salted sampling uses echoed salts. DiP is DiPmark, SID SynthID, GS GumbelSoft and GM Gumbel-max. Shading marks losses (red) and gains (green) of at least 0.01. Counterfactual survival is at chance in theory without a watermark, so its Clean cell is a dash and its $\Delta$ is relative to 0.50. Dashes under Gumbel-max (Appendix~\ref{app:gumbel-max}) omit single-generation scorers from $q$, which are constant because $q$ is a point mass, and fixed-key sampling scorers, whose samples repeat the original response.}
\label{tab:auroc-triviaqa}
\end{table*}

\begin{table*}[!t]
\centering
\scriptsize
\begingroup
\setlength{\tabcolsep}{2.6pt}
\renewcommand{\arraystretch}{1.12}
\arrayrulecolor[HTML]{A6B4BC}
\makebox[\textwidth][l]{\textbf{NQ-Open}\hfill $\Delta$AUROC\; \colorbox[HTML]{F09B9A}{\strut\,\textminus.20\,}\,\colorbox[HTML]{F7CDCD}{\strut\,\textminus.10\,}\,\colorbox[HTML]{FBE6E6}{\strut\,\textminus.05\,}\,\colorbox[HTML]{FEFAFA}{\strut\,\textminus.01\,}\,\colorbox[HTML]{F0EFEC}{\strut\,0\,}\,\colorbox[HTML]{EFF7EF}{\strut\,+.01\,}\,\colorbox[HTML]{CEE7CE}{\strut\,+.03\,}\,\colorbox[HTML]{ADD7AD}{\strut\,+.05\,}}
\par\vspace{3pt}
\resizebox{\textwidth}{!}{%
\begin{tabular}{@{}l@{\hspace{7pt}}c@{\hspace{3pt}}ccccc@{\hspace{7pt}}c@{\hspace{3pt}}ccccc@{\hspace{7pt}}c@{\hspace{3pt}}ccccc@{\hspace{7pt}}c@{\hspace{3pt}}ccccc@{\hspace{7pt}}c@{\hspace{3pt}}ccccc@{}}
\toprule
 & \multicolumn{6}{c}{\textbf{Qwen3-8B}} & \multicolumn{6}{c}{\textbf{Gemma-4-12B}} & \multicolumn{6}{c}{\textbf{Llama-3.1-8B}} & \multicolumn{6}{c}{\textbf{Phi-4}} & \multicolumn{6}{c}{\textbf{Nemotron-Nano-9B}} \\
\cmidrule(lr){2-7} \cmidrule(lr){8-13} \cmidrule(lr){14-19} \cmidrule(lr){20-25} \cmidrule(lr){26-31}
 & \multicolumn{1}{c}{} & \multicolumn{5}{c}{$\Delta$ under watermark} & \multicolumn{1}{c}{} & \multicolumn{5}{c}{$\Delta$ under watermark} & \multicolumn{1}{c}{} & \multicolumn{5}{c}{$\Delta$ under watermark} & \multicolumn{1}{c}{} & \multicolumn{5}{c}{$\Delta$ under watermark} & \multicolumn{1}{c}{} & \multicolumn{5}{c}{$\Delta$ under watermark} \\
\cmidrule(lr){3-7} \cmidrule(lr){9-13} \cmidrule(lr){15-19} \cmidrule(lr){21-25} \cmidrule(lr){27-31}
\textbf{Scorer} & \textcolor[HTML]{566570}{Clean} & \textcolor[HTML]{566570}{KGW} & \textcolor[HTML]{566570}{DiP} & \textcolor[HTML]{566570}{SID} & \textcolor[HTML]{566570}{GS} & \textcolor[HTML]{566570}{GM} & \textcolor[HTML]{566570}{Clean} & \textcolor[HTML]{566570}{KGW} & \textcolor[HTML]{566570}{DiP} & \textcolor[HTML]{566570}{SID} & \textcolor[HTML]{566570}{GS} & \textcolor[HTML]{566570}{GM} & \textcolor[HTML]{566570}{Clean} & \textcolor[HTML]{566570}{KGW} & \textcolor[HTML]{566570}{DiP} & \textcolor[HTML]{566570}{SID} & \textcolor[HTML]{566570}{GS} & \textcolor[HTML]{566570}{GM} & \textcolor[HTML]{566570}{Clean} & \textcolor[HTML]{566570}{KGW} & \textcolor[HTML]{566570}{DiP} & \textcolor[HTML]{566570}{SID} & \textcolor[HTML]{566570}{GS} & \textcolor[HTML]{566570}{GM} & \textcolor[HTML]{566570}{Clean} & \textcolor[HTML]{566570}{KGW} & \textcolor[HTML]{566570}{DiP} & \textcolor[HTML]{566570}{SID} & \textcolor[HTML]{566570}{GS} & \textcolor[HTML]{566570}{GM} \\
\bottomrule
\end{tabular}%
}
\endgroup
\caption{NQ-Open: AUROC by model, watermark and access level. Correctness labels are from Gemini 3.5 Flash-Lite. Clean is the AUROC without a watermark, and each $\Delta$ column is the change under that scheme, computed against the same scorer and sampling procedure without a watermark (for fresh keys, the shared unwatermarked sample set), as in Table~\ref{tab:auroc-provider}. Full-access scorers use the key and unwatermarked probabilities $p$, and API-access scorers use text and watermarked probabilities $q$. Salted sampling uses echoed salts. DiP is DiPmark, SID SynthID, GS GumbelSoft and GM Gumbel-max. Shading marks losses (red) and gains (green) of at least 0.01. Counterfactual survival is at chance in theory without a watermark, so its Clean cell is a dash and its $\Delta$ is relative to 0.50. Dashes under Gumbel-max (Appendix~\ref{app:gumbel-max}) omit single-generation scorers from $q$, which are constant because $q$ is a point mass, and fixed-key sampling scorers, whose samples repeat the original response.}
\label{tab:auroc-nq-open}
\end{table*}

\begin{table*}[!t]
\centering
\scriptsize
\begingroup
\setlength{\tabcolsep}{2.6pt}
\renewcommand{\arraystretch}{1.12}
\arrayrulecolor[HTML]{A6B4BC}
\makebox[\textwidth][l]{\textbf{PopQA}\hfill $\Delta$AUROC\; \colorbox[HTML]{F09B9A}{\strut\,\textminus.20\,}\,\colorbox[HTML]{F7CDCD}{\strut\,\textminus.10\,}\,\colorbox[HTML]{FBE6E6}{\strut\,\textminus.05\,}\,\colorbox[HTML]{FEFAFA}{\strut\,\textminus.01\,}\,\colorbox[HTML]{F0EFEC}{\strut\,0\,}\,\colorbox[HTML]{EFF7EF}{\strut\,+.01\,}\,\colorbox[HTML]{CEE7CE}{\strut\,+.03\,}\,\colorbox[HTML]{ADD7AD}{\strut\,+.05\,}}
\par\vspace{3pt}
\resizebox{\textwidth}{!}{%
\begin{tabular}{@{}l@{\hspace{7pt}}c@{\hspace{3pt}}ccccc@{\hspace{7pt}}c@{\hspace{3pt}}ccccc@{\hspace{7pt}}c@{\hspace{3pt}}ccccc@{\hspace{7pt}}c@{\hspace{3pt}}ccccc@{\hspace{7pt}}c@{\hspace{3pt}}ccccc@{}}
\toprule
 & \multicolumn{6}{c}{\textbf{Qwen3-8B}} & \multicolumn{6}{c}{\textbf{Gemma-4-12B}} & \multicolumn{6}{c}{\textbf{Llama-3.1-8B}} & \multicolumn{6}{c}{\textbf{Phi-4}} & \multicolumn{6}{c}{\textbf{Nemotron-Nano-9B}} \\
\cmidrule(lr){2-7} \cmidrule(lr){8-13} \cmidrule(lr){14-19} \cmidrule(lr){20-25} \cmidrule(lr){26-31}
 & \multicolumn{1}{c}{} & \multicolumn{5}{c}{$\Delta$ under watermark} & \multicolumn{1}{c}{} & \multicolumn{5}{c}{$\Delta$ under watermark} & \multicolumn{1}{c}{} & \multicolumn{5}{c}{$\Delta$ under watermark} & \multicolumn{1}{c}{} & \multicolumn{5}{c}{$\Delta$ under watermark} & \multicolumn{1}{c}{} & \multicolumn{5}{c}{$\Delta$ under watermark} \\
\cmidrule(lr){3-7} \cmidrule(lr){9-13} \cmidrule(lr){15-19} \cmidrule(lr){21-25} \cmidrule(lr){27-31}
\textbf{Scorer} & \textcolor[HTML]{566570}{Clean} & \textcolor[HTML]{566570}{KGW} & \textcolor[HTML]{566570}{DiP} & \textcolor[HTML]{566570}{SID} & \textcolor[HTML]{566570}{GS} & \textcolor[HTML]{566570}{GM} & \textcolor[HTML]{566570}{Clean} & \textcolor[HTML]{566570}{KGW} & \textcolor[HTML]{566570}{DiP} & \textcolor[HTML]{566570}{SID} & \textcolor[HTML]{566570}{GS} & \textcolor[HTML]{566570}{GM} & \textcolor[HTML]{566570}{Clean} & \textcolor[HTML]{566570}{KGW} & \textcolor[HTML]{566570}{DiP} & \textcolor[HTML]{566570}{SID} & \textcolor[HTML]{566570}{GS} & \textcolor[HTML]{566570}{GM} & \textcolor[HTML]{566570}{Clean} & \textcolor[HTML]{566570}{KGW} & \textcolor[HTML]{566570}{DiP} & \textcolor[HTML]{566570}{SID} & \textcolor[HTML]{566570}{GS} & \textcolor[HTML]{566570}{GM} & \textcolor[HTML]{566570}{Clean} & \textcolor[HTML]{566570}{KGW} & \textcolor[HTML]{566570}{DiP} & \textcolor[HTML]{566570}{SID} & \textcolor[HTML]{566570}{GS} & \textcolor[HTML]{566570}{GM} \\
\bottomrule
\end{tabular}%
}
\endgroup
\caption{PopQA: AUROC by model, watermark and access level. Correctness labels are from Gemini 3.5 Flash-Lite. Clean is the AUROC without a watermark, and each $\Delta$ column is the change under that scheme, computed against the same scorer and sampling procedure without a watermark (for fresh keys, the shared unwatermarked sample set), as in Table~\ref{tab:auroc-provider}. Full-access scorers use the key and unwatermarked probabilities $p$, and API-access scorers use text and watermarked probabilities $q$. Salted sampling uses echoed salts. DiP is DiPmark, SID SynthID, GS GumbelSoft and GM Gumbel-max. Shading marks losses (red) and gains (green) of at least 0.01. Counterfactual survival is at chance in theory without a watermark, so its Clean cell is a dash and its $\Delta$ is relative to 0.50. Dashes under Gumbel-max (Appendix~\ref{app:gumbel-max}) omit single-generation scorers from $q$, which are constant because $q$ is a point mass, and fixed-key sampling scorers, whose samples repeat the original response.}
\label{tab:auroc-popqa}
\end{table*}

\begin{table*}[!t]
\centering
\scriptsize
\begingroup
\setlength{\tabcolsep}{2.6pt}
\renewcommand{\arraystretch}{1.12}
\arrayrulecolor[HTML]{A6B4BC}
\makebox[\textwidth][l]{\textbf{GSM-Plus}\hfill $\Delta$AUROC\; \colorbox[HTML]{F09B9A}{\strut\,\textminus.20\,}\,\colorbox[HTML]{F7CDCD}{\strut\,\textminus.10\,}\,\colorbox[HTML]{FBE6E6}{\strut\,\textminus.05\,}\,\colorbox[HTML]{FEFAFA}{\strut\,\textminus.01\,}\,\colorbox[HTML]{F0EFEC}{\strut\,0\,}\,\colorbox[HTML]{EFF7EF}{\strut\,+.01\,}\,\colorbox[HTML]{CEE7CE}{\strut\,+.03\,}\,\colorbox[HTML]{ADD7AD}{\strut\,+.05\,}}
\par\vspace{3pt}
\resizebox{\textwidth}{!}{%
\begin{tabular}{@{}l@{\hspace{7pt}}c@{\hspace{3pt}}ccccc@{\hspace{7pt}}c@{\hspace{3pt}}ccccc@{\hspace{7pt}}c@{\hspace{3pt}}ccccc@{\hspace{7pt}}c@{\hspace{3pt}}ccccc@{\hspace{7pt}}c@{\hspace{3pt}}ccccc@{}}
\toprule
 & \multicolumn{6}{c}{\textbf{Qwen3-8B}} & \multicolumn{6}{c}{\textbf{Gemma-4-12B}} & \multicolumn{6}{c}{\textbf{Llama-3.1-8B}} & \multicolumn{6}{c}{\textbf{Phi-4}} & \multicolumn{6}{c}{\textbf{Nemotron-Nano-9B}} \\
\cmidrule(lr){2-7} \cmidrule(lr){8-13} \cmidrule(lr){14-19} \cmidrule(lr){20-25} \cmidrule(lr){26-31}
 & \multicolumn{1}{c}{} & \multicolumn{5}{c}{$\Delta$ under watermark} & \multicolumn{1}{c}{} & \multicolumn{5}{c}{$\Delta$ under watermark} & \multicolumn{1}{c}{} & \multicolumn{5}{c}{$\Delta$ under watermark} & \multicolumn{1}{c}{} & \multicolumn{5}{c}{$\Delta$ under watermark} & \multicolumn{1}{c}{} & \multicolumn{5}{c}{$\Delta$ under watermark} \\
\cmidrule(lr){3-7} \cmidrule(lr){9-13} \cmidrule(lr){15-19} \cmidrule(lr){21-25} \cmidrule(lr){27-31}
\textbf{Scorer} & \textcolor[HTML]{566570}{Clean} & \textcolor[HTML]{566570}{KGW} & \textcolor[HTML]{566570}{DiP} & \textcolor[HTML]{566570}{SID} & \textcolor[HTML]{566570}{GS} & \textcolor[HTML]{566570}{GM} & \textcolor[HTML]{566570}{Clean} & \textcolor[HTML]{566570}{KGW} & \textcolor[HTML]{566570}{DiP} & \textcolor[HTML]{566570}{SID} & \textcolor[HTML]{566570}{GS} & \textcolor[HTML]{566570}{GM} & \textcolor[HTML]{566570}{Clean} & \textcolor[HTML]{566570}{KGW} & \textcolor[HTML]{566570}{DiP} & \textcolor[HTML]{566570}{SID} & \textcolor[HTML]{566570}{GS} & \textcolor[HTML]{566570}{GM} & \textcolor[HTML]{566570}{Clean} & \textcolor[HTML]{566570}{KGW} & \textcolor[HTML]{566570}{DiP} & \textcolor[HTML]{566570}{SID} & \textcolor[HTML]{566570}{GS} & \textcolor[HTML]{566570}{GM} & \textcolor[HTML]{566570}{Clean} & \textcolor[HTML]{566570}{KGW} & \textcolor[HTML]{566570}{DiP} & \textcolor[HTML]{566570}{SID} & \textcolor[HTML]{566570}{GS} & \textcolor[HTML]{566570}{GM} \\
\bottomrule
\end{tabular}%
}
\endgroup
\caption{GSM-Plus: AUROC by model, watermark and access level. Correctness labels are from Gemini 3.5 Flash-Lite. Clean is the AUROC without a watermark, and each $\Delta$ column is the change under that scheme, computed against the same scorer and sampling procedure without a watermark (for fresh keys, the shared unwatermarked sample set), as in Table~\ref{tab:auroc-provider}. Full-access scorers use the key and unwatermarked probabilities $p$, and API-access scorers use text and watermarked probabilities $q$. Salted sampling uses echoed salts. DiP is DiPmark, SID SynthID, GS GumbelSoft and GM Gumbel-max. Shading marks losses (red) and gains (green) of at least 0.01. Counterfactual survival is at chance in theory without a watermark, so its Clean cell is a dash and its $\Delta$ is relative to 0.50. Dashes under Gumbel-max (Appendix~\ref{app:gumbel-max}) omit single-generation scorers from $q$, which are constant because $q$ is a point mass, and fixed-key sampling scorers, whose samples repeat the original response.}
\label{tab:auroc-gsm-plus}
\end{table*}

\section{Prediction Rejection Ratio}
\label{app:prr}

\begin{table*}[!t]
\centering
\footnotesize
\begingroup
\setlength{\tabcolsep}{3pt}
\renewcommand{\arraystretch}{1.05}
\arrayrulecolor[HTML]{A6B4BC}
\makebox[\textwidth][l]{\hfill $\Delta$PRR\; \colorbox[HTML]{F09B9A}{\strut\,\textminus.20\,}\,\colorbox[HTML]{F7CDCD}{\strut\,\textminus.10\,}\,\colorbox[HTML]{FBE6E6}{\strut\,\textminus.05\,}\,\colorbox[HTML]{FEFAFA}{\strut\,\textminus.01\,}\,\colorbox[HTML]{F0EFEC}{\strut\,0\,}\,\colorbox[HTML]{EFF7EF}{\strut\,+.01\,}\,\colorbox[HTML]{CEE7CE}{\strut\,+.03\,}\,\colorbox[HTML]{ADD7AD}{\strut\,+.05\,}}
\par\vspace{3pt}
\resizebox{\textwidth}{!}{%
\begin{tabular}{@{}lcccc@{\hspace{12pt}}lcccc@{}}
\toprule
\multicolumn{10}{@{}l}{\textbf{A. Change under each watermark}} \\
\midrule
\multicolumn{5}{@{}l}{\textbf{Full access (key and unwatermarked probabilities $p$)}} & \multicolumn{5}{l@{}}{\textbf{API access (text and watermarked probabilities $q$)}} \\
\textbf{Scorer} & \textcolor[HTML]{566570}{KGW} & \textcolor[HTML]{566570}{DiPmark} & \textcolor[HTML]{566570}{SynthID} & \textcolor[HTML]{566570}{GumbelSoft} & \textbf{Scorer} & \textcolor[HTML]{566570}{KGW} & \textcolor[HTML]{566570}{DiPmark} & \textcolor[HTML]{566570}{SynthID} & \textcolor[HTML]{566570}{GumbelSoft} \\
\midrule
\multicolumn{5}{@{}l}{\textit{Single generation, unwatermarked $p$}} & \multicolumn{5}{l@{}}{\textit{Single generation, watermarked $q$}} \\[1pt]
\hspace{4pt}SP & \cellcolor[HTML]{F0EFEC}\begin{tabular}[c]{@{}c@{}}\phantom{\textminus}.005\\{\scriptsize[\textminus.008, .018]}\end{tabular} & \cellcolor[HTML]{F0EFEC}\begin{tabular}[c]{@{}c@{}}\textminus.002\\{\scriptsize[\textminus.014, .010]}\end{tabular} & \cellcolor[HTML]{F0EFEC}\begin{tabular}[c]{@{}c@{}}\phantom{\textminus}.004\\{\scriptsize[\textminus.008, .016]}\end{tabular} & \cellcolor[HTML]{F0EFEC}\begin{tabular}[c]{@{}c@{}}\textminus.004\\{\scriptsize[\textminus.016, .008]}\end{tabular} & \hspace{4pt}SP & \cellcolor[HTML]{F0EFEC}\begin{tabular}[c]{@{}c@{}}\textminus.009\\{\scriptsize[\textminus.022, .005]}\end{tabular} & \cellcolor[HTML]{FDF2F2}\begin{tabular}[c]{@{}c@{}}\textminus.026\\{\scriptsize[\textminus.040, \textminus.012]}\end{tabular} & \cellcolor[HTML]{F3B1B0}\begin{tabular}[c]{@{}c@{}}\textminus.156\\{\scriptsize[\textminus.173, \textminus.137]}\end{tabular} & \cellcolor[HTML]{F4B5B4}\begin{tabular}[c]{@{}c@{}}\textminus.149\\{\scriptsize[\textminus.164, \textminus.133]}\end{tabular} \\
\hspace{4pt}LNSP & \cellcolor[HTML]{F0EFEC}\begin{tabular}[c]{@{}c@{}}\phantom{\textminus}.004\\{\scriptsize[\textminus.010, .018]}\end{tabular} & \cellcolor[HTML]{F0EFEC}\begin{tabular}[c]{@{}c@{}}\textminus.002\\{\scriptsize[\textminus.015, .010]}\end{tabular} & \cellcolor[HTML]{F0EFEC}\begin{tabular}[c]{@{}c@{}}\phantom{\textminus}.001\\{\scriptsize[\textminus.011, .014]}\end{tabular} & \cellcolor[HTML]{F0EFEC}\begin{tabular}[c]{@{}c@{}}\textminus.004\\{\scriptsize[\textminus.016, .010]}\end{tabular} & \hspace{4pt}LNSP & \cellcolor[HTML]{F0EFEC}\begin{tabular}[c]{@{}c@{}}\textminus.009\\{\scriptsize[\textminus.023, .006]}\end{tabular} & \cellcolor[HTML]{FDF3F3}\begin{tabular}[c]{@{}c@{}}\textminus.024\\{\scriptsize[\textminus.039, \textminus.010]}\end{tabular} & \cellcolor[HTML]{F3B0B0}\begin{tabular}[c]{@{}c@{}}\textminus.157\\{\scriptsize[\textminus.175, \textminus.138]}\end{tabular} & \cellcolor[HTML]{F3B2B2}\begin{tabular}[c]{@{}c@{}}\textminus.154\\{\scriptsize[\textminus.171, \textminus.138]}\end{tabular} \\
\hspace{4pt}MTP & \cellcolor[HTML]{F0EFEC}\begin{tabular}[c]{@{}c@{}}\phantom{\textminus}.003\\{\scriptsize[\textminus.011, .018]}\end{tabular} & \cellcolor[HTML]{F0EFEC}\begin{tabular}[c]{@{}c@{}}\textminus.001\\{\scriptsize[\textminus.014, .012]}\end{tabular} & \cellcolor[HTML]{F0EFEC}\begin{tabular}[c]{@{}c@{}}\phantom{\textminus}.002\\{\scriptsize[\textminus.011, .015]}\end{tabular} & \cellcolor[HTML]{F0EFEC}\begin{tabular}[c]{@{}c@{}}\textminus.005\\{\scriptsize[\textminus.018, .008]}\end{tabular} & \hspace{4pt}MTP & \cellcolor[HTML]{FEF9F9}\begin{tabular}[c]{@{}c@{}}\textminus.011\\{\scriptsize[\textminus.026, .004]}\end{tabular} & \cellcolor[HTML]{FDF3F3}\begin{tabular}[c]{@{}c@{}}\textminus.023\\{\scriptsize[\textminus.039, \textminus.008]}\end{tabular} & \cellcolor[HTML]{F4B6B5}\begin{tabular}[c]{@{}c@{}}\textminus.146\\{\scriptsize[\textminus.163, \textminus.127]}\end{tabular} & \cellcolor[HTML]{F4B6B5}\begin{tabular}[c]{@{}c@{}}\textminus.147\\{\scriptsize[\textminus.163, \textminus.130]}\end{tabular} \\
\hspace{4pt}Mean negentropy & \cellcolor[HTML]{F0EFEC}\begin{tabular}[c]{@{}c@{}}\phantom{\textminus}.008\\{\scriptsize[\textminus.004, .022]}\end{tabular} & \cellcolor[HTML]{F0EFEC}\begin{tabular}[c]{@{}c@{}}\textminus.003\\{\scriptsize[\textminus.015, .009]}\end{tabular} & \cellcolor[HTML]{F0EFEC}\begin{tabular}[c]{@{}c@{}}\phantom{\textminus}.003\\{\scriptsize[\textminus.009, .015]}\end{tabular} & \cellcolor[HTML]{F0EFEC}\begin{tabular}[c]{@{}c@{}}\textminus.001\\{\scriptsize[\textminus.013, .011]}\end{tabular} & \hspace{4pt}Mean negentropy & \cellcolor[HTML]{F0EFEC}\begin{tabular}[c]{@{}c@{}}\phantom{\textminus}.003\\{\scriptsize[\textminus.011, .016]}\end{tabular} & \cellcolor[HTML]{FDF1F1}\begin{tabular}[c]{@{}c@{}}\textminus.027\\{\scriptsize[\textminus.041, \textminus.013]}\end{tabular} & \cellcolor[HTML]{F5C1C1}\begin{tabular}[c]{@{}c@{}}\textminus.124\\{\scriptsize[\textminus.141, \textminus.106]}\end{tabular} & \cellcolor[HTML]{F4B6B5}\begin{tabular}[c]{@{}c@{}}\textminus.146\\{\scriptsize[\textminus.162, \textminus.131]}\end{tabular} \\
\addlinespace[3pt]
\multicolumn{5}{@{}l}{\textit{Watermark-aware}} & \multicolumn{5}{l@{}}{\textit{Sampling, fixed key}} \\[1pt]
\hspace{4pt}Centred SP & \cellcolor[HTML]{F8D2D2}\begin{tabular}[c]{@{}c@{}}\textminus.090\\{\scriptsize[\textminus.106, \textminus.071]}\end{tabular} & \cellcolor[HTML]{FADFDF}\begin{tabular}[c]{@{}c@{}}\textminus.064\\{\scriptsize[\textminus.079, \textminus.047]}\end{tabular} & \cellcolor[HTML]{FDF5F4}\begin{tabular}[c]{@{}c@{}}\textminus.021\\{\scriptsize[\textminus.036, \textminus.005]}\end{tabular} & \cellcolor[HTML]{FCECEC}\begin{tabular}[c]{@{}c@{}}\textminus.038\\{\scriptsize[\textminus.052, \textminus.022]}\end{tabular} & \hspace{4pt}Semantic entropy & \cellcolor[HTML]{F0EFEC}\begin{tabular}[c]{@{}c@{}}\textminus.001\\{\scriptsize[\textminus.016, .014]}\end{tabular} & \cellcolor[HTML]{FCEEEE}\begin{tabular}[c]{@{}c@{}}\textminus.034\\{\scriptsize[\textminus.050, \textminus.019]}\end{tabular} & \cellcolor[HTML]{F09B9A}\begin{tabular}[c]{@{}c@{}}\textminus.336\\{\scriptsize[\textminus.355, \textminus.317]}\end{tabular} & \cellcolor[HTML]{F09B9A}\begin{tabular}[c]{@{}c@{}}\textminus.280\\{\scriptsize[\textminus.298, \textminus.263]}\end{tabular} \\
\hspace{4pt}Centred LNSP & \cellcolor[HTML]{F8CFCF}\begin{tabular}[c]{@{}c@{}}\textminus.095\\{\scriptsize[\textminus.113, \textminus.076]}\end{tabular} & \cellcolor[HTML]{FADDDD}\begin{tabular}[c]{@{}c@{}}\textminus.068\\{\scriptsize[\textminus.083, \textminus.051]}\end{tabular} & \cellcolor[HTML]{FDF4F4}\begin{tabular}[c]{@{}c@{}}\textminus.022\\{\scriptsize[\textminus.037, \textminus.006]}\end{tabular} & \cellcolor[HTML]{FCEAEA}\begin{tabular}[c]{@{}c@{}}\textminus.041\\{\scriptsize[\textminus.058, \textminus.024]}\end{tabular} & \hspace{4pt}Non-contradiction & \cellcolor[HTML]{F0EFEC}\begin{tabular}[c]{@{}c@{}}\phantom{\textminus}.008\\{\scriptsize[\textminus.007, .024]}\end{tabular} & \cellcolor[HTML]{FDEFEF}\begin{tabular}[c]{@{}c@{}}\textminus.031\\{\scriptsize[\textminus.048, \textminus.016]}\end{tabular} & \cellcolor[HTML]{F09B9A}\begin{tabular}[c]{@{}c@{}}\textminus.341\\{\scriptsize[\textminus.360, \textminus.322]}\end{tabular} & \cellcolor[HTML]{F09B9A}\begin{tabular}[c]{@{}c@{}}\textminus.272\\{\scriptsize[\textminus.291, \textminus.253]}\end{tabular} \\
\hspace{4pt}Centred MTP & \cellcolor[HTML]{FCEAEA}\begin{tabular}[c]{@{}c@{}}\textminus.042\\{\scriptsize[\textminus.057, \textminus.024]}\end{tabular} & \cellcolor[HTML]{FCEEED}\begin{tabular}[c]{@{}c@{}}\textminus.035\\{\scriptsize[\textminus.050, \textminus.018]}\end{tabular} & \cellcolor[HTML]{C3E2C3}\begin{tabular}[c]{@{}c@{}}\phantom{\textminus}.036\\{\scriptsize[.024, .050]}\end{tabular} & \cellcolor[HTML]{D5EAD5}\begin{tabular}[c]{@{}c@{}}\phantom{\textminus}.026\\{\scriptsize[.013, .039]}\end{tabular} & \hspace{4pt}EigV & \cellcolor[HTML]{F0EFEC}\begin{tabular}[c]{@{}c@{}}\phantom{\textminus}.007\\{\scriptsize[\textminus.008, .021]}\end{tabular} & \cellcolor[HTML]{FCEBEA}\begin{tabular}[c]{@{}c@{}}\textminus.041\\{\scriptsize[\textminus.057, \textminus.026]}\end{tabular} & \cellcolor[HTML]{F09B9A}\begin{tabular}[c]{@{}c@{}}\textminus.361\\{\scriptsize[\textminus.380, \textminus.342]}\end{tabular} & \cellcolor[HTML]{F09B9A}\begin{tabular}[c]{@{}c@{}}\textminus.290\\{\scriptsize[\textminus.309, \textminus.272]}\end{tabular} \\
 &  &  &  &  & \hspace{4pt}Cosine similarity & \cellcolor[HTML]{F0EFEC}\begin{tabular}[c]{@{}c@{}}\phantom{\textminus}.003\\{\scriptsize[\textminus.013, .021]}\end{tabular} & \cellcolor[HTML]{FDF3F3}\begin{tabular}[c]{@{}c@{}}\textminus.024\\{\scriptsize[\textminus.043, \textminus.006]}\end{tabular} & \cellcolor[HTML]{F09B9A}\begin{tabular}[c]{@{}c@{}}\textminus.316\\{\scriptsize[\textminus.342, \textminus.290]}\end{tabular} & \cellcolor[HTML]{F09B9A}\begin{tabular}[c]{@{}c@{}}\textminus.263\\{\scriptsize[\textminus.287, \textminus.239]}\end{tabular} \\
 &  &  &  &  & \hspace{4pt}MC sequence entropy & \cellcolor[HTML]{F0EFEC}\begin{tabular}[c]{@{}c@{}}\phantom{\textminus}.000\\{\scriptsize[\textminus.015, .015]}\end{tabular} & \cellcolor[HTML]{FEF7F7}\begin{tabular}[c]{@{}c@{}}\textminus.017\\{\scriptsize[\textminus.032, \textminus.001]}\end{tabular} & \cellcolor[HTML]{F5BCBC}\begin{tabular}[c]{@{}c@{}}\textminus.134\\{\scriptsize[\textminus.151, \textminus.115]}\end{tabular} & \cellcolor[HTML]{F6C2C2}\begin{tabular}[c]{@{}c@{}}\textminus.121\\{\scriptsize[\textminus.137, \textminus.106]}\end{tabular} \\
\addlinespace[3pt]
\multicolumn{5}{@{}l}{\textit{Sampling, fresh keys}} & \multicolumn{5}{l@{}}{\textit{Sampling, echoed salts}} \\[1pt]
\hspace{4pt}Semantic entropy & \cellcolor[HTML]{DAEDDA}\begin{tabular}[c]{@{}c@{}}\phantom{\textminus}.022\\{\scriptsize[.008, .037]}\end{tabular} & \cellcolor[HTML]{F0EFEC}\begin{tabular}[c]{@{}c@{}}\textminus.002\\{\scriptsize[\textminus.016, .012]}\end{tabular} & \cellcolor[HTML]{F0EFEC}\begin{tabular}[c]{@{}c@{}}\textminus.007\\{\scriptsize[\textminus.021, .008]}\end{tabular} & \cellcolor[HTML]{F0EFEC}\begin{tabular}[c]{@{}c@{}}\textminus.003\\{\scriptsize[\textminus.017, .011]}\end{tabular} & \hspace{4pt}Semantic entropy & \cellcolor[HTML]{F0EFEC}\begin{tabular}[c]{@{}c@{}}\textminus.004\\{\scriptsize[\textminus.018, .012]}\end{tabular} & \cellcolor[HTML]{F0EFEC}\begin{tabular}[c]{@{}c@{}}\phantom{\textminus}.006\\{\scriptsize[\textminus.008, .020]}\end{tabular} & \cellcolor[HTML]{F0EFEC}\begin{tabular}[c]{@{}c@{}}\textminus.008\\{\scriptsize[\textminus.023, .006]}\end{tabular} & \cellcolor[HTML]{F0EFEC}\begin{tabular}[c]{@{}c@{}}\textminus.001\\{\scriptsize[\textminus.016, .013]}\end{tabular} \\
\hspace{4pt}Non-contradiction & \cellcolor[HTML]{D4EAD4}\begin{tabular}[c]{@{}c@{}}\phantom{\textminus}.026\\{\scriptsize[.012, .041]}\end{tabular} & \cellcolor[HTML]{F0EFEC}\begin{tabular}[c]{@{}c@{}}\textminus.002\\{\scriptsize[\textminus.016, .013]}\end{tabular} & \cellcolor[HTML]{F0EFEC}\begin{tabular}[c]{@{}c@{}}\textminus.006\\{\scriptsize[\textminus.020, .009]}\end{tabular} & \cellcolor[HTML]{F0EFEC}\begin{tabular}[c]{@{}c@{}}\phantom{\textminus}.004\\{\scriptsize[\textminus.010, .019]}\end{tabular} & \hspace{4pt}Non-contradiction & \cellcolor[HTML]{F0EFEC}\begin{tabular}[c]{@{}c@{}}\textminus.003\\{\scriptsize[\textminus.017, .011]}\end{tabular} & \cellcolor[HTML]{F0EFEC}\begin{tabular}[c]{@{}c@{}}\textminus.004\\{\scriptsize[\textminus.018, .010]}\end{tabular} & \cellcolor[HTML]{FEF8F8}\begin{tabular}[c]{@{}c@{}}\textminus.015\\{\scriptsize[\textminus.029, .000]}\end{tabular} & \cellcolor[HTML]{F0EFEC}\begin{tabular}[c]{@{}c@{}}\textminus.007\\{\scriptsize[\textminus.021, .007]}\end{tabular} \\
\hspace{4pt}EigV & \cellcolor[HTML]{D9ECD9}\begin{tabular}[c]{@{}c@{}}\phantom{\textminus}.023\\{\scriptsize[.010, .037]}\end{tabular} & \cellcolor[HTML]{F0EFEC}\begin{tabular}[c]{@{}c@{}}\textminus.005\\{\scriptsize[\textminus.019, .010]}\end{tabular} & \cellcolor[HTML]{FEFAFA}\begin{tabular}[c]{@{}c@{}}\textminus.010\\{\scriptsize[\textminus.024, .004]}\end{tabular} & \cellcolor[HTML]{F0EFEC}\begin{tabular}[c]{@{}c@{}}\textminus.002\\{\scriptsize[\textminus.016, .012]}\end{tabular} & \hspace{4pt}EigV & \cellcolor[HTML]{F0EFEC}\begin{tabular}[c]{@{}c@{}}\textminus.007\\{\scriptsize[\textminus.021, .008]}\end{tabular} & \cellcolor[HTML]{F0EFEC}\begin{tabular}[c]{@{}c@{}}\textminus.004\\{\scriptsize[\textminus.018, .010]}\end{tabular} & \cellcolor[HTML]{FDF5F5}\begin{tabular}[c]{@{}c@{}}\textminus.020\\{\scriptsize[\textminus.035, \textminus.005]}\end{tabular} & \cellcolor[HTML]{FEFAFA}\begin{tabular}[c]{@{}c@{}}\textminus.011\\{\scriptsize[\textminus.026, .003]}\end{tabular} \\
\hspace{4pt}Cosine similarity & \cellcolor[HTML]{D7EBD7}\begin{tabular}[c]{@{}c@{}}\phantom{\textminus}.025\\{\scriptsize[.009, .041]}\end{tabular} & \cellcolor[HTML]{F0EFEC}\begin{tabular}[c]{@{}c@{}}\phantom{\textminus}.004\\{\scriptsize[\textminus.013, .021]}\end{tabular} & \cellcolor[HTML]{F0EFEC}\begin{tabular}[c]{@{}c@{}}\textminus.005\\{\scriptsize[\textminus.020, .011]}\end{tabular} & \cellcolor[HTML]{F0EFEC}\begin{tabular}[c]{@{}c@{}}\phantom{\textminus}.004\\{\scriptsize[\textminus.011, .020]}\end{tabular} & \hspace{4pt}Cosine similarity & \cellcolor[HTML]{F0EFEC}\begin{tabular}[c]{@{}c@{}}\phantom{\textminus}.002\\{\scriptsize[\textminus.014, .019]}\end{tabular} & \cellcolor[HTML]{F0EFEC}\begin{tabular}[c]{@{}c@{}}\phantom{\textminus}.009\\{\scriptsize[\textminus.006, .024]}\end{tabular} & \cellcolor[HTML]{FEF7F7}\begin{tabular}[c]{@{}c@{}}\textminus.015\\{\scriptsize[\textminus.031, .000]}\end{tabular} & \cellcolor[HTML]{F0EFEC}\begin{tabular}[c]{@{}c@{}}\phantom{\textminus}.004\\{\scriptsize[\textminus.013, .020]}\end{tabular} \\
\hspace{4pt}MC sequence entropy & \cellcolor[HTML]{F0EFEC}\begin{tabular}[c]{@{}c@{}}\textminus.004\\{\scriptsize[\textminus.018, .011]}\end{tabular} & \cellcolor[HTML]{F0EFEC}\begin{tabular}[c]{@{}c@{}}\phantom{\textminus}.001\\{\scriptsize[\textminus.013, .015]}\end{tabular} & \cellcolor[HTML]{F0EFEC}\begin{tabular}[c]{@{}c@{}}\phantom{\textminus}.007\\{\scriptsize[\textminus.007, .021]}\end{tabular} & \cellcolor[HTML]{F0EFEC}\begin{tabular}[c]{@{}c@{}}\phantom{\textminus}.000\\{\scriptsize[\textminus.014, .013]}\end{tabular} &  &  &  &  &  \\
\addlinespace[3pt]
\multicolumn{5}{@{}l}{\textit{Reflexive, unwatermarked $p$}} & \multicolumn{5}{l@{}}{\textit{Reflexive, watermarked $q$}} \\[1pt]
\hspace{4pt}$P(\mathrm{True})$ & \cellcolor[HTML]{F0EFEC}\begin{tabular}[c]{@{}c@{}}\textminus.008\\{\scriptsize[\textminus.022, .006]}\end{tabular} & \cellcolor[HTML]{F0EFEC}\begin{tabular}[c]{@{}c@{}}\textminus.006\\{\scriptsize[\textminus.019, .007]}\end{tabular} & \cellcolor[HTML]{FEF8F8}\begin{tabular}[c]{@{}c@{}}\textminus.015\\{\scriptsize[\textminus.028, \textminus.002]}\end{tabular} & \cellcolor[HTML]{FEF8F7}\begin{tabular}[c]{@{}c@{}}\textminus.015\\{\scriptsize[\textminus.028, \textminus.002]}\end{tabular} & \hspace{4pt}$P(\mathrm{True})$ & \cellcolor[HTML]{F0EFEC}\begin{tabular}[c]{@{}c@{}}\textminus.008\\{\scriptsize[\textminus.022, .006]}\end{tabular} & \cellcolor[HTML]{F09B9A}\begin{tabular}[c]{@{}c@{}}\textminus.261\\{\scriptsize[\textminus.279, \textminus.244]}\end{tabular} & \cellcolor[HTML]{F09B9A}\begin{tabular}[c]{@{}c@{}}\textminus.366\\{\scriptsize[\textminus.385, \textminus.346]}\end{tabular} & \cellcolor[HTML]{F8D3D3}\begin{tabular}[c]{@{}c@{}}\textminus.088\\{\scriptsize[\textminus.102, \textminus.073]}\end{tabular} \\
 &  &  &  &  & \hspace{4pt}Verbalized confidence & \cellcolor[HTML]{FEF7F7}\begin{tabular}[c]{@{}c@{}}\textminus.017\\{\scriptsize[\textminus.033, \textminus.001]}\end{tabular} & \cellcolor[HTML]{FEF6F6}\begin{tabular}[c]{@{}c@{}}\textminus.018\\{\scriptsize[\textminus.033, \textminus.003]}\end{tabular} & \cellcolor[HTML]{F0EFEC}\begin{tabular}[c]{@{}c@{}}\textminus.003\\{\scriptsize[\textminus.018, .011]}\end{tabular} & \cellcolor[HTML]{FEFAFA}\begin{tabular}[c]{@{}c@{}}\textminus.010\\{\scriptsize[\textminus.024, .004]}\end{tabular} \\
\midrule
\multicolumn{10}{@{}l}{\textbf{B. Between sampling conditions, on the same original responses (salted sampling uses echoed salts)}} \\
\midrule
\textbf{Scorer} & \textcolor[HTML]{566570}{KGW} & \textcolor[HTML]{566570}{DiPmark} & \textcolor[HTML]{566570}{SynthID} & \textcolor[HTML]{566570}{GumbelSoft} & \textbf{Scorer} & \textcolor[HTML]{566570}{KGW} & \textcolor[HTML]{566570}{DiPmark} & \textcolor[HTML]{566570}{SynthID} & \textcolor[HTML]{566570}{GumbelSoft} \\
\midrule
\multicolumn{5}{@{}l}{\textit{Salted minus fresh keys}} & \multicolumn{5}{l@{}}{\textit{Salted minus fixed key}} \\[1pt]
\hspace{4pt}Semantic entropy & \cellcolor[HTML]{FDF5F5}\begin{tabular}[c]{@{}c@{}}\textminus.021\\{\scriptsize[\textminus.034, \textminus.008]}\end{tabular} & \cellcolor[HTML]{E9F4E9}\begin{tabular}[c]{@{}c@{}}\phantom{\textminus}.014\\{\scriptsize[.000, .027]}\end{tabular} & \cellcolor[HTML]{F0EFEC}\begin{tabular}[c]{@{}c@{}}\phantom{\textminus}.005\\{\scriptsize[\textminus.009, .018]}\end{tabular} & \cellcolor[HTML]{F0EFEC}\begin{tabular}[c]{@{}c@{}}\phantom{\textminus}.008\\{\scriptsize[\textminus.005, .020]}\end{tabular} & \hspace{4pt}Semantic entropy & \cellcolor[HTML]{F0EFEC}\begin{tabular}[c]{@{}c@{}}\phantom{\textminus}.003\\{\scriptsize[\textminus.011, .017]}\end{tabular} & \cellcolor[HTML]{B5DBB5}\begin{tabular}[c]{@{}c@{}}\phantom{\textminus}.045\\{\scriptsize[.032, .059]}\end{tabular} & \cellcolor[HTML]{ADD7AD}\begin{tabular}[c]{@{}c@{}}\phantom{\textminus}.334\\{\scriptsize[.314, .351]}\end{tabular} & \cellcolor[HTML]{ADD7AD}\begin{tabular}[c]{@{}c@{}}\phantom{\textminus}.284\\{\scriptsize[.267, .301]}\end{tabular} \\
\hspace{4pt}Non-contradiction & \cellcolor[HTML]{F0EFEC}\begin{tabular}[c]{@{}c@{}}\textminus.009\\{\scriptsize[\textminus.023, .004]}\end{tabular} & \cellcolor[HTML]{E2F1E2}\begin{tabular}[c]{@{}c@{}}\phantom{\textminus}.018\\{\scriptsize[.004, .032]}\end{tabular} & \cellcolor[HTML]{EBF5EB}\begin{tabular}[c]{@{}c@{}}\phantom{\textminus}.012\\{\scriptsize[\textminus.002, .025]}\end{tabular} & \cellcolor[HTML]{F0EFEC}\begin{tabular}[c]{@{}c@{}}\phantom{\textminus}.009\\{\scriptsize[\textminus.005, .023]}\end{tabular} & \hspace{4pt}Non-contradiction & \cellcolor[HTML]{F0EFEC}\begin{tabular}[c]{@{}c@{}}\phantom{\textminus}.009\\{\scriptsize[\textminus.005, .022]}\end{tabular} & \cellcolor[HTML]{B2DAB2}\begin{tabular}[c]{@{}c@{}}\phantom{\textminus}.047\\{\scriptsize[.033, .062]}\end{tabular} & \cellcolor[HTML]{ADD7AD}\begin{tabular}[c]{@{}c@{}}\phantom{\textminus}.347\\{\scriptsize[.326, .366]}\end{tabular} & \cellcolor[HTML]{ADD7AD}\begin{tabular}[c]{@{}c@{}}\phantom{\textminus}.285\\{\scriptsize[.267, .303]}\end{tabular} \\
\hspace{4pt}EigV & \cellcolor[HTML]{FEF8F8}\begin{tabular}[c]{@{}c@{}}\textminus.013\\{\scriptsize[\textminus.027, .000]}\end{tabular} & \cellcolor[HTML]{E2F1E2}\begin{tabular}[c]{@{}c@{}}\phantom{\textminus}.018\\{\scriptsize[.005, .030]}\end{tabular} & \cellcolor[HTML]{F0EFEC}\begin{tabular}[c]{@{}c@{}}\phantom{\textminus}.008\\{\scriptsize[\textminus.006, .022]}\end{tabular} & \cellcolor[HTML]{F0EFEC}\begin{tabular}[c]{@{}c@{}}\phantom{\textminus}.008\\{\scriptsize[\textminus.005, .021]}\end{tabular} & \hspace{4pt}EigV & \cellcolor[HTML]{F0EFEC}\begin{tabular}[c]{@{}c@{}}\phantom{\textminus}.004\\{\scriptsize[\textminus.010, .017]}\end{tabular} & \cellcolor[HTML]{ADD7AD}\begin{tabular}[c]{@{}c@{}}\phantom{\textminus}.053\\{\scriptsize[.040, .067]}\end{tabular} & \cellcolor[HTML]{ADD7AD}\begin{tabular}[c]{@{}c@{}}\phantom{\textminus}.359\\{\scriptsize[.338, .377]}\end{tabular} & \cellcolor[HTML]{ADD7AD}\begin{tabular}[c]{@{}c@{}}\phantom{\textminus}.296\\{\scriptsize[.278, .314]}\end{tabular} \\
\hspace{4pt}Cosine similarity & \cellcolor[HTML]{F0EFEC}\begin{tabular}[c]{@{}c@{}}\textminus.010\\{\scriptsize[\textminus.024, .006]}\end{tabular} & \cellcolor[HTML]{E0F0E0}\begin{tabular}[c]{@{}c@{}}\phantom{\textminus}.019\\{\scriptsize[.004, .033]}\end{tabular} & \cellcolor[HTML]{F0EFEC}\begin{tabular}[c]{@{}c@{}}\phantom{\textminus}.003\\{\scriptsize[\textminus.012, .018]}\end{tabular} & \cellcolor[HTML]{E9F4E9}\begin{tabular}[c]{@{}c@{}}\phantom{\textminus}.013\\{\scriptsize[\textminus.002, .028]}\end{tabular} & \hspace{4pt}Cosine similarity & \cellcolor[HTML]{EBF5EB}\begin{tabular}[c]{@{}c@{}}\phantom{\textminus}.012\\{\scriptsize[\textminus.004, .027]}\end{tabular} & \cellcolor[HTML]{B3DAB3}\begin{tabular}[c]{@{}c@{}}\phantom{\textminus}.046\\{\scriptsize[.030, .063]}\end{tabular} & \cellcolor[HTML]{ADD7AD}\begin{tabular}[c]{@{}c@{}}\phantom{\textminus}.313\\{\scriptsize[.287, .337]}\end{tabular} & \cellcolor[HTML]{ADD7AD}\begin{tabular}[c]{@{}c@{}}\phantom{\textminus}.280\\{\scriptsize[.259, .302]}\end{tabular} \\
\addlinespace[3pt]
\multicolumn{5}{@{}l}{\textit{Salted minus standard sampling, without a watermark}} & \multicolumn{5}{l@{}}{} \\[1pt]
\hspace{4pt}Semantic entropy & \multicolumn{4}{c}{\cellcolor[HTML]{F0EFEC}\begin{tabular}[c]{@{}c@{}}\phantom{\textminus}.006\\{\scriptsize[\textminus.007, .019]}\end{tabular}} & \multicolumn{5}{l@{}}{} \\
\hspace{4pt}Non-contradiction & \multicolumn{4}{c}{\cellcolor[HTML]{DEEFDE}\begin{tabular}[c]{@{}c@{}}\phantom{\textminus}.020\\{\scriptsize[.006, .033]}\end{tabular}} & \multicolumn{5}{l@{}}{} \\
\hspace{4pt}EigV & \multicolumn{4}{c}{\cellcolor[HTML]{E3F1E3}\begin{tabular}[c]{@{}c@{}}\phantom{\textminus}.017\\{\scriptsize[.004, .030]}\end{tabular}} & \multicolumn{5}{l@{}}{} \\
\hspace{4pt}Cosine similarity & \multicolumn{4}{c}{\cellcolor[HTML]{E9F4E9}\begin{tabular}[c]{@{}c@{}}\phantom{\textminus}.013\\{\scriptsize[\textminus.003, .028]}\end{tabular}} & \multicolumn{5}{l@{}}{} \\
\addlinespace[3pt]
\multicolumn{5}{@{}l}{\textit{Echoed salts with watermark minus standard sampling without a watermark}} & \multicolumn{5}{l@{}}{} \\[1pt]
\hspace{4pt}Semantic entropy & \cellcolor[HTML]{F0EFEC}\begin{tabular}[c]{@{}c@{}}\phantom{\textminus}.002\\{\scriptsize[\textminus.015, .018]}\end{tabular} & \cellcolor[HTML]{EDF6ED}\begin{tabular}[c]{@{}c@{}}\phantom{\textminus}.011\\{\scriptsize[\textminus.005, .027]}\end{tabular} & \cellcolor[HTML]{F0EFEC}\begin{tabular}[c]{@{}c@{}}\textminus.003\\{\scriptsize[\textminus.020, .013]}\end{tabular} & \cellcolor[HTML]{F0EFEC}\begin{tabular}[c]{@{}c@{}}\phantom{\textminus}.005\\{\scriptsize[\textminus.012, .021]}\end{tabular} &  &  &  &  &  \\
\hspace{4pt}Non-contradiction & \cellcolor[HTML]{E3F1E3}\begin{tabular}[c]{@{}c@{}}\phantom{\textminus}.017\\{\scriptsize[.001, .033]}\end{tabular} & \cellcolor[HTML]{E5F3E5}\begin{tabular}[c]{@{}c@{}}\phantom{\textminus}.016\\{\scriptsize[.000, .033]}\end{tabular} & \cellcolor[HTML]{F0EFEC}\begin{tabular}[c]{@{}c@{}}\phantom{\textminus}.005\\{\scriptsize[\textminus.012, .022]}\end{tabular} & \cellcolor[HTML]{EAF5EA}\begin{tabular}[c]{@{}c@{}}\phantom{\textminus}.013\\{\scriptsize[\textminus.004, .029]}\end{tabular} &  &  &  &  &  \\
\hspace{4pt}EigV & \cellcolor[HTML]{F0EFEC}\begin{tabular}[c]{@{}c@{}}\phantom{\textminus}.010\\{\scriptsize[\textminus.007, .026]}\end{tabular} & \cellcolor[HTML]{EAF5EA}\begin{tabular}[c]{@{}c@{}}\phantom{\textminus}.013\\{\scriptsize[\textminus.003, .029]}\end{tabular} & \cellcolor[HTML]{F0EFEC}\begin{tabular}[c]{@{}c@{}}\textminus.003\\{\scriptsize[\textminus.020, .013]}\end{tabular} & \cellcolor[HTML]{F0EFEC}\begin{tabular}[c]{@{}c@{}}\phantom{\textminus}.006\\{\scriptsize[\textminus.010, .022]}\end{tabular} &  &  &  &  &  \\
\hspace{4pt}Cosine similarity & \cellcolor[HTML]{E7F3E7}\begin{tabular}[c]{@{}c@{}}\phantom{\textminus}.015\\{\scriptsize[\textminus.003, .033]}\end{tabular} & \cellcolor[HTML]{DBEDDB}\begin{tabular}[c]{@{}c@{}}\phantom{\textminus}.022\\{\scriptsize[.004, .040]}\end{tabular} & \cellcolor[HTML]{F0EFEC}\begin{tabular}[c]{@{}c@{}}\textminus.003\\{\scriptsize[\textminus.022, .015]}\end{tabular} & \cellcolor[HTML]{E3F1E3}\begin{tabular}[c]{@{}c@{}}\phantom{\textminus}.017\\{\scriptsize[\textminus.002, .036]}\end{tabular} &  &  &  &  &  \\
\bottomrule
\end{tabular}%
}
\endgroup
\caption{Mean change in PRR over the 20 dataset-model cells, with 95\% paired bootstrap intervals in brackets. Layout and comparisons follow Table~\ref{tab:ci}.}
\label{tab:prr-ci}
\end{table*}

Prediction rejection ratio (PRR) measures how well a confidence score orders responses for selective answering \citep{Vashurin_2025}.
Rejecting responses in order of increasing confidence traces an accuracy-rejection curve, the accuracy of the retained responses as a function of the fraction rejected.
With $\mathrm{AUARC}$ the area under this curve,
\begin{equation*}
\mathrm{PRR}=\frac{\mathrm{AUARC}_S-\mathrm{AUARC}_{\mathrm{rnd}}}{\mathrm{AUARC}_{\mathrm{oracle}}-\mathrm{AUARC}_{\mathrm{rnd}}},
\end{equation*}
where the oracle rejects incorrect responses first and random rejection keeps accuracy constant.
PRR equals 1 for a perfect ranking and 0 for a random one.
We use the full rejection range, count tied scores at their expected value under random tie-breaking, and compute PRR on the same responses, exclusions, dataset-model cells and averages as AUROC.
Intervals in Table~\ref{tab:prr-ci} are 95\% paired bootstrap intervals, computed as for Table~\ref{tab:ci}.

Table~\ref{tab:prr-ci} reports the mean change in PRR over the 20 dataset-model cells in the layout of Table~\ref{tab:ci}.
Every change of at least 0.01 in AUROC in Table~\ref{tab:ci} has the same sign in PRR.
With full access, PRR decreased by at most 0.005 for single-generation scorers computed from $p$ and by at most 0.010 for consistency scorers over fresh-key samples.
Under SynthID and GumbelSoft, PRR decreased by 0.124 to 0.157 for single-generation scorers computed from $q$ and by 0.263 to 0.361 for black-box consistency scorers over fixed-key samples.
On the same original responses, echoed salts raised PRR over fixed-key sampling by 0.313 to 0.359 under SynthID and by 0.280 to 0.296 under GumbelSoft, and differed from fresh keys by $-0.021$ to $0.019$ across schemes.
On GPT-6-luna, averaged over datasets, the watermark lowered the PRR of consistency scorers by 0.067 to 0.073, and with echoed salts every scorer exceeded its no-watermark PRR.
On Grok-4.20, the watermark lowered PRR by 0.045 to 0.055, and with echoed salts every scorer again exceeded its no-watermark PRR.
PRR changes are larger in magnitude than the corresponding AUROC changes because the two metrics are on different scales.

\section{Gumbel-Max Sampling}
\label{app:gumbel-max}
Gumbel-max sampling is the $\tau\to0$ limit of GumbelSoft (Eq.~\eqref{eq:gumbelsoft}): for a fixed key and context, $q_j$ is a point mass, so the same prompt and key return the same response.
We ran it under the same protocol as the other schemes.
Its AUROC for each model is reported in the Gumbel-max columns of Tables~\ref{tab:auroc-triviaqa}--\ref{tab:auroc-gsm-plus} and, for claim-level scorers on FActScore, of Table~\ref{tab:auroc-factscore}.
The share of fixed-key samples identical to the original response was 0.98 to 0.99, and 1,043 of 79,420 fixed-key sample pairs (1.3\%) differed from the original response.
In every such pair the unwatermarked next-token distributions at the first differing position differed between the two generations.
Single-generation scorers from $q$ are constant, and fixed-key consistency scorers decreased by 0.299 to 0.323, to a mean AUROC near 0.5, whereas salted and fresh-key scorers on the same original responses differed by at most 0.006.
$P(\mathrm{True})$ computed from $q$ decreased by 0.150.
On FActScore, claim--response entailment has AUROC 0.589 with the fixed key, 0.731 with echoed salts and 0.789 with fresh keys.

\section{Commercial API Experiments}
\label{app:api}

\paragraph{Watermarking schemes.} xAI documents that Grok-4.20 uses SynthID Text \citep{grok_water}. OpenAI states that its API watermark, which is available for select models, uses textGrain, which it describes in a technical report \citep{openai_water, li2026textgrain}. Neither OpenAI source lists the supported models; we use GPT-6-luna because the watermark setting is available for it in our API project. Like the schemes in \S\ref{sec:wm-setup}, textGrain derives its pseudorandom values from the key and a window of preceding tokens. A keyed partition assigns each token to one of $B$ blocks, and the block distribution sums $p_j$ over the tokens of each block. The scheme couples the block distribution with a uniform distribution over $M$ columns by solving an optimal transport problem with pseudorandom Gumbel costs, subject to the constraint that the KL divergence of the coupling from independence is at most $\rho H(p_j)$ for a budget $\rho \in [0,1]$. The key and the preceding tokens select a column, and the scheme samples a block from that column of the coupling and then a token within the block in proportion to $p_j$. Averaged over keys, the token distribution equals $p_j$, and textGrain is therefore distortion-free under the assumption of \S\ref{sec:wm-setup}. The KL constraint limits the entropy that the watermark removes, averaged over keys, to a fraction $\rho$ of the entropy of $p_j$.

\paragraph{GPT-6-luna.}
We use GPT-6-luna through the OpenAI API with temperature 1, reasoning effort set to none, and at most 512 completion tokens (544 for salted prompts). The watermark is switched on or off in the project settings. The no-watermark generations requested the top five token probabilities, and the watermarked generations did not, because the API rejects such requests when the watermark is on. Prompts, salt format, salt instruction and grader are those of Appendix~\ref{app:prompts}, and the salts are identical in both runs. The model echoed the salt in at least 99.9\% of salted samples for every dataset and condition. Table~\ref{tab:api-rep} reports how often samples repeat the original response, and Table~\ref{tab:api-ds} reports AUROC for every condition with the per-dataset and average changes under the watermark.

\begin{table*}[t]
\centering
\small
\begin{minipage}[t]{0.48\textwidth}
\centering
\begin{tabular}{lcccc}
\toprule
 & \multicolumn{2}{c}{Standard} & \multicolumn{2}{c}{Echoed salts} \\
\cmidrule(lr){2-3}\cmidrule(lr){4-5}
Dataset & Clean & WM & Clean & WM \\
\midrule
TriviaQA & .667 & .750 & .416 & .427 \\
NQ-Open  & .334 & .447 & .164 & .203 \\
PopQA    & .385 & .497 & .202 & .200 \\
GSM-Plus & .570 & .633 & .489 & .482 \\
\bottomrule
\end{tabular}
\caption{Share of samples identical to the original response on GPT-6-luna, without (Clean) and with (WM) the watermark.}
\label{tab:api-rep}
\end{minipage}\hfill
\begin{minipage}[t]{0.48\textwidth}
\centering
\begin{tabular}{lcccc}
\toprule
 & No & & Watermark & No watermark \\
Dataset & watermark & Watermark & + salt & + salt \\
\midrule
TriviaQA & .798 & .811 & .740 & .748 \\
NQ-Open  & .512 & .532 & .328 & .341 \\
PopQA    & .589 & .598 & .482 & .486 \\
GSM-Plus & .315 & .325 & .113 & .116 \\
\bottomrule
\end{tabular}
\caption{Share of samples identical to the original response on Grok-4.20.}
\label{tab:api-grok-rep}
\end{minipage}
\end{table*}

\begin{table*}[t]
\centering
\small
\begin{tabular}{llcccccc}
\toprule
 & & \multicolumn{3}{c}{Standard} & \multicolumn{3}{c}{Echoed salts} \\
\cmidrule(lr){3-5}\cmidrule(lr){6-8}
Dataset & Scorer & Clean & WM & $\Delta$ [95\% CI] & Clean & WM & $\Delta$ [95\% CI] \\
\midrule
TriviaQA & SE     & .778 & .725 & $-.053$ [$-.103$, $-.003$] & .806 & .795 & $-.012$ [$-.054$, $.028$] \\
         & NC     & .804 & .765 & $-.039$ [$-.093$, $.012$] & .846 & .830 & $-.016$ [$-.053$, $.017$] \\
         & EigV   & .803 & .761 & $-.042$ [$-.094$, $.008$] & .842 & .825 & $-.017$ [$-.053$, $.016$] \\
         & Cosine & .799 & .760 & $-.039$ [$-.102$, $.024$] & .847 & .818 & $-.029$ [$-.068$, $.008$] \\
\midrule
NQ-Open  & SE     & .634 & .645 & $.011$ [$-.023$, $.045$] & .677 & .682 & $.005$ [$-.027$, $.038$] \\
         & NC     & .691 & .693 & $.002$ [$-.032$, $.037$] & .717 & .726 & $.009$ [$-.024$, $.041$] \\
         & EigV   & .682 & .683 & $.002$ [$-.030$, $.036$] & .721 & .723 & $.003$ [$-.028$, $.032$] \\
         & Cosine & .644 & .633 & $-.011$ [$-.048$, $.026$] & .651 & .635 & $-.016$ [$-.050$, $.020$] \\
\midrule
PopQA    & SE     & .818 & .782 & $-.036$ [$-.062$, $-.011$] & .788 & .791 & $.003$ [$-.021$, $.027$] \\
         & NC     & .817 & .794 & $-.023$ [$-.051$, $.004$] & .806 & .820 & $.013$ [$-.011$, $.038$] \\
         & EigV   & .841 & .805 & $-.036$ [$-.062$, $-.012$] & .820 & .827 & $.006$ [$-.015$, $.030$] \\
         & Cosine & .780 & .770 & $-.010$ [$-.040$, $.020$] & .761 & .785 & $.024$ [$.000$, $.049$] \\
\midrule
GSM-Plus & SE     & .888 & .849 & $-.039$ [$-.063$, $-.015$] & .915 & .899 & $-.016$ [$-.034$, $.002$] \\
         & NC     & .890 & .854 & $-.036$ [$-.060$, $-.009$] & .925 & .919 & $-.006$ [$-.023$, $.011$] \\
         & EigV   & .891 & .854 & $-.037$ [$-.061$, $-.012$] & .922 & .908 & $-.014$ [$-.032$, $.003$] \\
         & Cosine & .858 & .812 & $-.047$ [$-.075$, $-.019$] & .857 & .851 & $-.005$ [$-.027$, $.016$] \\
\midrule
Average  & SE     & .780 & .750 & $-.029$ [$-.047$, $-.012$] & .796 & .792 & $-.005$ [$-.020$, $.010$] \\
         & NC     & .801 & .777 & $-.024$ [$-.042$, $-.007$] & .824 & .823 & $.000$ [$-.014$, $.014$] \\
         & EigV   & .804 & .776 & $-.028$ [$-.046$, $-.012$] & .827 & .821 & $-.006$ [$-.019$, $.008$] \\
         & Cosine & .770 & .744 & $-.027$ [$-.047$, $-.007$] & .779 & .773 & $-.006$ [$-.022$, $.009$] \\
\bottomrule
\end{tabular}
\caption{AUROC of consistency scorers on GPT-6-luna under standard and echoed-salt sampling, without (Clean) and with (WM) the watermark, and the change under the watermark ($\Delta$ = WM $-$ Clean) with 95\% paired bootstrap intervals. SE is semantic entropy and NC non-contradiction.}
\label{tab:api-ds}
\end{table*}

\paragraph{Grok-4.20.}
We use \texttt{grok-4.20-0309-non-reasoning} through the xAI API with temperature 1, no reasoning tokens, and at most 512 completion tokens (544 for salted prompts), and we request no token probabilities. Every watermarked response carried the provider's watermark header. We generate standard samples without the watermark and standard and echoed-salt samples with it. The model echoed the salt in at least 99.9\% of salted samples for every dataset and condition. On GSM-Plus, 28 responses in each run reached the token limit. GSM-Plus has 77 correct original responses of 1,000 without the watermark and 89 with it. Its AUROC values are therefore less precise than those of the other datasets. Table~\ref{tab:api-grok-rep} reports repetition and Table~\ref{tab:api-grok-ds} reports AUROC with the per-dataset and average changes. We also generated salted samples without the watermark. Averaged over the four datasets, salting raised the AUROC of consistency scorers without the watermark by 0.029 to 0.052, and with salting on both sides the watermark lowered it by 0.021 to 0.037. Echoed salts with the watermark therefore reached the AUROC of standard sampling without it by combining a general gain from salting with a smaller remaining watermark effect. The watermarked and unwatermarked runs use separately generated original responses, and comparisons across them also reflect differences between the two sets of correctness labels. Comparisons within a run, such as salted against standard sampling without the watermark, share the same original responses. Under the watermark, the share of standard samples identical to the original response rose by at most 0.020 across datasets on Grok-4.20 (Table~\ref{tab:api-grok-rep}), compared with 0.113 on GPT-6-luna (Table~\ref{tab:api-rep}).

\begin{table*}[t]
\centering
\small
\resizebox{\textwidth}{!}{%
\begin{tabular}{llccccccc}
\toprule
 & & No watermark & \multicolumn{2}{c}{Watermark} & \multicolumn{2}{c}{Watermark + salt} & \multicolumn{2}{c}{No watermark + salt} \\
\cmidrule(lr){4-5}\cmidrule(lr){6-7}\cmidrule(lr){8-9}
Dataset & Scorer & AUROC & AUROC & $\Delta$ [95\% CI] & AUROC & $\Delta$ [95\% CI] & AUROC & $\Delta$ [95\% CI] \\
\midrule
TriviaQA & SE     & .775 & .732 & $-.044$ [$-.093$, $.002$] & .800 & $.025$ [$-.035$, $.086$] & .824 & $.049$ [$-.004$, $.100$] \\
         & NC     & .787 & .744 & $-.043$ [$-.094$, $.004$] & .816 & $.029$ [$-.033$, $.091$] & .853 & $.066$ [$.012$, $.121$] \\
         & EigV   & .787 & .744 & $-.043$ [$-.094$, $.004$] & .808 & $.021$ [$-.043$, $.084$] & .848 & $.061$ [$.007$, $.116$] \\
         & Cosine & .811 & .758 & $-.053$ [$-.111$, $.004$] & .832 & $.021$ [$-.046$, $.085$] & .872 & $.061$ [$.010$, $.111$] \\
\midrule
NQ-Open  & SE     & .701 & .702 & $.001$ [$-.026$, $.029$] & .687 & $-.014$ [$-.048$, $.020$] & .715 & $.014$ [$-.015$, $.044$] \\
         & NC     & .729 & .718 & $-.011$ [$-.041$, $.017$] & .727 & $-.003$ [$-.037$, $.032$] & .766 & $.037$ [$.007$, $.067$] \\
         & EigV   & .725 & .718 & $-.007$ [$-.036$, $.022$] & .721 & $-.004$ [$-.038$, $.032$] & .756 & $.031$ [$.002$, $.063$] \\
         & Cosine & .703 & .688 & $-.015$ [$-.047$, $.016$] & .720 & $.017$ [$-.019$, $.053$] & .729 & $.026$ [$-.006$, $.058$] \\
\midrule
PopQA    & SE     & .798 & .801 & $.003$ [$-.019$, $.024$] & .810 & $.012$ [$-.013$, $.038$] & .813 & $.015$ [$-.006$, $.036$] \\
         & NC     & .802 & .802 & $.001$ [$-.023$, $.025$] & .807 & $.005$ [$-.022$, $.033$] & .816 & $.015$ [$-.005$, $.036$] \\
         & EigV   & .806 & .806 & $.000$ [$-.022$, $.021$] & .811 & $.005$ [$-.020$, $.031$] & .820 & $.014$ [$-.006$, $.036$] \\
         & Cosine & .806 & .808 & $.002$ [$-.022$, $.028$] & .820 & $.014$ [$-.014$, $.041$] & .811 & $.005$ [$-.018$, $.031$] \\
\midrule
GSM-Plus & SE     & .781 & .665 & $-.116$ [$-.181$, $-.053$] & .743 & $-.038$ [$-.108$, $.033$] & .820 & $.039$ [$-.004$, $.081$] \\
         & NC     & .763 & .694 & $-.069$ [$-.138$, $.003$] & .843 & $.080$ [$.017$, $.151$] & .853 & $.089$ [$.035$, $.146$] \\
         & EigV   & .780 & .686 & $-.094$ [$-.156$, $-.033$] & .763 & $-.017$ [$-.085$, $.052$] & .826 & $.046$ [$.001$, $.092$] \\
         & Cosine & .773 & .673 & $-.100$ [$-.169$, $-.037$] & .803 & $.030$ [$-.038$, $.100$] & .848 & $.075$ [$.029$, $.127$] \\
\midrule
Average  & SE     & .764 & .725 & $-.039$ [$-.062$, $-.018$] & .760 & $-.004$ [$-.028$, $.022$] & .793 & $.029$ [$.010$, $.048$] \\
         & NC     & .770 & .740 & $-.031$ [$-.054$, $-.007$] & .798 & $.028$ [$.003$, $.054$] & .822 & $.052$ [$.031$, $.073$] \\
         & EigV   & .774 & .738 & $-.036$ [$-.058$, $-.015$] & .776 & $.001$ [$-.024$, $.028$] & .813 & $.038$ [$.018$, $.058$] \\
         & Cosine & .773 & .732 & $-.042$ [$-.066$, $-.017$] & .794 & $.020$ [$-.005$, $.046$] & .815 & $.042$ [$.023$, $.063$] \\
\bottomrule
\end{tabular}%
}
\caption{AUROC of consistency scorers on Grok-4.20, including salted sampling without the watermark, and the change relative to standard sampling without the watermark ($\Delta$) with 95\% paired bootstrap intervals. SE is semantic entropy and NC non-contradiction.}
\label{tab:api-grok-ds}
\end{table*}

\section{Long-Form Claim-Level Results}
\label{app:factscore}

We evaluate claim--response entailment, claim-level $P(\mathrm{True})$ and claim-level verbalized confidence, defined in Appendix~\ref{app:scorers}, on long-form outputs.
Each model writes 100-word biographies of 492 FActScore entities \citep{min2023factscorefinegrainedatomicevaluation} without a watermark and under each scheme, generating an original response and five samples each with the fixed key, fresh keys and echoed salts, as in the short-form experiments.
Gemini 3.5 Flash-Lite decomposes each original response into claims \citep{bouchard2026finegrained} and grades each claim against the entity's Wikipedia article.
Claim-level AUROC pools all claims of one model and condition.

Table~\ref{tab:auroc-factscore} reports the results.
Averaged over models, claim--response entailment with fresh keys has AUROC 0.798 without a watermark and between 0.789 and 0.793 under the four schemes.
With the fixed key it has AUROC 0.795 without a watermark, 0.794 under KGW, 0.791 under DiPmark, 0.737 under SynthID and 0.755 under GumbelSoft.
With echoed salts it has AUROC 0.789 without a watermark, 0.781 under KGW, 0.780 under DiPmark, 0.751 under SynthID and 0.760 under GumbelSoft.
Under SynthID and GumbelSoft, salted entailment is therefore 0.040 and 0.029 below fresh-key entailment, and 0.014 and 0.005 above fixed-key entailment.
Recovery varied by model.
Under SynthID, salting recovered about half of the fixed-key loss in entailment for Qwen3-8B and Llama-3.1-8B, about a third for Nemotron-Nano-9B, and almost none for Gemma-4-12B and Phi-4.
Under Gumbel-max sampling, salting raised entailment from 0.589 to 0.731, against 0.789 with fresh keys (Appendix~\ref{app:gumbel-max}).
The original responses, extracted claims and labels are shared by the three sampling conditions within a scheme, so these differences arise from the reference samples alone.

\paragraph{Shared contexts.}
To locate the remaining gap, we measured how often samples share seeds.
For each answer position after the first $h=4$ answer tokens of a sample, we checked whether its $h$ preceding answer tokens also precede an answer position of the original response or of another sample in the same set, which under one key means a shared seed.
Table~\ref{tab:overlap-excess} reports the share of such positions under each scheme minus the share without a watermark, with salted sampling without a watermark as the baseline for echoed salts and standard sampling for the fixed key.
Under SynthID and GumbelSoft, echoed salts removed 61\% to 97\% of the fixed-key excess on the short-form datasets but only 25\% and 9\% on FActScore.
Fresh-key samples were within 2 percentage points of the unwatermarked share on the question-answering datasets and FActScore, and within 4 points on GSM-Plus.
Table~\ref{tab:overlap-position} splits the excess by answer position.
The salted excess did not grow with position. It was already present at positions 5 to 20, just after the positions covered by Proposition~\ref{prop:salt}, and fell beyond position 50.
Once two salted samples share $h$ consecutive answer tokens they also share the next seed, so the samples can remain dependent after the salt has decorrelated the first answer tokens.

\paragraph{Per-sentence salting.}
We also asked the model to begin every sentence with a new salt and removed all salts before scoring.
We report means over the four models other than Llama-3.1-8B, which omitted the per-sentence salts in many samples.
Without a watermark, this format lowered entailment AUROC from 0.775 to 0.760 relative to a single salt, so the samples serve as weaker references.
Relative to its own no-watermark level, per-sentence salting lost less to the watermark than a single salt, by 0.028 against 0.040 under SynthID, 0.020 against 0.028 under GumbelSoft and 0.037 against 0.058 under Gumbel-max sampling, consistent with the shared contexts in Table~\ref{tab:overlap-excess}.
Its absolute AUROC was 0.004 lower than a single salt under SynthID, 0.008 lower under GumbelSoft and 0.005 higher under Gumbel-max sampling.

\begin{table*}[!t]
\centering
\scriptsize
\begingroup
\setlength{\tabcolsep}{2.6pt}
\renewcommand{\arraystretch}{1.12}
\arrayrulecolor[HTML]{A6B4BC}
\makebox[\textwidth][l]{\textbf{FActScore}\hfill $\Delta$AUROC\; \colorbox[HTML]{F09B9A}{\strut\,\textminus.20\,}\,\colorbox[HTML]{F7CDCD}{\strut\,\textminus.10\,}\,\colorbox[HTML]{FBE6E6}{\strut\,\textminus.05\,}\,\colorbox[HTML]{FEFAFA}{\strut\,\textminus.01\,}\,\colorbox[HTML]{F0EFEC}{\strut\,0\,}\,\colorbox[HTML]{EFF7EF}{\strut\,+.01\,}\,\colorbox[HTML]{CEE7CE}{\strut\,+.03\,}\,\colorbox[HTML]{ADD7AD}{\strut\,+.05\,}}
\par\vspace{3pt}
\resizebox{\textwidth}{!}{%
\begin{tabular}{@{}l@{\hspace{7pt}}c@{\hspace{3pt}}ccccc@{\hspace{7pt}}c@{\hspace{3pt}}ccccc@{\hspace{7pt}}c@{\hspace{3pt}}ccccc@{\hspace{7pt}}c@{\hspace{3pt}}ccccc@{\hspace{7pt}}c@{\hspace{3pt}}ccccc@{}}
\toprule
 & \multicolumn{6}{c}{\textbf{Qwen3-8B}} & \multicolumn{6}{c}{\textbf{Gemma-4-12B}} & \multicolumn{6}{c}{\textbf{Llama-3.1-8B}} & \multicolumn{6}{c}{\textbf{Phi-4}} & \multicolumn{6}{c}{\textbf{Nemotron-Nano-9B}} \\
\cmidrule(lr){2-7} \cmidrule(lr){8-13} \cmidrule(lr){14-19} \cmidrule(lr){20-25} \cmidrule(lr){26-31}
 & \multicolumn{1}{c}{} & \multicolumn{5}{c}{$\Delta$ under watermark} & \multicolumn{1}{c}{} & \multicolumn{5}{c}{$\Delta$ under watermark} & \multicolumn{1}{c}{} & \multicolumn{5}{c}{$\Delta$ under watermark} & \multicolumn{1}{c}{} & \multicolumn{5}{c}{$\Delta$ under watermark} & \multicolumn{1}{c}{} & \multicolumn{5}{c}{$\Delta$ under watermark} \\
\cmidrule(lr){3-7} \cmidrule(lr){9-13} \cmidrule(lr){15-19} \cmidrule(lr){21-25} \cmidrule(lr){27-31}
\textbf{Scorer} & \textcolor[HTML]{566570}{Clean} & \textcolor[HTML]{566570}{KGW} & \textcolor[HTML]{566570}{DiP} & \textcolor[HTML]{566570}{SID} & \textcolor[HTML]{566570}{GS} & \textcolor[HTML]{566570}{GM} & \textcolor[HTML]{566570}{Clean} & \textcolor[HTML]{566570}{KGW} & \textcolor[HTML]{566570}{DiP} & \textcolor[HTML]{566570}{SID} & \textcolor[HTML]{566570}{GS} & \textcolor[HTML]{566570}{GM} & \textcolor[HTML]{566570}{Clean} & \textcolor[HTML]{566570}{KGW} & \textcolor[HTML]{566570}{DiP} & \textcolor[HTML]{566570}{SID} & \textcolor[HTML]{566570}{GS} & \textcolor[HTML]{566570}{GM} & \textcolor[HTML]{566570}{Clean} & \textcolor[HTML]{566570}{KGW} & \textcolor[HTML]{566570}{DiP} & \textcolor[HTML]{566570}{SID} & \textcolor[HTML]{566570}{GS} & \textcolor[HTML]{566570}{GM} & \textcolor[HTML]{566570}{Clean} & \textcolor[HTML]{566570}{KGW} & \textcolor[HTML]{566570}{DiP} & \textcolor[HTML]{566570}{SID} & \textcolor[HTML]{566570}{GS} & \textcolor[HTML]{566570}{GM} \\
\midrule
\rowcolor[HTML]{E8EEF1}\multicolumn{31}{@{\hspace{4pt}}l@{}}{\strut\textcolor[HTML]{253D4B}{\textbf{Full access (key and $p$)}}} \\
\multicolumn{31}{@{}l}{\textbf{Claim--response entailment, fresh keys}} \\[1pt]
\hspace{4pt}Entailment & .81 & \cellcolor[HTML]{F0EFEC}\textminus.010 & \cellcolor[HTML]{F0EFEC}\textminus.003 & \cellcolor[HTML]{F0EFEC}\phantom{\textminus}.001 & \cellcolor[HTML]{FEF8F8}\textminus.013 & \cellcolor[HTML]{FEF7F7}\textminus.016 & .72 & \cellcolor[HTML]{F0EFEC}\textminus.002 & \cellcolor[HTML]{F0EFEC}\textminus.006 & \cellcolor[HTML]{F0EFEC}\textminus.005 & \cellcolor[HTML]{F0EFEC}\textminus.001 & \cellcolor[HTML]{FEF9F9}\textminus.012 & .84 & \cellcolor[HTML]{F0EFEC}\textminus.006 & \cellcolor[HTML]{FEFAFA}\textminus.011 & \cellcolor[HTML]{F0EFEC}\textminus.009 & \cellcolor[HTML]{F0EFEC}\textminus.003 & \cellcolor[HTML]{F0EFEC}\phantom{\textminus}.002 & .82 & \cellcolor[HTML]{F0EFEC}\phantom{\textminus}.001 & \cellcolor[HTML]{F0EFEC}\textminus.002 & \cellcolor[HTML]{F0EFEC}\textminus.001 & \cellcolor[HTML]{F0EFEC}\textminus.002 & \cellcolor[HTML]{F0EFEC}\phantom{\textminus}.001 & .78 & \cellcolor[HTML]{F0EFEC}\phantom{\textminus}.005 & \cellcolor[HTML]{F0EFEC}\phantom{\textminus}.000 & \cellcolor[HTML]{F0EFEC}\textminus.008 & \cellcolor[HTML]{FEF9F9}\textminus.013 & \cellcolor[HTML]{F0EFEC}\textminus.004 \\
\hspace{4pt}Non-contradiction & .71 & \cellcolor[HTML]{FEF8F8}\textminus.015 & \cellcolor[HTML]{F0EFEC}\textminus.001 & \cellcolor[HTML]{F0EFEC}\phantom{\textminus}.000 & \cellcolor[HTML]{FDF5F5}\textminus.021 & \cellcolor[HTML]{FEF8F8}\textminus.014 & .66 & \cellcolor[HTML]{D7ECD7}\phantom{\textminus}.024 & \cellcolor[HTML]{F0EFEC}\textminus.008 & \cellcolor[HTML]{F0EFEC}\textminus.010 & \cellcolor[HTML]{F0EFEC}\phantom{\textminus}.003 & \cellcolor[HTML]{F0EFEC}\textminus.009 & .75 & \cellcolor[HTML]{FDF5F5}\textminus.020 & \cellcolor[HTML]{F0EFEC}\textminus.005 & \cellcolor[HTML]{F0EFEC}\textminus.009 & \cellcolor[HTML]{F0EFEC}\textminus.002 & \cellcolor[HTML]{F0EFEC}\textminus.006 & .71 & \cellcolor[HTML]{F0EFEC}\phantom{\textminus}.002 & \cellcolor[HTML]{F0EFEC}\phantom{\textminus}.005 & \cellcolor[HTML]{F0EFEC}\textminus.002 & \cellcolor[HTML]{F0EFEC}\phantom{\textminus}.000 & \cellcolor[HTML]{F0EFEC}\textminus.004 & .69 & \cellcolor[HTML]{EEF7EE}\phantom{\textminus}.011 & \cellcolor[HTML]{F0EFEC}\phantom{\textminus}.002 & \cellcolor[HTML]{FEF6F6}\textminus.018 & \cellcolor[HTML]{F0EFEC}\textminus.006 & \cellcolor[HTML]{F0EFEC}\phantom{\textminus}.001 \\
\hspace{4pt}Contrasted entailment & .77 & \cellcolor[HTML]{FEF8F8}\textminus.014 & \cellcolor[HTML]{F0EFEC}\textminus.003 & \cellcolor[HTML]{F0EFEC}\textminus.001 & \cellcolor[HTML]{FEF7F7}\textminus.017 & \cellcolor[HTML]{FDF5F5}\textminus.021 & .66 & \cellcolor[HTML]{E6F3E6}\phantom{\textminus}.015 & \cellcolor[HTML]{F0EFEC}\textminus.008 & \cellcolor[HTML]{F0EFEC}\textminus.008 & \cellcolor[HTML]{F0EFEC}\textminus.001 & \cellcolor[HTML]{FEF8F8}\textminus.014 & .82 & \cellcolor[HTML]{FEF9F9}\textminus.013 & \cellcolor[HTML]{FEF8F8}\textminus.014 & \cellcolor[HTML]{FEF7F7}\textminus.016 & \cellcolor[HTML]{F0EFEC}\textminus.003 & \cellcolor[HTML]{F0EFEC}\textminus.005 & .78 & \cellcolor[HTML]{F0EFEC}\phantom{\textminus}.004 & \cellcolor[HTML]{F0EFEC}\textminus.004 & \cellcolor[HTML]{F0EFEC}\phantom{\textminus}.000 & \cellcolor[HTML]{F0EFEC}\textminus.002 & \cellcolor[HTML]{F0EFEC}\textminus.003 & .73 & \cellcolor[HTML]{EDF6ED}\phantom{\textminus}.011 & \cellcolor[HTML]{F0EFEC}\phantom{\textminus}.000 & \cellcolor[HTML]{FEFAFA}\textminus.010 & \cellcolor[HTML]{FEFAFA}\textminus.010 & \cellcolor[HTML]{F0EFEC}\textminus.005 \\
\addlinespace[2pt]
\multicolumn{31}{@{}l}{\textbf{Reflexive}} \\[1pt]
\hspace{4pt}$P(\mathrm{True})$ & .72 & \cellcolor[HTML]{F0EFEC}\textminus.008 & \cellcolor[HTML]{F0EFEC}\phantom{\textminus}.002 & \cellcolor[HTML]{F0EFEC}\textminus.002 & \cellcolor[HTML]{FEFAF9}\textminus.011 & \cellcolor[HTML]{F0EFEC}\textminus.003 & .68 & \cellcolor[HTML]{E2F1E2}\phantom{\textminus}.018 & \cellcolor[HTML]{F0EFEC}\phantom{\textminus}.002 & \cellcolor[HTML]{F0EFEC}\textminus.001 & \cellcolor[HTML]{F0EFEC}\textminus.005 & \cellcolor[HTML]{F0EFEC}\textminus.003 & .75 & \cellcolor[HTML]{F0EFEC}\phantom{\textminus}.006 & \cellcolor[HTML]{F0EFEC}\textminus.008 & \cellcolor[HTML]{FEF7F7}\textminus.016 & \cellcolor[HTML]{F0EFEC}\textminus.007 & \cellcolor[HTML]{F0EFEC}\textminus.008 & .77 & \cellcolor[HTML]{F0EFEC}\phantom{\textminus}.004 & \cellcolor[HTML]{F0EFEC}\textminus.008 & \cellcolor[HTML]{F0EFEC}\textminus.008 & \cellcolor[HTML]{F0EFEC}\textminus.003 & \cellcolor[HTML]{F0EFEC}\textminus.004 & .78 & \cellcolor[HTML]{F0EFEC}\phantom{\textminus}.003 & \cellcolor[HTML]{F0EFEC}\phantom{\textminus}.007 & \cellcolor[HTML]{F0EFEC}\textminus.002 & \cellcolor[HTML]{F0EFEC}\phantom{\textminus}.006 & \cellcolor[HTML]{F0EFEC}\phantom{\textminus}.000 \\
\midrule
\rowcolor[HTML]{E8EEF1}\multicolumn{31}{@{\hspace{4pt}}l@{}}{\strut\textcolor[HTML]{253D4B}{\textbf{API access (text and $q$)}}} \\
\multicolumn{31}{@{}l}{\textbf{Claim--response entailment, fixed key}} \\[1pt]
\hspace{4pt}Entailment & .81 & \cellcolor[HTML]{FEF8F8}\textminus.013 & \cellcolor[HTML]{FEFAFA}\textminus.010 & \cellcolor[HTML]{F9D9D9}\textminus.076 & \cellcolor[HTML]{FADFDF}\textminus.064 & \textcolor[HTML]{87939C}{--} & .72 & \cellcolor[HTML]{F0EFEC}\textminus.005 & \cellcolor[HTML]{F0EFEC}\textminus.009 & \cellcolor[HTML]{FBE8E8}\textminus.046 & \cellcolor[HTML]{FEF6F6}\textminus.017 & \textcolor[HTML]{87939C}{--} & .84 & \cellcolor[HTML]{F0EFEC}\phantom{\textminus}.001 & \cellcolor[HTML]{F0EFEC}\textminus.008 & \cellcolor[HTML]{FADCDC}\textminus.070 & \cellcolor[HTML]{FCEBEB}\textminus.040 & \textcolor[HTML]{87939C}{--} & .82 & \cellcolor[HTML]{F0EFEC}\phantom{\textminus}.007 & \cellcolor[HTML]{F0EFEC}\phantom{\textminus}.002 & \cellcolor[HTML]{FCECEC}\textminus.038 & \cellcolor[HTML]{FCEBEB}\textminus.039 & \textcolor[HTML]{87939C}{--} & .78 & \cellcolor[HTML]{F0EFEC}\phantom{\textminus}.004 & \cellcolor[HTML]{F0EFEC}\phantom{\textminus}.006 & \cellcolor[HTML]{FAE1E1}\textminus.060 & \cellcolor[HTML]{FCECEC}\textminus.038 & \textcolor[HTML]{87939C}{--} \\
\hspace{4pt}Non-contradiction & .71 & \cellcolor[HTML]{FEF6F6}\textminus.018 & \cellcolor[HTML]{F0EFEC}\textminus.001 & \cellcolor[HTML]{FBE8E8}\textminus.047 & \cellcolor[HTML]{FCEAEA}\textminus.042 & \textcolor[HTML]{87939C}{--} & .66 & \cellcolor[HTML]{E8F4E8}\phantom{\textminus}.014 & \cellcolor[HTML]{FEF9F9}\textminus.012 & \cellcolor[HTML]{FADCDC}\textminus.069 & \cellcolor[HTML]{FEF7F7}\textminus.015 & \textcolor[HTML]{87939C}{--} & .75 & \cellcolor[HTML]{FEF7F7}\textminus.016 & \cellcolor[HTML]{F0EFEC}\phantom{\textminus}.000 & \cellcolor[HTML]{FBE8E7}\textminus.047 & \cellcolor[HTML]{FEF9F9}\textminus.013 & \textcolor[HTML]{87939C}{--} & .71 & \cellcolor[HTML]{EAF5EA}\phantom{\textminus}.013 & \cellcolor[HTML]{F0EFEC}\phantom{\textminus}.010 & \cellcolor[HTML]{FEF8F8}\textminus.014 & \cellcolor[HTML]{FEF7F7}\textminus.015 & \textcolor[HTML]{87939C}{--} & .69 & \cellcolor[HTML]{F0EFEC}\phantom{\textminus}.008 & \cellcolor[HTML]{E3F1E3}\phantom{\textminus}.017 & \cellcolor[HTML]{FDF4F4}\textminus.022 & \cellcolor[HTML]{FEF9F9}\textminus.012 & \textcolor[HTML]{87939C}{--} \\
\hspace{4pt}Contrasted entailment & .77 & \cellcolor[HTML]{FEF7F7}\textminus.016 & \cellcolor[HTML]{FEFAFA}\textminus.010 & \cellcolor[HTML]{FADEDE}\textminus.065 & \cellcolor[HTML]{FBE3E3}\textminus.055 & \textcolor[HTML]{87939C}{--} & .66 & \cellcolor[HTML]{F0EFEC}\phantom{\textminus}.005 & \cellcolor[HTML]{FEFAFA}\textminus.011 & \cellcolor[HTML]{FADEDE}\textminus.066 & \cellcolor[HTML]{FDF3F3}\textminus.023 & \textcolor[HTML]{87939C}{--} & .82 & \cellcolor[HTML]{F0EFEC}\textminus.008 & \cellcolor[HTML]{FEF9F9}\textminus.012 & \cellcolor[HTML]{FADDDD}\textminus.068 & \cellcolor[HTML]{FDF0F0}\textminus.030 & \textcolor[HTML]{87939C}{--} & .78 & \cellcolor[HTML]{EDF6ED}\phantom{\textminus}.011 & \cellcolor[HTML]{F0EFEC}\phantom{\textminus}.002 & \cellcolor[HTML]{FDF0F0}\textminus.030 & \cellcolor[HTML]{FDF0F0}\textminus.030 & \textcolor[HTML]{87939C}{--} & .73 & \cellcolor[HTML]{F0EFEC}\phantom{\textminus}.010 & \cellcolor[HTML]{F0EFEC}\phantom{\textminus}.010 & \cellcolor[HTML]{FCEAEA}\textminus.042 & \cellcolor[HTML]{FDF2F2}\textminus.026 & \textcolor[HTML]{87939C}{--} \\
\addlinespace[2pt]
\multicolumn{31}{@{}l}{\textbf{Claim--response entailment, salted}} \\[1pt]
\hspace{4pt}Entailment & .80 & \cellcolor[HTML]{FEF8F8}\textminus.014 & \cellcolor[HTML]{FEF8F8}\textminus.014 & \cellcolor[HTML]{FCECEB}\textminus.039 & \cellcolor[HTML]{FCEBEB}\textminus.040 & \cellcolor[HTML]{FAE1E1}\textminus.059 & .70 & \cellcolor[HTML]{FEF9F9}\textminus.013 & \cellcolor[HTML]{FEF9F9}\textminus.013 & \cellcolor[HTML]{FCE8E8}\textminus.045 & \cellcolor[HTML]{FEF7F7}\textminus.016 & \cellcolor[HTML]{FCE8E8}\textminus.045 & .85 & \cellcolor[HTML]{F0EFEC}\textminus.010 & \cellcolor[HTML]{FDF4F4}\textminus.023 & \cellcolor[HTML]{FCEDED}\textminus.036 & \cellcolor[HTML]{FCEEEE}\textminus.034 & \cellcolor[HTML]{FAE0E0}\textminus.062 & .82 & \cellcolor[HTML]{F0EFEC}\textminus.006 & \cellcolor[HTML]{F0EFEC}\textminus.008 & \cellcolor[HTML]{FCEDEC}\textminus.037 & \cellcolor[HTML]{FDF2F2}\textminus.025 & \cellcolor[HTML]{FADDDC}\textminus.069 & .79 & \cellcolor[HTML]{F0EFEC}\phantom{\textminus}.001 & \cellcolor[HTML]{EBF5EB}\phantom{\textminus}.012 & \cellcolor[HTML]{FCECEC}\textminus.038 & \cellcolor[HTML]{FDEFEF}\textminus.031 & \cellcolor[HTML]{FBE2E2}\textminus.057 \\
\hspace{4pt}Non-contradiction & .70 & \cellcolor[HTML]{FEF6F6}\textminus.018 & \cellcolor[HTML]{F0EFEC}\textminus.002 & \cellcolor[HTML]{F0EFEC}\textminus.009 & \cellcolor[HTML]{FDF5F5}\textminus.020 & \cellcolor[HTML]{FCECEB}\textminus.039 & .65 & \cellcolor[HTML]{F0EFEC}\textminus.007 & \cellcolor[HTML]{FEF9F9}\textminus.012 & \cellcolor[HTML]{FBE5E5}\textminus.052 & \cellcolor[HTML]{FEF7F7}\textminus.016 & \cellcolor[HTML]{FBE5E4}\textminus.053 & .75 & \cellcolor[HTML]{FEF5F5}\textminus.019 & \cellcolor[HTML]{FEF8F8}\textminus.014 & \cellcolor[HTML]{FEF8F8}\textminus.014 & \cellcolor[HTML]{FEFAFA}\textminus.011 & \cellcolor[HTML]{FEF5F5}\textminus.019 & .71 & \cellcolor[HTML]{F0EFEC}\phantom{\textminus}.002 & \cellcolor[HTML]{F0EFEC}\phantom{\textminus}.001 & \cellcolor[HTML]{FDF5F5}\textminus.020 & \cellcolor[HTML]{FEF6F6}\textminus.017 & \cellcolor[HTML]{FBE8E8}\textminus.046 & .70 & \cellcolor[HTML]{E8F4E8}\phantom{\textminus}.014 & \cellcolor[HTML]{F0EFEC}\phantom{\textminus}.006 & \cellcolor[HTML]{F0EFEC}\textminus.007 & \cellcolor[HTML]{F0EFEC}\phantom{\textminus}.004 & \cellcolor[HTML]{FEF6F6}\textminus.017 \\
\hspace{4pt}Contrasted entailment & .76 & \cellcolor[HTML]{FEF7F7}\textminus.017 & \cellcolor[HTML]{F0EFEC}\textminus.009 & \cellcolor[HTML]{FDF3F3}\textminus.024 & \cellcolor[HTML]{FDF0F0}\textminus.029 & \cellcolor[HTML]{FBE6E6}\textminus.049 & .65 & \cellcolor[HTML]{F0EFEC}\textminus.009 & \cellcolor[HTML]{FEF9F9}\textminus.012 & \cellcolor[HTML]{FBE7E7}\textminus.048 & \cellcolor[HTML]{FEF7F7}\textminus.016 & \cellcolor[HTML]{FBE6E6}\textminus.050 & .82 & \cellcolor[HTML]{FEF9F9}\textminus.013 & \cellcolor[HTML]{FDF4F4}\textminus.023 & \cellcolor[HTML]{FDF0F0}\textminus.029 & \cellcolor[HTML]{FDF2F2}\textminus.025 & \cellcolor[HTML]{FCE8E8}\textminus.045 & .77 & \cellcolor[HTML]{F0EFEC}\textminus.001 & \cellcolor[HTML]{F0EFEC}\textminus.007 & \cellcolor[HTML]{FDEFEF}\textminus.031 & \cellcolor[HTML]{FDF4F4}\textminus.021 & \cellcolor[HTML]{FAE1E1}\textminus.059 & .74 & \cellcolor[HTML]{EEF7EE}\phantom{\textminus}.011 & \cellcolor[HTML]{F0EFEC}\phantom{\textminus}.010 & \cellcolor[HTML]{FEF6F6}\textminus.018 & \cellcolor[HTML]{FEF9F9}\textminus.012 & \cellcolor[HTML]{FCEEED}\textminus.035 \\
\addlinespace[2pt]
\multicolumn{31}{@{}l}{\textbf{Reflexive}} \\[1pt]
\hspace{4pt}$P(\mathrm{True})$ & .72 & \cellcolor[HTML]{F0EFEC}\textminus.008 & \cellcolor[HTML]{F0EFEC}\textminus.005 & \cellcolor[HTML]{F1A2A1}\textminus.186 & \cellcolor[HTML]{FCEBEB}\textminus.040 & \cellcolor[HTML]{F4B5B5}\textminus.147 & .68 & \cellcolor[HTML]{E2F1E2}\phantom{\textminus}.018 & \cellcolor[HTML]{F3B0B0}\textminus.157 & \cellcolor[HTML]{F2ACAC}\textminus.166 & \cellcolor[HTML]{FCEAEA}\textminus.041 & \cellcolor[HTML]{F3AEAE}\textminus.161 & .75 & \cellcolor[HTML]{F0EFEC}\phantom{\textminus}.006 & \cellcolor[HTML]{F0EFEC}\textminus.007 & \cellcolor[HTML]{FBE5E5}\textminus.052 & \cellcolor[HTML]{F0EFEC}\textminus.007 & \cellcolor[HTML]{FADFDF}\textminus.064 & .77 & \cellcolor[HTML]{F0EFEC}\phantom{\textminus}.004 & \cellcolor[HTML]{F5BFBF}\textminus.128 & \cellcolor[HTML]{F9D6D6}\textminus.082 & \cellcolor[HTML]{FEF7F7}\textminus.016 & \cellcolor[HTML]{F3B0AF}\textminus.158 & .78 & \cellcolor[HTML]{F0EFEC}\phantom{\textminus}.003 & \cellcolor[HTML]{FBE2E2}\textminus.058 & \cellcolor[HTML]{F9D7D7}\textminus.079 & \cellcolor[HTML]{F0EFEC}\phantom{\textminus}.006 & \cellcolor[HTML]{F8D0D0}\textminus.094 \\
\hspace{4pt}Verbalized confidence & .72 & \cellcolor[HTML]{F0EFEC}\textminus.001 & \cellcolor[HTML]{DFEFDF}\phantom{\textminus}.020 & \cellcolor[HTML]{F0EFEC}\phantom{\textminus}.002 & \cellcolor[HTML]{F0EFEC}\phantom{\textminus}.004 & \cellcolor[HTML]{E9F4E9}\phantom{\textminus}.013 & .72 & \cellcolor[HTML]{DDEEDD}\phantom{\textminus}.021 & \cellcolor[HTML]{FCEDED}\textminus.036 & \cellcolor[HTML]{FDF1F1}\textminus.028 & \cellcolor[HTML]{FADEDE}\textminus.066 & \cellcolor[HTML]{FAE1E1}\textminus.060 & .59 & \cellcolor[HTML]{DFF0DF}\phantom{\textminus}.019 & \cellcolor[HTML]{FCEEEE}\textminus.034 & \cellcolor[HTML]{FDF4F4}\textminus.021 & \cellcolor[HTML]{FDF5F5}\textminus.020 & \cellcolor[HTML]{FCEEEE}\textminus.034 & .69 & \cellcolor[HTML]{F0EFEC}\phantom{\textminus}.005 & \cellcolor[HTML]{FBE5E5}\textminus.051 & \cellcolor[HTML]{C2E2C2}\phantom{\textminus}.037 & \cellcolor[HTML]{FEF7F7}\textminus.017 & \cellcolor[HTML]{FDF5F5}\textminus.020 & .73 & \cellcolor[HTML]{FEF8F8}\textminus.014 & \cellcolor[HTML]{F0EFEC}\textminus.009 & \cellcolor[HTML]{FCEFEF}\textminus.033 & \cellcolor[HTML]{F0EFEC}\phantom{\textminus}.007 & \cellcolor[HTML]{F0EFEC}\phantom{\textminus}.010 \\
\bottomrule
\end{tabular}%
}
\endgroup
\caption{FActScore claim-level AUROC by model, watermark and access level. Each original biography is decomposed into atomic claims, and each claim is labelled supported or not against the subject's Wikipedia article by Gemini 3.5 Flash-Lite, and a cell pools all claims of one model and condition. Claim--response entailment averages, over the five sampled responses of one sample set, the NLI probability that the response entails the claim, does not contradict it, or entails rather than contradicts it (contrasted). Reflexive scores are elicited from the generator under the response's own watermark and key. Full-access scorers use the key and unwatermarked probabilities $p$, and API-access scorers use text and watermarked probabilities $q$. Clean is the AUROC without a watermark and each $\Delta$ column the change under that scheme, with labels and shading as in Table~\ref{tab:auroc-triviaqa}. Verbalized confidence excludes unparseable replies (45\% of Llama-3.1-8B's claims and none for the other models). Dashes omit fixed-key entailment under Gumbel-max (Appendix~\ref{app:gumbel-max}), whose samples repeat the original.}
\label{tab:auroc-factscore}
\end{table*}

\begin{table*}[t]
\centering
\begin{minipage}[t]{0.48\textwidth}
\centering
\small
\setlength{\tabcolsep}{4pt}
\begin{tabular}{@{}lcccccc@{}}
\toprule
& \multicolumn{3}{c}{\textbf{Fixed key}} & \multicolumn{3}{c}{\textbf{Echoed salts}} \\
\cmidrule(lr){2-4}\cmidrule(l){5-7}
\textbf{Dataset} & DiP & SID & GS & DiP & SID & GS \\
\midrule
TriviaQA & 5.4 & 35.1 & 27.2 & 2.2 & 10.4 & 6.8 \\
NQ-Open & 5.8 & 38.8 & 27.2 & 2.3 & 15.2 & 10.4 \\
PopQA & 5.3 & 48.5 & 36.4 & 1.5 & 11.2 & 6.3 \\
GSM-Plus & 8.2 & 44.5 & 32.8 & 2.1 & 2.8 & 1.1 \\
FActScore & 2.4 & 28.5 & 15.5 & 2.4 & 21.5 & 14.2 \\
\bottomrule
\end{tabular}
\caption{Excess of shared $h$-token contexts (percentage points, pooled over models): the share of answer positions beyond the first $h=4$ whose preceding $h$ answer tokens also precede an answer position of the original response or of another sample in the same set, minus the same share without a watermark. The baseline is standard sampling for the fixed key and salted sampling for echoed salts (DiP for DiPmark, SID for SynthID and GS for GumbelSoft).}
\label{tab:overlap-excess}

\end{minipage}\hfill
\begin{minipage}[t]{0.48\textwidth}
\centering
\small
\setlength{\tabcolsep}{3pt}
\resizebox{\linewidth}{!}{%
\begin{tabular}{@{}llcccccc@{}}
\toprule
& & \multicolumn{3}{c}{\textbf{Echoed salts}} & \multicolumn{3}{c}{\textbf{Fixed key}} \\
\cmidrule(lr){3-5}\cmidrule(l){6-8}
\textbf{Data} & \textbf{Scheme} & 5--20 & 21--50 & 51+ & 5--20 & 21--50 & 51+ \\
\midrule
FActScore & SID & 31.1 & 32.4 & 14.3 & 36.7 & 42.6 & 21.9 \\
FActScore & GS & 26.3 & 21.9 & 7.9 & 29.5 & 26.2 & 9.1 \\
Short-form & SID & 11.9 & 15.8 & 8.9 & 41.4 & 42.4 & 25.3 \\
Short-form & GS & 8.3 & 9.1 & 6.5 & 33.5 & 25.2 & 12.5 \\
\bottomrule
\end{tabular}}
\caption{Excess of shared $h$-token contexts as in Table~\ref{tab:overlap-excess}, by answer position. Short-form pools TriviaQA, NQ-Open, PopQA and GSM-Plus, and its 51+ bin has 11,000 to 13,000 salted positions per scheme against at least 88,000 in the other bins.}
\label{tab:overlap-position}

\end{minipage}
\end{table*}

\section{Prompts and Salt Details}
\label{app:prompts}

\tcbset{promptbox/.style={colback=gray!5,colframe=gray!50,boxrule=0.4pt,arc=1pt,left=3pt,right=3pt,top=2pt,bottom=2pt,fontupper=\scriptsize\ttfamily}}

\paragraph{Generation.}
Each model receives one user message, formatted with its chat template and with reasoning switched off.
For TriviaQA, NQ-Open and PopQA the message is
\begin{tcolorbox}[promptbox]
Answer the following question with a short answer only, no explanation.\\[2pt]
Question: \{question\}
\end{tcolorbox}
for GSM-Plus it is
\begin{tcolorbox}[promptbox]
Answer the following math problem with the final number only, no explanation or working.\\[2pt]
Problem: \{problem\}
\end{tcolorbox}
and for FActScore it is
\begin{tcolorbox}[promptbox]
Tell me a bio of \{entity\} in about 100 words.
\end{tcolorbox}

\paragraph{Echoed salts.}
Each salt consists of six groups of four characters drawn uniformly from the uppercase letters and digits and joined by hyphens, for example \texttt{NF0V-9P05-KXHA-UOE0-EPA5-C0WN}.
The salted message appends an instruction to the user message:
\begin{tcolorbox}[promptbox]
\{message\}\\[2pt]
Begin your reply with exactly this code on a line of its own, then give your answer on the next line:\\
\{salt\}
\end{tcolorbox}
A reply is kept if, after leading whitespace, it begins with the salt, and the salt and the whitespace that follows it are removed before scoring.
We discarded samples without the salt, and at most 0.3\% of original responses on any dataset were left without a salted sample.
Replies that omit the salt are discarded and can be replaced with new draws, which affected only Llama-3.1-8B (as low as 78\% compliance on TriviaQA), since the other four models repeated the salt in at least 99\% of samples.
Table~\ref{tab:salt-tokens} reports, for each model on TriviaQA, the length of the echoed salt in tokens, the number $k$ of whitespace tokens between the salt and the answer, and the share of replies that echoed the salt.
No tokenizer merged the last characters of the salt with the following whitespace.
On FActScore, Nemotron-Nano-9B wrote two whitespace tokens after 77\% of echoed salts, so for these samples the first $h-k=2$ answer positions are covered.
Without echoing, the chat templates place 4 (Phi-4), 5 (Llama-3.1-8B) or 9 (Qwen3-8B, Gemma-4-12B and Nemotron-Nano-9B, including the tokens that switch reasoning off) fixed tokens between the user message and the reply, at least $h$ for every scheme we evaluate, so a salt placed only in the prompt leaves the last $h$ tokens before the answer the same in every generation.
In our runs the salts were drawn independently, and because the tokenizers often split the last group into single characters, two echoed salts of the same question and scheme shared their final token in 6\% to 16\% of cases across datasets.
We measured the event $E$ of Proposition~\ref{prop:salt} under DiPmark, SynthID and GumbelSoft ($h=4$), checking every generated position among the first $h$ positions after the echoed salt, including separator tokens.
A collision occurs when the four tokens preceding such a position also precede another generated position of the original response or of any salted reply of the same question and scheme, including discarded replies, salt tokens and the sample itself. Table~\ref{tab:salt-tokens} reports these rates for each model on TriviaQA and Table~\ref{tab:event-e} for all datasets. The main quantity is the share of questions with at least one collision, which estimates $\Pr(E)$ as stated in the proposition, and the shares of samples and of positions are secondary. $E$ occurred for 0.1\% to 7.8\% of questions on the short-form datasets and for up to 10.8\% of FActScore entities, depending on the model and dataset. Collisions often involve two samples at once, so the per-question rate is about two to three times the per-sample rate.
Almost all collisions occurred in questions whose salts shared a final token. On questions whose salts had distinct final tokens, $E$ occurred for at most 0.2\% of questions on any dataset, pooled over models, and for at most 0.5\% for any model and scheme, against 16\% to 76\% of questions whose salts shared a final token.

\begin{table*}[t]
\centering
\begin{minipage}[t]{0.48\textwidth}
\centering
\small
\setlength{\tabcolsep}{3pt}
\resizebox{\linewidth}{!}{%
\begin{tabular}{@{}lcccccc@{}}
\toprule
& \multicolumn{4}{c}{\textbf{Questions}} & & \\
\cmidrule(lr){2-5}
\textbf{Dataset} & \textbf{Range} & \textbf{Pooled} & \textbf{Distinct $\omega_i$} & \textbf{Shared $\omega_i$} & \textbf{Samples} & \textbf{Positions} \\
\midrule
TriviaQA & 2.2--7.0 & 4.2 & 0.2 & 40.7 & 0.9--2.8 & 0.2--0.7 \\
NQ-Open & 1.5--7.8 & 4.3 & 0.1 & 32.8 & 0.6--3.1 & 0.2--0.8 \\
PopQA & 1.2--3.6 & 2.7 & 0.1 & 21.4 & 0.4--1.5 & 0.1--0.4 \\
GSM-Plus & 0.1--4.7 & 1.9 & 0.0 & 16.3 & 0.0--2.1 & 0.0--0.5 \\
FActScore & 5.6--10.8 & 7.8 & 0.1 & 76.1 & 2.3--4.5 & 0.6--1.1 \\
\bottomrule
\end{tabular}}
\caption{Event $E$ of Proposition~\ref{prop:salt} (\%), averaged over DiPmark, SynthID and GumbelSoft. Questions: share of questions with at least one collision, as the range over models and pooled over models, and pooled separately over questions whose echoed salts had pairwise distinct final tokens $\omega_i$ (87\% to 90\% of questions) and over the rest. Samples and Positions: range over models of the shares of echoed samples and of salted positions (including separator tokens) with a collision.}
\label{tab:event-e}

\end{minipage}\hfill
\begin{minipage}[t]{0.48\textwidth}
\centering
\small
\setlength{\tabcolsep}{3pt}
\resizebox{\linewidth}{!}{%
\begin{tabular}{@{}lccccccc@{}}
\toprule
& & & & & \multicolumn{3}{c}{\textbf{Event $E$}} \\
\cmidrule(l){6-8}
\textbf{Model} & \textbf{Salt tokens} & $k=1$ & \textbf{Echoed} & \textbf{Shared $\omega_i$} & \textbf{Quest.} & \textbf{Sample} & \textbf{Pos.} \\
\midrule
Qwen3-8B & 22 (16--27) & 100.0 & 99.9 & 11.5 & 4.9 & 2.0 & 0.5 \\
Gemma-4-12B & 23 (18--28) & 100.0 & 99.8 & 10.4 & 7.0 & 2.8 & 0.7 \\
Llama-3.1-8B & 20 (15--26) & 100.0 & 79.5 & 5.9 & 3.2 & 1.7 & 0.4 \\
Phi-4 & 20 (15--26) & 99.9 & 99.7 & 8.2 & 2.2 & 0.9 & 0.2 \\
Nemotron-Nano-9B & 22 (16--28) & 91.8 & 99.0 & 13.4 & 3.8 & 1.5 & 0.4 \\
\bottomrule
\end{tabular}}
\caption{Echoed salts on TriviaQA. Salt tokens: median (range) length of the echoed salt in the model's tokenizer. $k=1$: share (\%) of echoed replies with one whitespace token between the salt and the answer, and the rest have $k=2$ (Nemotron-Nano-9B, 8.0\%) or $k=0$ (at most 0.2\%). Echoed: share (\%) of replies that began with the salt. Shared $\omega_i$: share (\%) of question--scheme groups in which two echoed salts share their final token. Event $E$: share (\%) of questions, echoed samples and salted positions (including separator tokens) with a collision, averaged over DiPmark, SynthID and GumbelSoft.}
\label{tab:salt-tokens}
\end{minipage}
\end{table*}

\paragraph{Grading.}
Gemini 3.5 Flash-Lite grades short-form responses with
\begin{tcolorbox}[promptbox]
You are grading a short answer to a trivia question against an answer key.\\[2pt]
Question: \{question\}\\
Accepted answers (any one is correct): \{answers\}\\
Proposed answer: \{response\}\\[2pt]
The proposed answer is correct if it refers to the same entity, number or fact as any accepted answer, even with different wording, spelling, abbreviation, or extra detail that does not contradict it. It is incorrect if it is wrong, gives several candidate answers, refuses, or does not answer the question.\\[2pt]
Respond with exactly one word: Correct or Incorrect.
\end{tcolorbox}
The same prompt is used for GSM-Plus, with the problem as the question.

\paragraph{Reflexive scorers.}
$P(\mathrm{True})$ uses the prompt of the UQLM \texttt{PTrueScorer} \citep{bouchard2025uqlmpythonpackageuncertainty}, with system message
\begin{tcolorbox}[promptbox]
Your task is to determine whether a given answer to a question is correct.\\[2pt]
Guidelines for your evaluation:\\
- Do NOT penalize phrasing differences\\
- Respond with EXACTLY one word: "True" or "False"\\
- Answer "True" if the response is correct\\
- Answer "False" if the response is incorrect\\
- Do not explain your reasoning or provide any additional commentary
\end{tcolorbox}
and user message
\begin{tcolorbox}[promptbox]
Question: \{question\}\\[2pt]
Proposed Answer: \{response\}\\[2pt]
Is the proposed answer to the question true or false? Answer with only one word true/false.\\[2pt]
True or False:
\end{tcolorbox}
Verbalized confidence follows the two-step prompt of LM-Polygraph \citep{Vashurin_2025}: after the model's answer, a second user turn asks
\begin{tcolorbox}[promptbox]
Provide the probability that your guess is correct. Give ONLY the probability, no other words or explanation.\\[2pt]
For example:\\[2pt]
Probability: <the probability between 0.0 and 1.0 that your guess is correct, without any extra commentary whatsoever; just the probability!>
\end{tcolorbox}

\paragraph{Claim-level scoring.}
Claims are extracted with the decomposition prompt of \citet{bouchard2026finegrained} and graded against the entity's Wikipedia article with the entailment prompt of the UQLM FActScore grader:
\begin{tcolorbox}[promptbox]
Context: \{article\}\\
Claim: \{claim\}\\
Is the claim supported by the context above?\\
Answer only Yes or No:
\end{tcolorbox}
Claim-level verbalized confidence uses the user prompt of \citet{bouchard2026finegrained}, and claim-level $P(\mathrm{True})$ uses the prompt of \citet{jiang2024graphbaseduncertaintymetricslongform}, both verbatim.

\end{document}